\documentclass{article}

\usepackage{arxiv}
\usepackage{lmodern}
\usepackage[utf8]{inputenc}
\usepackage[T1]{fontenc}
\usepackage{hyperref}
\usepackage{url}
\usepackage{booktabs}
\usepackage{amsfonts}
\usepackage{amsmath}
\usepackage{amssymb}
\usepackage{amsthm}
\usepackage{nicefrac}
\usepackage{microtype}
\usepackage{graphicx}
\usepackage{natbib}
\usepackage{doi}
\usepackage{tikz}
\usepackage{algorithm}
\usepackage{algorithmic}
\usepackage{caption}
\usepackage{subcaption}
\usepackage{siunitx}
\usepackage{bm}
\usepackage{listings}
\usepackage{placeins}

\definecolor{lstKeyword}{rgb}{0.15, 0.30, 0.65}
\definecolor{lstComment}{rgb}{0.40, 0.45, 0.40}
\definecolor{lstString} {rgb}{0.55, 0.25, 0.20}
\definecolor{lstBack}   {rgb}{0.98, 0.98, 0.97}

\usetikzlibrary{arrows.meta, calc, quotes, angles}

\usepackage{pgfplots}
\pgfplotsset{compat=1.18}
\definecolor{cLog}  {rgb}{0.000, 0.447, 0.741}
\definecolor{cZyz}  {rgb}{0.850, 0.325, 0.098}
\definecolor{cCols} {rgb}{0.929, 0.694, 0.125}
\definecolor{cVec}  {rgb}{0.494, 0.184, 0.556}
\definecolor{cNaive}{rgb}{0.466, 0.674, 0.188}
\pgfplotsset{
  paper/.style={
    width=0.5\linewidth, height=0.36\linewidth,
    scale only axis=false,
    grid=major, grid style={gray!25},
    tick label style={font=\footnotesize},
    label style={font=\small},
    legend style={font=\footnotesize, draw=gray!40, fill=white, fill opacity=0.9, text opacity=1},
    legend cell align=left,
    every axis plot/.append style={line width=1pt},
    table/col sep=comma,
  },
}

\newtheorem{theorem}{Theorem}
\newtheorem{proposition}[theorem]{Proposition}
\newtheorem{remark}{Remark}

\newcommand{\R}{\mathbb{R}}
\newcommand{\C}{\mathbb{C}}
\newcommand{\Sph}{\mathbb{S}}
\newcommand{\Quat}{\mathbb{H}}
\newcommand{\DQuat}{\hat{\mathbb{H}}}
\newcommand{\vect}[1]{\boldsymbol{#1}}
\newcommand{\dq}[1]{\hat{#1}}
\newcommand{\du}{\varepsilon}
\newcommand{\selie}{\mathfrak{se}}
\newcommand{\solie}{\mathfrak{so}}
\newcommand{\SOgrp}{\mathrm{SO}}
\newcommand{\SEgrp}{\mathrm{SE}}

\DeclareMathOperator{\atantwo}{atan2}

\title{Pose Error in Robotics: A Geometric Tutorial with Complex Numbers, Quaternions and Dual Quaternions}

\date{}

\author{
  \href{https://orcid.org/0000-0002-1861-6482}{%
    \includegraphics[scale=0.1]{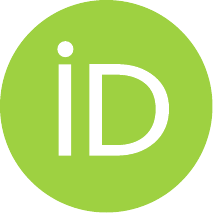}\hspace{1mm}Andrea Pupa}\qquad
  \href{https://orcid.org/0000-0001-6734-1094}{%
    \includegraphics[scale=0.1]{orcid.pdf}\hspace{1mm}Dario Onfiani}\qquad
  \href{https://orcid.org/0000-0002-2098-0099}{%
    \includegraphics[scale=0.1]{orcid.pdf}\hspace{1mm}Cristian Secchi} \\
  Department of Sciences and Methods for Engineering \\
  University of Modena and Reggio Emilia \\
  Reggio Emilia, Italy \\
  \texttt{andrea.pupa@unimore.it}\quad
  \texttt{dario.onfiani@unimore.it}\quad
  \texttt{cristian.secchi@unimore.it}
}

\renewcommand{\shorttitle}{Pose Error in Robotics: A Geometric Tutorial}

\hypersetup{
  pdftitle={Pose Error in Robotics: A Geometric Tutorial with Complex
            Numbers, Quaternions and Dual Quaternions},
  pdfauthor={Andrea Pupa, Dario Onfiani, Cristian Secchi},
  pdfkeywords={Robotics Control, Orientation Error, Complex Numbers,
               Quaternions, Dual Quaternions, Proportional Control, Tutorial}
}

\begin{document}
\maketitle

\begin{abstract}
Regulating the pose of a robot, i.e. its position and orientation, is one of the most common tasks in robotics.
However, the error between two orientations is a frequent source of confusion and of implementation errors, since rotations do not form a vector space.
For instance, the naive subtraction of two angles may lead to a wrong computation of the error, which makes the robot turn the long way around.
Moreover, the literature proposes several orientation errors, based on Euler angles, on rotation matrices or on quaternions, which are often used interchangeably, although it is not clear when one should be preferred over another.
A similar issue arises when position and orientation are regulated together, since the two errors are typically stacked into a single vector.
Dual quaternions, instead, represent position and orientation as a single algebraic object and lead to a coupled error, and the difference between these two choices is rarely made explicit.
This work presents a tutorial for roboticists that derives the pose error from a single geometric principle.
In particular, the error coincides in value with the velocity that, held constant for a unit of time, brings the robot from the current configuration to the desired one.
This principle is applied to planar rotations with unit complex numbers, to spatial rotations with unit quaternions, and to rigid-body poses with unit dual quaternions, where the resulting motion is the screw motion of the Mozzi--Chasles theorem.
In all cases the error follows from the logarithm of the relative configuration, and the resulting kinematic proportional law makes it decay exponentially along this motion.
These results are known in geometric control, and the aim of this work is to make them accessible to roboticists, together with the numerical details that a correct implementation requires and reference implementations in Python and C\raisebox{0.4ex}{++}.
Three simulations in MuJoCo, on a differential-drive robot and on a Universal Robots UR5e manipulator, compare the logarithmic error with the classical alternatives, and the coupled with the decoupled pose error.
The results demonstrate that the logarithmic error always reduces the orientation error exponentially and along the shortest rotation.
In particular, it turns the mobile robot by 36 instead of 324 degrees, and on 200 random reorientations of a rigid body it reaches 1 degree within 5.2 seconds, while the Euler-angle error moves the orientation away from the target during the transient in 39 cases.
\end{abstract}


\section{Introduction}
\label{sec:introduction}

Robots are nowadays employed in a wide range of applications, from the assembly of electronic components to surgery, logistics and agriculture.
In most of these applications the robot must reach a desired position and orientation, i.e. a desired pose, with accuracy.
This is typically accomplished through closed-loop control, where the control action is computed from the error between the current and the desired pose.

When only the position of the robot is controlled, the error is simply the difference between the desired and the current position, and the proportional law follows immediately.
Indeed, positions belong to a vector space, where the difference of two elements is still an element of the space and represents the displacement between them.
However, orientations do not form a vector space.
The difference of two rotation matrices is not a rotation, and the difference of two sets of Euler angles may lead to a wrong computation of the error across the discontinuity at $\pm\pi$, or become ill-conditioned near a representation singularity.
Consequently, several orientation errors have been proposed over the years, based on Euler angles, on the columns of the rotation matrix, on the vector part of the error quaternion and on the angle--axis representation~\citep{Caccavale1998,Campa2009}.
Moreover, these errors are still the subject of recent work, e.g. the vector part of the error quaternion is exploited to define sliding variables for manipulator control~\citep{Lopez2024}.
These errors vanish at the desired orientation, but they behave differently during large reorientations, and in textbooks and code they are often presented as interchangeable design choices.
For instance, recent geometric impedance controllers on $\SEgrp(3)$ adopt the trace-based error associated with the rotation matrix~\citep{Seo2023}.
The situation is similar when position and orientation are regulated together.
The common practice is to stack a Cartesian error and an orientation error into a six-dimensional vector, while the dual quaternion literature proposes coupled errors based on the relative dual quaternion~\citep{Figueredo2013,Ozgur2016,Adorno2021}.
The relation between the two choices, and the conditions under which they differ, is rarely made explicit.

A unifying view is offered by Lie group theory.
Rotations and rigid-body poses form Lie groups, i.e. sets of configurations that can be composed and inverted, and that are smooth enough to define velocities.
In these groups, a configuration can be reached from the identity by moving with a constant velocity for a unit of time, and the map from this velocity to the reached configuration is called exponential map.
Its inverse, the logarithmic map, returns the constant velocity that produces a given displacement.
Consequently, it is possible to define the error between two configurations as the logarithm of their relative displacement, which coincides in value with the constant velocity that brings the current configuration to the desired one in a unit of time.
The main advantage of this view is that it does not depend on the chosen representation and that the resulting proportional law makes the error decay exponentially along this constant-velocity motion.
For instance, it has been exploited for proportional-derivative control on the Euclidean group~\citep{Bullo1995}, for trajectory generation~\citep{Zefran1998} and for state estimation~\citep{Sola2018}, it underlies geometric attitude control~\citep{Chaturvedi2011}, and it is the basis of the twist-based control laws of recent textbooks~\citep[Ch.~11]{Lynch2017}.
More recently, the logarithmic error has been exploited for pose following with dual quaternions~\citep{Arrizabalaga2023} and for path following on Lie groups~\citep{Bartelt2026}.
In particular, \citet{Teng2022} show that a proportional feedback on the logarithmic error preserves the exponential convergence even for rotation angles close to $\pi$, whereas the trace-based error converges slowly when the rotation angle is large.

Two sources are closer to the practitioner.
\citet{Sola2018} present the exponential and logarithmic maps of the groups used in robotics, together with their Jacobians, in an accessible form.
However, their focus is state estimation, and neither control laws nor dual quaternions are treated.
The textbook of \citet[Ch.~11]{Lynch2017}, instead, defines the error as the twist that, followed for unit time, takes the current configuration to the desired one, and shows on one example that the coupled and the decoupled laws produce different paths.
However, it relies on rotation and homogeneous matrices, and it does not compare the logarithmic error with the other orientation errors in use.
Unfortunately, the geometric control literature assumes familiarity with differential geometry, while the accessible sources do not discuss why one error should be preferred over another.
Consequently, the step from the abstract result to a few lines of code that work on a real robot is left to the reader.
In particular, the sign ambiguity of quaternions, the removable singularities of the logarithm and the frame in which the resulting twist is expressed are often a source of confusion for the reader and, consequently, of implementation errors.

To address this issue, this work presents a tutorial aimed at roboticists.
Its goal is twofold.
On the one hand, it clarifies how the pose error should be computed, and why one error should be preferred over another.
On the other hand, it provides an accessible and ready-to-use guide, which allows the reader to implement the error correctly on a real robot.
To this aim, the pose error is derived from a single geometric construction, namely the motion with constant velocity that brings the current configuration to the desired one in a unit of time.
The derivation is carried out three times, with the same three steps.
It starts from planar rotations and unit complex numbers, where every quantity can be drawn, then moves to spatial rotations and unit quaternions, and lastly to rigid-body poses and unit dual quaternions.
Each derivation ends with an algorithm that can be implemented directly, and the code of the quaternion and dual quaternion errors is provided in Python and C\raisebox{0.4ex}{++}.
Summarizing, the main contributions of this work are:
\begin{itemize}
  \item A unified derivation of the orientation and pose errors on $\Sph^1$, $\Sph^3$ and $\SEgrp(3)$ as the logarithm of the relative displacement, which coincides in value with the constant velocity of the connecting motion, together with the exponential decay of the proportional law along that motion.
  \item Three algorithms with the numerical details that a correct implementation requires, i.e. sign disambiguation, normalisation, the near-identity and pure-translation branches and the frame of the resulting twist, together with reference implementations in Python and C\raisebox{0.4ex}{++}, also available online with tests (Appendix~\ref{app:code}).
  \item A geometric comparison of the logarithmic error with the quaternion vector-part and rotation-matrix errors, which share its rotation axis and differ only in how the error magnitude depends on the rotation angle.
  \item A set of reproducible simulations in MuJoCo on a differential-drive robot and on a UR5e manipulator, which compare the errors on a Monte Carlo campaign and quantify the difference between the coupled and the decoupled pose errors, previously shown on a single example in~\citep[Ch.~11]{Lynch2017}.
\end{itemize}

The paper is organized as follows.
Sec.~\ref{sec:preliminaries} recalls the groups involved and the three-step recipe.
Sec.~\ref{sec:2d_rotations}, Sec.~\ref{sec:3d_rotations} and Sec.~\ref{sec:dual_quaternions} apply the recipe to planar rotations, spatial rotations and rigid-body poses, respectively.
Sec.~\ref{sec:case_studies} reports the simulations and Sec.~\ref{sec:discussion} discusses when each representation is convenient.
Lastly, Sec.~\ref{sec:conclusion} concludes the paper, and the reference implementations are collected in Appendix~\ref{app:code}.
Readers familiar with quaternions may skim Sec.~\ref{sec:2d_rotations}, which introduces the construction on the simplest case, while readers interested only in orientation control may skip Sec.~\ref{sec:dual_quaternions}.

\section{Mathematical Preliminaries}
\label{sec:preliminaries}

\subsection{Rotations and Rigid Motions as Groups}
\label{subsec:groups}

Rotations in $n$ dimensions form the \emph{special orthogonal group} $\SOgrp(n)$, i.e. the set of matrices $R \in \R^{n\times n}$ that satisfy $R^\top R = I$ and $\det R = +1$.
The two cases of interest are $\SOgrp(2)$ for planar rotations and $\SOgrp(3)$ for spatial rotations.
Rotations can be composed through the matrix product and inverted through the transpose, since $R^{-1} = R^\top$.
However, $\SOgrp(n)$ is not a vector space, since the sum or the difference of two rotation matrices does not satisfy, in general, the constraints above.
For instance, $R - R = 0$ and $R + R = 2R$ are not rotation matrices.
Instead, $\SOgrp(n)$ is a smooth manifold, i.e. a curved set embedded in $\R^{n\times n}$ along which a rotation can vary continuously, so that it is possible to define its rate of variation, i.e. the angular velocity.

Rigid-body motions, i.e. rotations and translations together, form the \emph{special Euclidean group} $\SEgrp(3)$.
An element of $\SEgrp(3)$ is a pair $(R, \vect{p})$, with $R \in \SOgrp(3)$ and $\vect{p} \in \R^3$, which maps a point $\vect{y} \in \R^3$ to $R\vect{y} + \vect{p}$.
It is usually written in homogeneous form as
\begin{equation}
  T = \begin{bmatrix} R & \vect{p} \\ \vect{0}^\top & 1 \end{bmatrix}
  \in \SEgrp(3).
  \label{eq:se3_homogeneous}
\end{equation}
The composition of two motions is $T_1 T_2 = (R_1 R_2,\, R_1\vect{p}_2 + \vect{p}_1)$.
For instance, if $T_1$ is the pose of a frame $\{1\}$ w.r.t. the world frame and $T_2$ is the pose of a frame $\{2\}$ w.r.t. $\{1\}$, then $T_1T_2$ is the pose of $\{2\}$ w.r.t. the world frame, as in the forward kinematics of a serial manipulator.
It is worth underlining that the translation $R_1\vect{p}_2 + \vect{p}_1$ of the composition depends also on the rotation $R_1$.
Indeed, $\vect{p}_2$ is expressed in $\{1\}$, and it must be rotated by $R_1$ before being added to $\vect{p}_1$.
Consequently, although a pose can be stored as a rotation and a translation, the two cannot be treated independently when motions are composed.

To control a robot, it is also necessary to describe how its orientation and its pose vary over time.
The rate of variation of a rotation is described by the angular velocity $\vect{\omega} \in \R^3$.
The rate of variation of a pose is described by the twist $(\vect{v}, \vect{\omega}) \in \R^6$, which collects a linear velocity $\vect{v} \in \R^3$ and the angular velocity.
In the language of Lie groups, the space of the angular velocities and the space of the twists are called the Lie algebras of $\SOgrp(3)$ and $\SEgrp(3)$, and they are denoted by $\solie(3)$ and $\selie(3)$, respectively.
Unlike the groups, the Lie algebras are vector spaces, i.e. their elements can be summed and scaled as ordinary vectors.
This property is the key of this work, since the error will be computed as an element of the Lie algebra, and therefore it can be multiplied by a gain as for the position.
The result is still an element of the Lie algebra, i.e. a velocity that can be commanded to the robot.

To relate displacements and velocities, two functions are used, namely the exponential map and the logarithmic map.
The exponential map takes a velocity, held constant for a unit of time, to the displacement it produces.
For instance, a constant angular velocity $\vect{\omega}$ produces in a unit of time a rotation by the angle $\|\vect{\omega}\|$ about the axis $\vect{\omega}/\|\vect{\omega}\|$.
The logarithmic map is its inverse, i.e. it returns the constant velocity that produces a given displacement in a unit of time, and it is unique for rotation angles smaller than $\pi$~\citep[Ch.~3]{Lynch2017}.
From a geometric perspective, it is worth underlining that the logarithmic map goes from the manifold, where the displacements lie, to its tangent space at the point in which the map is applied, where the velocities lie.
These velocities are the elements of the Lie algebra introduced above, and therefore the result can be multiplied by a gain.
These two maps are the basis of the errors derived in this work.

\subsection{Why Not Euler Angles?}
\label{subsec:why_not_euler}

\begin{figure}[t]
  \centering
  \begin{tikzpicture}[scale=1.45, >=Stealth,
      old/.style={->, thick, gray!55},
      new/.style={->, thick, black},
      yawaxis/.style={->, very thick, blue!70!black},
      yawrot/.style={->, thick, blue!70!black},
      pitchaxis/.style={->, very thick, green!50!black},
      pitchrot/.style={->, thick, green!50!black},
      rollaxis/.style={->, very thick, red!70!black},
      rollrot/.style={->, thick, red!70!black}]
    \draw[old] (0.000,0) -- (-0.650,-0.494) node[below left] {$x$};
    \draw[old] (0.000,0) -- (1.300,0.000) node[right] {$y$};
    \draw[old] (0.000,0) -- (0.000,1.300) node[above] {$z$};
    \draw[new] (0.000,0) -- (0.338,-0.378) node[below left] {$x'$};
    \draw[new] (0.000,0) -- (1.414,0.318) node[right] {$y'$};
    \draw[new] (0.000,0) -- (0.000,1.300) node[above] {};
    \draw[yawaxis] (0.000,0) -- (0.000,1.300);
    \draw[yawrot] plot[smooth] coordinates {(-0.400,-0.304) (-0.381,-0.304) (-0.361,-0.304) (-0.341,-0.303) (-0.321,-0.303) (-0.301,-0.302) (-0.281,-0.301) (-0.260,-0.300) (-0.239,-0.298) (-0.219,-0.297) (-0.198,-0.295) (-0.177,-0.293) (-0.156,-0.291) (-0.134,-0.289) (-0.113,-0.287) (-0.092,-0.284) (-0.070,-0.282) (-0.049,-0.279) (-0.027,-0.276) (-0.006,-0.273) (0.016,-0.269) (0.037,-0.266) (0.059,-0.262) (0.080,-0.259) (0.102,-0.255) (0.123,-0.251) (0.144,-0.246) (0.166,-0.242) (0.187,-0.238) (0.208,-0.233)};
    \draw[old] (3.600,0) -- (3.938,-0.378) node[below left] {$x'$};
    \draw[old] (3.600,0) -- (5.014,0.318) node[right] {$y'$};
    \draw[old] (3.600,0) -- (3.600,1.300) node[above] {$z'$};
    \draw[new] (3.600,0) -- (3.877,-1.056) node[below left] {$x''$};
    \draw[new] (3.600,0) -- (5.014,0.318) node[right] {};
    \draw[new] (3.600,0) -- (3.794,0.848) node[above] {$z''$};
    \draw[pitchaxis] (3.600,0) -- (5.014,0.318);
    \draw[pitchrot] plot[smooth] coordinates {(3.600,0.800) (3.604,0.795) (3.609,0.789) (3.613,0.784) (3.617,0.778) (3.622,0.771) (3.626,0.764) (3.631,0.757) (3.635,0.750) (3.639,0.742) (3.643,0.734) (3.648,0.725) (3.652,0.716) (3.656,0.707) (3.660,0.698) (3.665,0.688) (3.669,0.678) (3.673,0.668) (3.677,0.657) (3.681,0.646) (3.685,0.635) (3.689,0.623) (3.693,0.612) (3.697,0.599) (3.701,0.587) (3.704,0.575) (3.708,0.562) (3.712,0.549) (3.716,0.535) (3.719,0.522)};
    \draw[old] (7.200,0) -- (7.477,-1.056) node[below left] {$x''$};
    \draw[old] (7.200,0) -- (8.614,0.318) node[right] {$y''$};
    \draw[old] (7.200,0) -- (7.394,0.848) node[above] {$z''$};
    \draw[new] (7.200,0) -- (7.477,-1.056) node[below left] {};
    \draw[new] (7.200,0) -- (8.337,0.824) node[right] {$y'''$};
    \draw[new] (7.200,0) -- (6.337,0.375) node[above] {$z'''$};
    \draw[rollaxis] (7.200,0) -- (7.477,-1.056);
    \draw[rollrot] plot[smooth] coordinates {(7.319,0.522) (7.296,0.516) (7.272,0.510) (7.248,0.504) (7.224,0.498) (7.201,0.491) (7.177,0.483) (7.153,0.476) (7.129,0.468) (7.106,0.459) (7.082,0.450) (7.059,0.441) (7.035,0.432) (7.012,0.422) (6.989,0.412) (6.966,0.402) (6.943,0.391) (6.920,0.381) (6.898,0.369) (6.876,0.358) (6.854,0.346) (6.832,0.334) (6.810,0.322) (6.789,0.310) (6.768,0.297) (6.748,0.284) (6.728,0.271) (6.708,0.258) (6.688,0.244) (6.669,0.231)};
    \node[font=\small] at (0.300,-1.55) {(a) yaw about $z$};
    \node[font=\small] at (3.900,-1.55) {(b) pitch about $y'$};
    \node[font=\small] at (7.500,-1.55) {(c) roll about $x''$};
  \end{tikzpicture}
  \caption{Roll--pitch--yaw angles as a sequence of elementary rotations about the current axes, i.e. the ZYX convention. In each panel, the frame before the rotation is in grey, the frame after the rotation is in black, and the rotation axis and its positive direction are in colour.}
  \label{fig:rpy}
\end{figure}
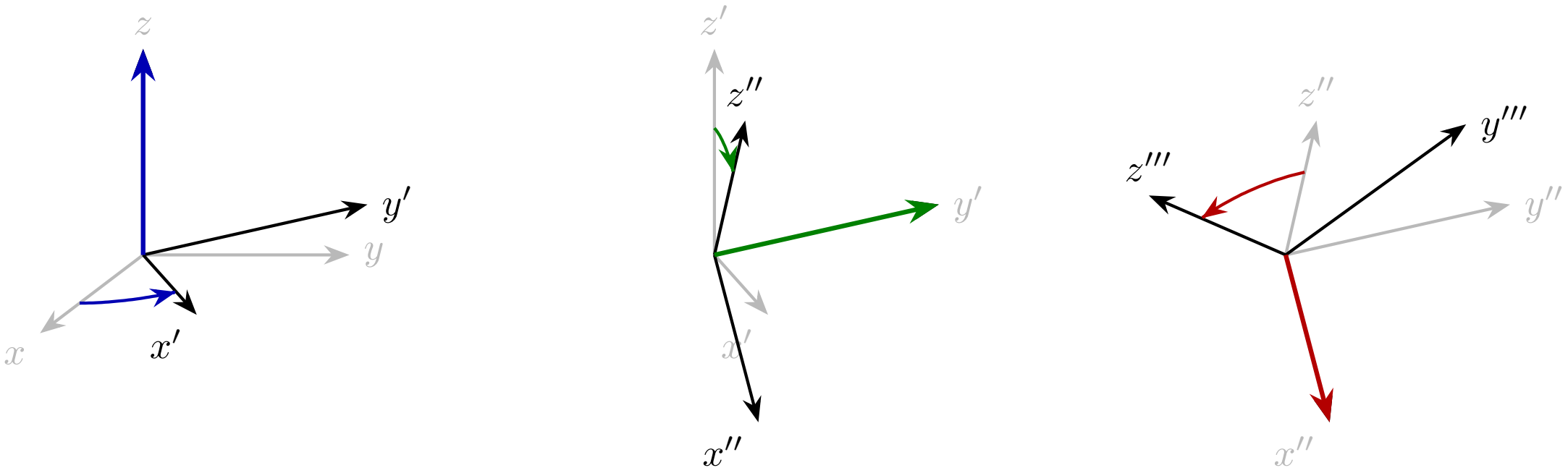

Euler angles are quite intuitive, since they describe the rotation of a body as the combination of three elementary rotations about coordinate axes.
Moreover, each angle has a physical meaning, and three is the minimum number of parameters of $\SOgrp(3)$.
Several conventions exist, which differ in the axes and in the order of the elementary rotations.
In robotics, two of the most common are the ZYZ angles and the roll--pitch--yaw (RPY) angles~\citep[Ch.~2]{Siciliano2009}.
The RPY angles describe the rotation as a sequence of elementary rotations about the axes $x$, $y$ and $z$ of a fixed frame or, equivalently, about the axes $z$, $y$ and $x$ of the current frame, as shown in Fig.~\ref{fig:rpy}.

However, they present three drawbacks for control:
\begin{itemize}
  \item \textbf{Representation singularities.} For some orientations two of the three rotation axes are aligned, and one degree of freedom is lost (\emph{gimbal lock}). For the ZYZ convention this happens when the second angle is $0$ or $\pi$, and for the RPY convention when the pitch angle is $\pm\pi/2$. Near these orientations the map from the angle rates to the angular velocity is ill-conditioned, and the extracted angles may jump.
  \item \textbf{Wrapping.} Each angle is defined up to multiples of $2\pi$, and a simple subtraction can produce an error close to $\pm 2\pi$ for two orientations that are almost identical.
  \item \textbf{Non-uniqueness.} The same orientation corresponds to several triples of angles.
\end{itemize}

These issues motivate representations that are free of singularities and closed under composition.
Unit complex numbers, unit quaternions and unit dual quaternions have both properties, for $\SOgrp(2)$, $\SOgrp(3)$ and $\SEgrp(3)$, respectively.
Table~\ref{tab:rep_comparison} summarises the main representations.
Please note that rotation matrices and homogeneous transformations are also free of singularities, and that the logarithm, and therefore the errors derived in this work, can be computed from them as well~\citep[Ch.~3]{Lynch2017}.
The advantage of complex numbers and quaternions is practical.
Composition and inversion are cheap, the logarithm has a short and well-conditioned closed form, and the unit constraint is restored by a simple normalisation.
Moreover, quaternions are the standard representation of orientation in the Robot Operating System (ROS)~\citep{Macenski2022}, one of the most widespread frameworks in robotics, whose transform library interpolates orientations through quaternions~\citep{Foote2013}.

\begin{table}[t]
\centering
\caption{Representations of rotations and rigid motions. The last column reports the constraint that must be restored when numerical drift occurs, with the notation of Sec.~\ref{sec:2d_rotations}--\ref{sec:dual_quaternions} ($\vect{u}$ is the unit rotation axis).}
\label{tab:rep_comparison}
\begin{tabular}{llllc}
\toprule
\textbf{Representation}
  & \textbf{Parameters}
  & \textbf{Encodes}
  & \textbf{Singularity-free}
  & \textbf{Constraint} \\
\midrule
Euler angles         & 3  & $\SOgrp(3)$ & No              & none \\
Axis--angle          & 4  & $\SOgrp(3)$ & No ($0$, $\pi$) & $\|\vect{u}\| = 1$ \\
Rotation matrix      & 9  & $\SOgrp(3)$ & Yes             & $R^\top R = I$ \\
Homog.\ transform    & 12 & $\SEgrp(3)$ & Yes             & $R^\top R = I$ \\
Unit complex number  & 2  & $\SOgrp(2)$ & Yes             & $|z| = 1$ \\
Unit quaternion      & 4  & $\SOgrp(3)$ & Yes$^*$         & $\|q\| = 1$ \\
Unit dual quaternion & 8  & $\SEgrp(3)$ & Yes$^*$         & $\|q_r\| = 1$, $q_r \cdot q_t = 0$ \\
\bottomrule
\multicolumn{5}{l}{$^*$ Two-to-one map, $q$ and $-q$ represent the same rotation (Sec.~\ref{subsec:quat_slerp}).}
\end{tabular}
\end{table}

\subsection{The Three-Step Recipe}
\label{subsec:geodesics}

The idea followed in this work is to compute the error from the motion that connects the current configuration $x$ to the desired one $x_d$.
In particular, the error coincides in value with the constant velocity that brings $x$ to $x_d$ in a unit of time.
To make this idea accessible and intuitive, it is illustrated in spaces of increasing complexity, starting from the Euclidean space.

\paragraph{Euclidean space $\R^n$.}
In $\R^n$ the shortest path between two points $x$ and $x_d$ is the straight line, which is parametrised at constant speed as
\begin{equation}
  \gamma(\tau) = x + \tau\,(x_d - x), \qquad \tau \in [0,1].
\end{equation}
Its derivative w.r.t. $\tau$ at $\tau=0$ is $\gamma'(0) = x_d - x$, i.e. the usual position error.
The proportional law $\dot{x} = K_p(x_d - x)$, with $K_p > 0$, commands the robot to move along this line.
It is worth underlining that, for $K_p = \SI{1}{\per\second}$, the initial command $K_p(x_d - x(0))$ is the velocity that, applied in open loop, would bring $x$ to $x_d$ in one second.
In closed loop, instead, the command decreases as $x$ approaches $x_d$, and the error decays as $e^{-K_p t}$.

\paragraph{The unit circle $\Sph^1$ and the unit sphere $\Sph^3$.}
Planar orientations are points of the unit circle $\Sph^1$, and spatial orientations can be represented by points of the unit sphere $\Sph^3 \subset \R^4$.
On these spaces the shortest path, i.e. the \emph{geodesic}, is an arc of a great circle, since the path must remain on the sphere.
The arc is parametrised at constant speed by the Spherical Linear Interpolation (SLERP)~\citep{Shoemake1985}.
It is worth underlining that the arc is also the motion produced by a constant angular velocity.

\begin{figure}[t]
  \centering
  \includegraphics[width=\linewidth]{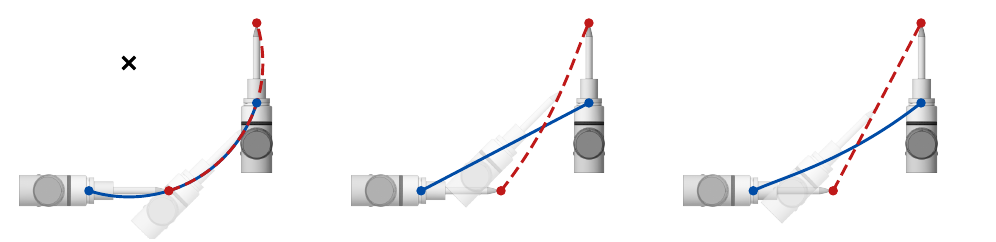}
  \makebox[0.333\linewidth]{\small (a) screw motion}%
  \makebox[0.333\linewidth]{\small (b) flange on a straight line}%
  \makebox[0.333\linewidth]{\small (c) tool tip on a straight line}
  \caption{Three motions of the wrist of a UR5e with a tool, from the initial (light grey) to the desired (dark grey) pose, viewed along the axis of the fifth joint. Path of the flange in blue, path of the tool tip dashed in red, intermediate pose faded. (a) Screw motion, i.e. a rotation about a fixed centre ($\times$). (b) Shortest path of the flange. (c) Shortest path of the tool tip.}
  \label{fig:paths}
\end{figure}

\paragraph{The group of rigid motions $\SEgrp(3)$.}
By the Mozzi--Chasles theorem, every rigid displacement can be realised by a \emph{screw motion}, i.e. a rotation about a fixed spatial axis combined with a translation along the same axis, as for a bolt screwed into a nut~\citep[Ch.~3]{Lynch2017}.
The screw motion is the motion produced by a constant twist, and its constant-speed parametrisation is called Screw Linear Interpolation (ScLERP)~\citep{Kavan2008}.
In the planar example of Fig.~\ref{fig:paths}(a), the screw motion reduces to a rotation about a fixed centre, and every point of the body, e.g. the flange or the tool tip, moves along an arc of circle.
However, unlike on $\Sph^1$ and $\Sph^3$, on $\SEgrp(3)$ the shortest path is not uniquely defined.
Indeed, rotations and translations are measured in different units, and the length of a path depends on how they are weighted~\citep{Zefran1998,Bullo1995}.
For instance, if the rotation of the body and the translation of one of its points are weighted independently, along the shortest path this point moves on a straight line and the body rotates along the SLERP arc~\citep{Zefran1998}, regardless of the relative weights.
Consequently, for the same initial and desired poses, the shortest path depends on the chosen point.
If the chosen point is the flange, the flange moves on a straight line and the tool tip follows a curve, as shown in Fig.~\ref{fig:paths}(b).
If the chosen point is the tool tip, the roles are exchanged, as shown in Fig.~\ref{fig:paths}(c).
The screw motion, instead, does not depend on this choice, but in general it does not move the chosen point along a straight line.
Both motions are considered in this work.

\paragraph{The recipe.}
In all cases the error is obtained by the same three steps, i.e.
\begin{enumerate}
  \item represent the current and the desired configuration in a space where they can be composed, i.e. $\R^n$ or the unit-norm elements of an algebra;
  \item parametrise the motion with constant velocity that connects them, with a parameter $\tau \in [0, 1]$;
  \item differentiate this motion w.r.t. $\tau$ at $\tau=0$.
\end{enumerate}
In $\R^n$ the motion is a line, and its derivative is the subtraction $x_d - x$.
It is important to note that the subtraction is the logarithmic map of $\R^n$, where configurations are composed by summing them~\citep{Sola2018}.
Also on $\Sph^1$ and $\Sph^3$ the derivative is determined by the logarithmic map, namely of unit complex numbers and unit quaternions, respectively, and the motion is an arc.
Lastly, on $\SEgrp(3)$ the derivative is determined by the logarithmic map of unit dual quaternions, and the motion is a screw.
Therefore, the logarithm generalises the subtraction to spaces where the subtraction is not defined, and in all cases the error is the logarithm of the relative displacement between the current and the desired configuration.
The following three sections apply the recipe, and Table~\ref{tab:recipe_synthesis} summarises the outcome.

\section{Planar Rotations with Complex Numbers}
\label{sec:2d_rotations}

Before tackling quaternions it is worth spending time in two dimensions.
The geometry is easy to draw, and every concept developed here reappears in the quaternion and dual quaternion cases.

\subsection{Rotation as Multiplication}
\label{subsec:cn_basics}

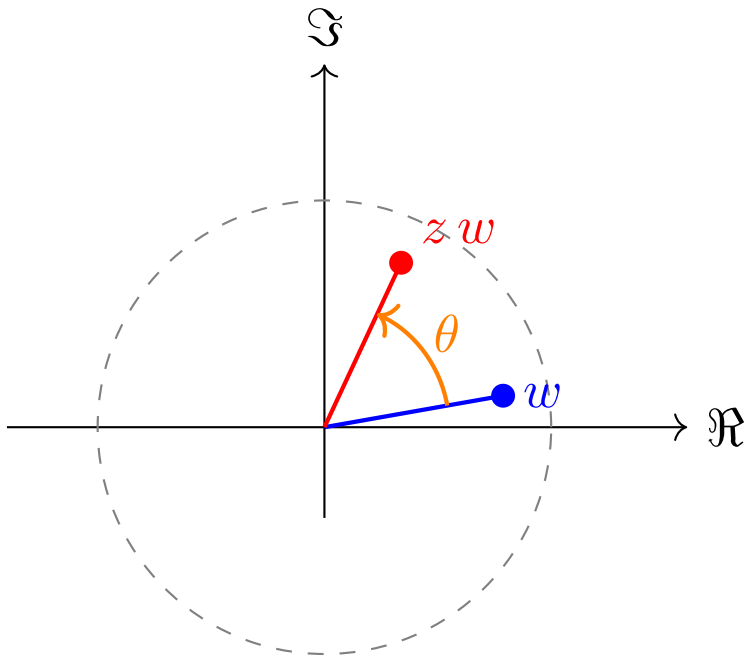
\begin{figure}[t]
\centering
\begin{tikzpicture}[scale=1.5]
  \draw[->] (-1.4,0) -- (1.6,0) node[right] {$\Re$};
  \draw[->] (0,-0.4) -- (0,1.6) node[above] {$\Im$};
  \draw[dashed,gray] (0,0) circle (1);

  \coordinate (P)  at ({0.8*cos(10)},{0.8*sin(10)});
  \coordinate (Pp) at ({0.8*cos(65)},{0.8*sin(65)});

  \draw[blue,  thick] (0,0) -- (P)  node[right] {$w$};
  \draw[red,   thick] (0,0) -- (Pp) node[above right] {$z \, w$};

  \draw[->, thick, orange]
    ({0.55*cos(10)},{0.55*sin(10)})
    arc (10:65:0.55);
  \node[orange] at ({0.68*cos(37.5)},{0.68*sin(37.5)}) {$\theta$};

  \fill[blue] (P)  circle (1.5pt);
  \fill[red]  (Pp) circle (1.5pt);
\end{tikzpicture}
\caption{Multiplying $w$ by $z = e^{i\theta}$ rotates it about the origin by the angle $\theta$, while the modulus $|w|$ is preserved.}
\label{fig:2d_rotation}
\end{figure}

The complex plane identifies a point $(x, y) \in \R^2$ with the complex number $w = x + iy \in \C$.
Multiplying $w$ by the unit complex number $z = e^{i\theta}$ rotates it about the origin by the angle $\theta$, i.e.
\begin{equation}
  z \, w
  = (\cos\theta + i\sin\theta)(x + iy)
  = (x\cos\theta - y\sin\theta) + i(x\sin\theta + y\cos\theta).
\end{equation}
This is the action of the rotation matrix $R(\theta) \in \SOgrp(2)$, encoded in a single complex product.
The constraint $|z| = 1$ ensures that the transformation is a pure rotation, with no scaling.
Fig.~\ref{fig:2d_rotation} illustrates the action for a point $w$ and a rotation of angle $\theta$.

Two algebraic properties follow from the polar form $z = e^{i\theta}$ and are central to the control design, namely
\begin{align}
  z^{-1} &= \bar{z} = e^{-i\theta},
  \label{eq:cn_inverse}\\
  z_1 z_2 &= e^{i(\theta_1+\theta_2)}.
  \label{eq:cn_composition}
\end{align}
The inverse~\eqref{eq:cn_inverse} is obtained by negating the imaginary part, and the composition of two rotations~\eqref{eq:cn_composition} is a product.

\subsection{The Geodesic on \texorpdfstring{$\Sph^1$}{S1}: SLERP}
\label{subsec:cn_slerp}

\begin{figure}[t]
\centering
\begin{tikzpicture}[scale=1.5]
  \draw[->] (-1.4,0) -- (1.4,0) node[right] {$\Re$};
  \draw[->] (0,-1.4) -- (0,1.4) node[above] {$\Im$};
  \draw[dashed,gray] (0,0) circle (1);

  \draw[->, thick, blue]
    (0,0) -- (0.866,0.5) node[above right] {$z\;(\theta)$};
  \draw[blue] (0.25,0) arc (0:30:0.25) node[right=2pt] {$\theta$};

  \draw[->, thick, green!60!black]
    (0,0) -- (0.174,0.985) node[above right] {$z_d\;(\theta_d)$};

  \draw[->, thick, red]
    (0.866,0.5) arc (30:80:1) node[midway, right=2pt] {$\theta_e$};

  \fill[blue]           (0.866,0.5)  circle (1.5pt);
  \fill[green!60!black] (0.174,0.985) circle (1.5pt);
\end{tikzpicture}
\caption{The geodesic on $\Sph^1$ from $z$ to $z_d$ is an arc of the unit circle. The red arc has angular length $|\theta_e|$, where $\theta_e$ is the error~\eqref{eq:cn_theta_e}.}
\label{fig:2d_error}
\end{figure}
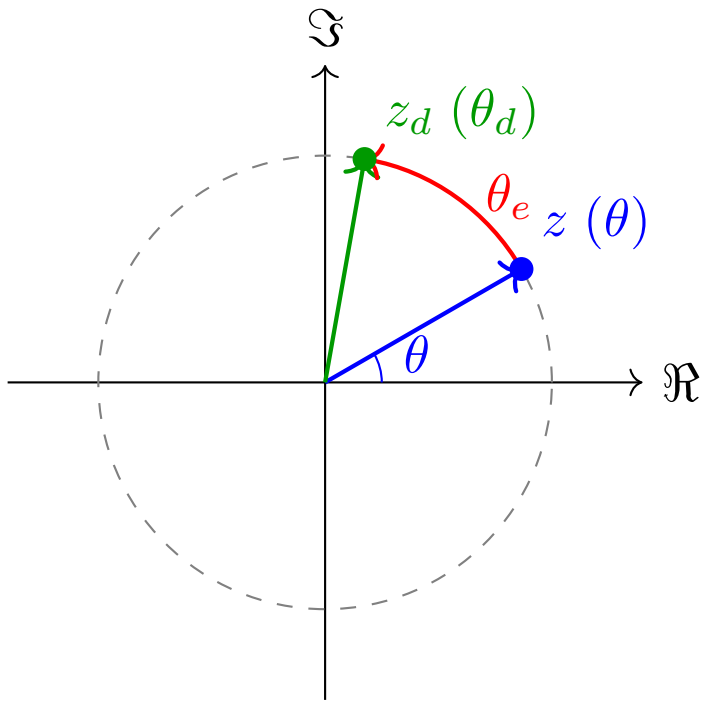

The orientations of a planar robot are points of the unit circle $\Sph^1$.
Let $z = e^{i\theta}$ and $z_d = e^{i\theta_d}$ be the current and the desired orientation, respectively.
As discussed in Sec.~\ref{subsec:geodesics}, the error follows from the motion with constant angular velocity that connects $z$ to $z_d$, i.e. an arc of $\Sph^1$.
To parametrise this arc, consider the relative rotation from $z$ to $z_d$, i.e. the unit complex number $z_e = z_d\bar{z}$, which, by~\eqref{eq:cn_inverse} and~\eqref{eq:cn_composition}, encodes a rotation of $\theta_d - \theta$.
Raising $z_e$ to the power $\tau \in [0,1]$ scales this rotation linearly, and applying the result to $z$ gives the arc at constant angular speed
\begin{equation}
  \gamma(\tau) = (z_d\bar{z})^\tau\,z = e^{i(\theta + \tau(\theta_d - \theta))}, \qquad \tau \in [0,1].
  \label{eq:cn_slerp}
\end{equation}
It is easy to verify that $\gamma(0) = z$, $\gamma(1) = z_d$ and $|\gamma(\tau)| = 1$ for all $\tau$.
This is the SLERP for planar rotations~\citep{Shoemake1985}.
Please note that the power in~\eqref{eq:cn_slerp} is not unique, since the angle $\theta_d - \theta$ is defined up to multiples of $2\pi$, and each choice yields a different arc from $z$ to $z_d$.
In this work the angle is taken in $(-\pi, \pi]$, which selects the shorter of the two arcs.
This corresponds to computing the power as $(z_d\bar{z})^\tau = e^{\tau\log(z_d\bar{z})}$, with the principal value of the complex logarithm, i.e. $\log(e^{i\varphi}) = i\varphi$ with $\varphi \in (-\pi, \pi]$.
When $z$ and $z_d$ differ by $\pi$, the two arcs have equal length, and the counter-clockwise one is selected.
Fig.~\ref{fig:2d_error} illustrates the geometry.

\subsection{The Error Emerges from the Geodesic Derivative}
\label{subsec:cn_error}

Following the recipe of Sec.~\ref{subsec:geodesics}, the orientation error follows from the derivative of~\eqref{eq:cn_slerp} w.r.t. $\tau$ at $\tau=0$, i.e.
\begin{equation}
  \gamma'(0) = \log(z_d\bar{z})\, z.
  \label{eq:cn_zdot}
\end{equation}
Interpreting $\tau$ as time, $\gamma'(0)$ is the velocity of $z$ at the beginning of the arc, and therefore it is a complex number tangent to $\Sph^1$ at $z$.
To extract the angular velocity from it, note that every velocity of a point that moves on $\Sph^1$ has the same structure.
Indeed, differentiating $z(t) = e^{i\theta(t)}$ gives
\begin{equation}
  \dot{z} = i\dot{\theta}\,e^{i\theta} = i\omega z,
\end{equation}
where $\omega = \dot\theta \in \R$ is the angular velocity.
Therefore, every velocity at $z$ is the tangent direction $iz$, i.e. $z$ rotated by $\pi/2$, scaled by the angular velocity $\omega$.
Since $|z_d\bar{z}| = 1$, the logarithm $\log(z_d\bar{z}) = i(\theta_d - \theta)$, with $\theta_d - \theta$ taken in $(-\pi, \pi]$, is purely imaginary, and~\eqref{eq:cn_zdot} has exactly this structure, with $i\omega = \log(z_d\bar{z})$.
Consequently, the angular velocity is the imaginary part of $\log(z_d\bar{z})$, and the orientation error is
\begin{equation}
  \boxed{\theta_e
    \;=\; \Im\bigl(\log(z_d \bar{z})\bigr) \;\in\; (-\pi,\,\pi].}
  \label{eq:cn_theta_e}
\end{equation}
This scalar coincides in value with the angular velocity that, held constant for a unit of time, takes $z$ to $z_d$ along the arc.
In terms of the error rotation $z_e = z_d\bar{z}$, the error reads $\theta_e = \Im(\log(z_e))$, i.e. the signed angle of the relative rotation.

Since $\Im(\log(e^{i(\theta_d - \theta)}))$ is the principal value of $\theta_d - \theta$, the error~\eqref{eq:cn_theta_e} coincides with the wrapped difference
\begin{equation}
  \theta_e = \atantwo\bigl(\sin(\theta_d-\theta),\, \cos(\theta_d-\theta)\bigr).
  \label{eq:cn_wrapped}
\end{equation}
Therefore, on $\Sph^1$ the recipe recovers the angle wrapping that practitioners already use, and it explains why the wrapped difference is the shortest-arc correction rather than a heuristic.
The advantage of the logarithmic form is that it extends to $\Sph^3$ and $\SEgrp(3)$, where no wrapped difference is available.
Indeed, the wrapped difference relies on the description of the orientation by a single angle, which is available only for planar rotations.
The logarithmic form, instead, follows from the geometric construction of Sec.~\ref{subsec:geodesics}, i.e. the logarithm of the relative displacement, which is defined on every group considered in this work and does not depend on the chosen parametrisation.

The error~\eqref{eq:cn_theta_e} leads to the proportional law $\omega = K_p\,\theta_e$, with $K_p > 0$.
For a constant $\theta_d$ and $|\theta_e| < \pi$, the error evolves as $\dot\theta_e = -\omega = -K_p\theta_e$.
Consequently, $\theta_e(t) = e^{-K_p t}\,\theta_e(0)$, i.e. the error decays exponentially and the robot rotates along the shorter arc.

Algorithm~\ref{alg:2d_error} summarises the computation of the planar pose error.
Given the current and desired orientations, it returns the orientation error in $(-\pi, \pi]$, together with the position error.

\begin{algorithm}[t]
\caption{Planar pose error}
\label{alg:2d_error}
\begin{algorithmic}[1]
\REQUIRE Current position $\vect{p}$, current orientation $\theta$,
         desired position $\vect{p}_d$, desired orientation $\theta_d$
\ENSURE  Position error $\vect{e}_p$, orientation error $\theta_e \in (-\pi,\pi]$
\STATE $\vect{e}_p \gets \vect{p}_d - \vect{p}$
\STATE $z   \gets \cos\theta   + i\sin\theta$
\STATE $z_d \gets \cos\theta_d + i\sin\theta_d$
\STATE $z_e \gets z_d \, \overline{z}$
\STATE $\theta_e \gets \atantwo\bigl(\Im(z_e), \Re(z_e)\bigr)$
  \hfill ($= \Im(\log(z_e))$)
\STATE \textbf{return} $\vect{e}_p,\; \theta_e$
\end{algorithmic}
\end{algorithm}

\section{Spatial Rotations with Quaternions}
\label{sec:3d_rotations}

The three-dimensional case follows the same three steps applied in Sec.~\ref{sec:2d_rotations}, i.e. represent the rotation, parametrise the motion with constant angular velocity and differentiate it.
The only new ingredient is the algebra of quaternions, which replaces that of complex numbers.

\subsection{Unit Quaternion Algebra}
\label{subsec:quat_basics}

A quaternion $q \in \Quat$ is a four-component hypercomplex number
\begin{equation}
  q = \eta + \epsilon_x i + \epsilon_y j + \epsilon_z k
    \equiv (\eta,\, \vect{\epsilon}),
  \label{eq:quat_def}
\end{equation}
where $\eta \in \R$ is the \emph{scalar part}, $\vect{\epsilon} = [\epsilon_x, \epsilon_y, \epsilon_z]^\top \in \R^3$ is the \emph{vector part}, and the imaginary units satisfy
\begin{equation}
  i^2 = j^2 = k^2 = -1,
  \quad ij = k, \quad jk = i, \quad ki = j.
\end{equation}
A quaternion with zero scalar part, $(0, \vect{v})$, is called \emph{pure}.
A \emph{unit quaternion} satisfies $\|q\| = \sqrt{\eta^2 + \|\vect{\epsilon}\|^2} = 1$, i.e. it is a point of $\Sph^3$.
It represents the rotation by the angle $\vartheta$ about the unit axis $\vect{u} \in \R^3$ as
\begin{equation}
  q = \left(\cos\frac{\vartheta}{2},\;
            \vect{u}\sin\frac{\vartheta}{2}\right).
  \label{eq:quat_axis_angle}
\end{equation}
The product of two quaternions $q_a = (\eta_a, \vect{\epsilon}_a)$ and $q_b = (\eta_b, \vect{\epsilon}_b)$ is
\begin{equation}
  q_a \otimes q_b =
  \bigl(\eta_a\eta_b - \vect{\epsilon}_a^\top\vect{\epsilon}_b,\;
         \eta_a\vect{\epsilon}_b + \eta_b\vect{\epsilon}_a + \vect{\epsilon}_a\times\vect{\epsilon}_b\bigr),
  \label{eq:quat_mult}
\end{equation}
and the conjugate of $q$ is $q^* = (\eta, -\vect{\epsilon})$.
To rotate a vector $\vect{v} \in \R^3$ by a unit quaternion $q$, the vector is embedded as the pure quaternion $(0, \vect{v})$ and the double product
\begin{equation}
  (0, \vect{v}') = q \otimes (0, \vect{v}) \otimes q^*
  \label{eq:quat_rot_vec}
\end{equation}
is computed, which is the three-dimensional analogue of the multiplication by $e^{i\theta}$ in the complex plane.
The inverse of a unit quaternion is its conjugate, i.e.
\begin{equation}
  q^{-1} = q^*,
  \label{eq:quat_inverse}
\end{equation}
as $z^{-1} = \bar{z}$ in~\eqref{eq:cn_inverse}.
Moreover, applying~\eqref{eq:quat_rot_vec} twice gives
\begin{equation}
  q_a \otimes \bigl(q_b \otimes (0, \vect{v}) \otimes q_b^*\bigr) \otimes q_a^*
  = (q_a \otimes q_b) \otimes (0, \vect{v}) \otimes (q_a \otimes q_b)^*,
\end{equation}
since $(q_a \otimes q_b)^* = q_b^* \otimes q_a^*$.
Consequently, the product $q_a \otimes q_b$ is the rotation $q_b$ followed by the rotation $q_a$, both about axes fixed in the world frame, as the product of unit complex numbers in~\eqref{eq:cn_composition}.
However, unlike the complex product, the quaternion product is not commutative, since $q_a \otimes q_b \neq q_b \otimes q_a$ in general.
Therefore, the order of the factors can no longer be exchanged.
Indeed, all planar rotations are about the same axis, orthogonal to the plane, and composing them simply adds their angles, so that the order does not matter.
In three dimensions, instead, the axes are in general different.
For instance, rotating a body by \SI{90}{\degree} about $x$ and then by \SI{90}{\degree} about $z$ leads to a different orientation than rotating it first about $z$ and then about $x$.

Lastly, the exponential and the logarithm extend to quaternions.
The exponential of a pure quaternion $(0, \vect{a})$, with $\vect{a} \neq \vect{0}$, is the unit quaternion
\begin{equation}
  \exp\bigl((0, \vect{a})\bigr) = \left(\cos\|\vect{a}\|,\; \frac{\vect{a}}{\|\vect{a}\|}\sin\|\vect{a}\|\right),
  \label{eq:quat_exp}
\end{equation}
and $\exp((0, \vect{0})) = (1, \vect{0})$.
Conversely, the logarithm of a unit quaternion $q = (\eta, \vect{\epsilon})$, with $\vect{\epsilon} \neq \vect{0}$, is the pure quaternion
\begin{equation}
  \log(q) = \left(0,\;
    \frac{\vect{\epsilon}}{\|\vect{\epsilon}\|}
    \arccos(\eta)\right),
  \label{eq:quat_log}
\end{equation}
while $\log((1, \vect{0})) = (0, \vect{0})$, and for $q = (-1, \vect{0})$ the logarithm is not defined, since the axis is undetermined.
Comparing~\eqref{eq:quat_log} with~\eqref{eq:quat_axis_angle}, the logarithm of the rotation by $\vartheta \in [0, 2\pi)$ about $\vect{u}$ is $(0, \vect{u}\,\vartheta/2)$, i.e. it encodes the axis and half of the angle, and~\eqref{eq:quat_exp} is its inverse.

\subsection{The Geodesic on \texorpdfstring{$\Sph^3$}{S3}: SLERP}
\label{subsec:quat_slerp}

\begin{figure}[t]
\centering
\begin{tikzpicture}[scale=1.3]
  \shade[ball color=gray!20, opacity=0.4] (0,0) circle (2);
  \draw[gray!60] (0,0) circle (2);
  \draw[dashed, gray!60] (0,0) ellipse (2 and 0.5);

  \draw[->] (-2.4,0) -- (2.4,0);
  \draw[->] (0,-0.6) -- (0,2.4);

  \draw[->, thick, blue]         (0,0) -- (1.932,-0.518)
    node[below right] {$q$};
  \draw[->, thick, green!60!black] (0,0) -- (0.5,1.936)
    node[above right] {$q_d$};

  \draw[->, thick, red] (1.932,-0.518) arc (-15:75:2)
    node[midway, right=4pt] {SLERP};
\end{tikzpicture}
\caption{Schematic view of the geodesic on $\Sph^3 \subset \R^4$. The red arc is the SLERP from $q$ to $q_d$ selected by the sign convention~\eqref{eq:quat_sign}.}
\label{fig:3d_error}
\end{figure}
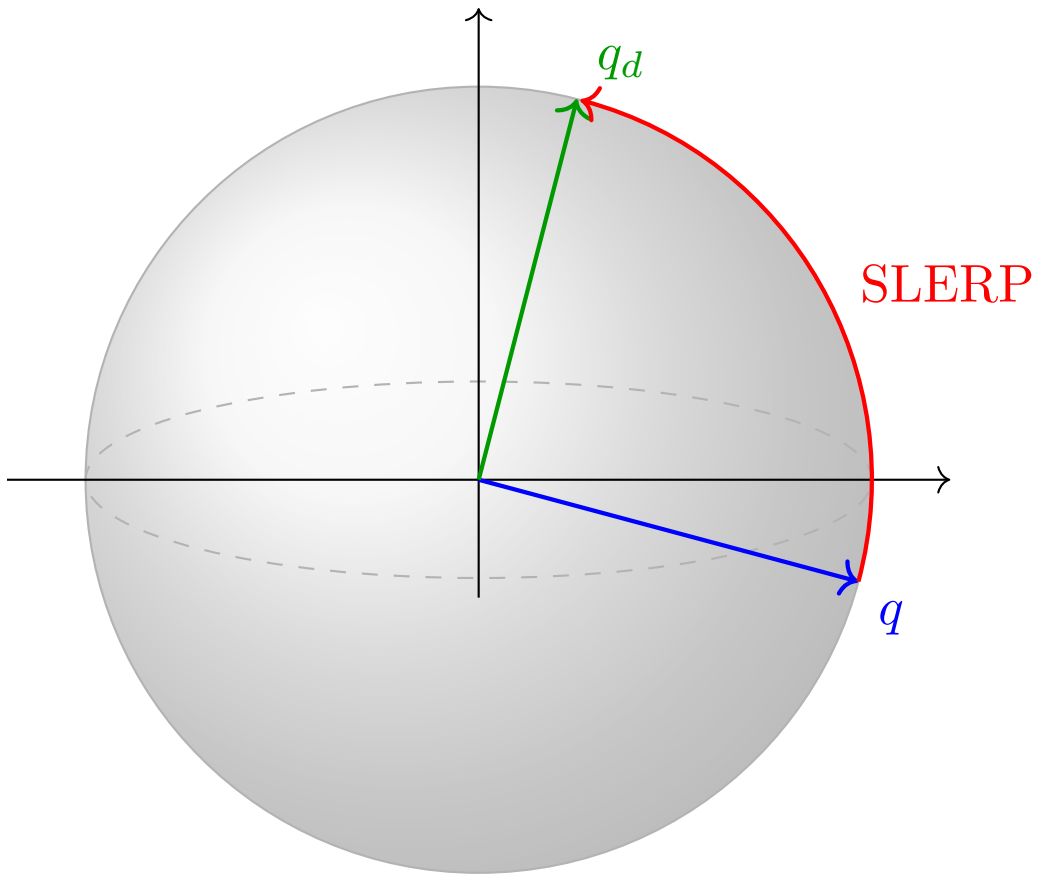

Unit quaternions are points of the three-sphere $\Sph^3 \subset \R^4$.
As discussed in Sec.~\ref{subsec:geodesics}, the error follows from the motion with constant angular velocity that connects the current orientation $q$ to the desired one $q_d$, i.e. a rotation of the body about a fixed axis at constant speed.
To describe this motion, consider the relative rotation $q_e = q_d \otimes q^*$, which plays the role of $z_d\bar{z}$ in the planar case.
By~\eqref{eq:quat_inverse}, $q_e \otimes q = q_d$, i.e. $q_e$ is the rotation that takes $q$ to $q_d$, and it is expressed in the world frame.
As in the planar case, the motion is obtained by raising $q_e$ to the power $\tau \in [0,1]$, defined as $q_e^\tau = \exp(\tau\log(q_e))$.
In particular, if $\vartheta$ and $\vect{u}$ are the angle and the axis of $q_e$, as in~\eqref{eq:quat_axis_angle}, then $\log(q_e) = (0, \vect{u}\,\vartheta/2)$ by Sec.~\ref{subsec:quat_basics}, and~\eqref{eq:quat_exp} gives
\begin{equation*}
  q_e^\tau = \exp\bigl((0, \vect{u}\,\tau\vartheta/2)\bigr)
           = \bigl(\cos(\tau\vartheta/2),\, \vect{u}\sin(\tau\vartheta/2)\bigr),
\end{equation*}
i.e. the rotation about $\vect{u}$ by the fraction $\tau\vartheta$ of the angle.
Composing this partial rotation with the current orientation gives the SLERP
\begin{equation}
  \gamma(\tau) = q_e^\tau \otimes q, \qquad \tau \in [0, 1].
  \label{eq:quat_slerp}
\end{equation}
Along $\gamma$, the body rotates about the fixed axis $\vect{u}$ by an angle that grows linearly with $\tau$, from $\gamma(0) = q$ to $\gamma(1) = q_d$, i.e. $\gamma$ is the motion with constant angular velocity sought above.
Since $\|\gamma(\tau)\| = 1$, this motion is an arc of $\Sph^3$, as shown in Fig.~\ref{fig:3d_error}.

\paragraph{The sign ambiguity.}
As in the planar case, the arc in~\eqref{eq:quat_slerp} is not unique.
Because of the half angle in~\eqref{eq:quat_axis_angle}, unit quaternions form a \emph{double cover} of $\SOgrp(3)$, i.e. $q$ and $-q$ represent the same rotation.
Consequently, $q_e$ and $-q_e$ represent the same relative rotation, but they have different logarithms.
Indeed, if $q_e$ is the rotation by $\vartheta$ about $\vect{u}$, then $-q_e$ is the rotation by $2\pi - \vartheta$ about $-\vect{u}$, and the corresponding SLERPs travel along the two complementary arcs.
In terms of the planar case, the two choices correspond to the angles $\vartheta$ and $\vartheta - 2\pi$ about $\vect{u}$.
To select the shorter arc, the sign of $q_e$ is flipped whenever its scalar part is negative, i.e.
\begin{equation}
  q_e \gets -q_e \quad \text{if } \eta_e < 0 .
  \label{eq:quat_sign}
\end{equation}
This choice ensures that $\vartheta \in [0, \pi]$, and it is the counterpart of the principal value of the complex logarithm in Sec.~\ref{subsec:cn_slerp}.
With the flip, $\gamma(1) = -q_d$, which represents the same orientation as $q_d$.
Moreover, the flip turns $q_e = (-1, \vect{0})$, for which the logarithm is not defined, into $q_e = (1, \vect{0})$.
When $\eta_e = 0$, i.e. $\vartheta = \pi$, the two arcs have equal length, and~\eqref{eq:quat_sign} keeps $q_e$ as computed, so that the selected arc depends on the signs of the measured $q$ and $q_d$.
A frequent implementation error is to omit~\eqref{eq:quat_sign}, so that the robot rotates the long way whenever $\eta_e < 0$.

\subsection{The Error Emerges from the Geodesic Derivative}
\label{subsec:quat_error}

Following the recipe of Sec.~\ref{subsec:geodesics}, the orientation error follows from the derivative of~\eqref{eq:quat_slerp} w.r.t. $\tau$ at $\tau=0$, i.e.
\begin{equation}
  \gamma'(0) = \log(q_e) \otimes q ,
  \label{eq:quat_slerp_dot}
\end{equation}
since, by~\eqref{eq:quat_exp}, the derivative of $\exp(\tau\log(q_e))$ w.r.t. $\tau$ at $\tau = 0$ is $\log(q_e)$.
As in Sec.~\ref{subsec:cn_error}, interpreting $\tau$ as time, $\gamma'(0)$ is the velocity of $q$ at the beginning of the arc, i.e. a quaternion tangent to $\Sph^3$ at $q$.
Also in this case, every velocity of a point that moves on $\Sph^3$ has the same structure, given by the quaternion kinematic equation~\citep{Chou1992}
\begin{equation}
  \dot{q} = \tfrac{1}{2}(0, \vect{\omega}) \otimes q,
  \label{eq:quat_kinematics}
\end{equation}
where $\vect{\omega} \in \R^3$ is the angular velocity expressed in the world frame.
Therefore, every velocity at $q$ is a pure quaternion multiplied by $q$ on the right, which plays the role of $i\omega z$ on $\Sph^1$.
Since $\log(q_e)$ is a pure quaternion, \eqref{eq:quat_slerp_dot} has exactly this structure, with $\tfrac{1}{2}(0, \vect{\omega}) = \log(q_e)$.
Consequently, the angular velocity is twice the vector part of $\log(q_e)$, and the orientation error is
\begin{equation}
  \boxed{\vect{\theta}_e
    \;=\; 2\,\Im\bigl(\log(q_e)\bigr)
    \;=\; \frac{2\vect{\epsilon}_e}{\|\vect{\epsilon}_e\|}
          \arccos(\eta_e)
    \;=\; \vartheta\,\vect{u}
    \;\in\; \R^3,}
  \label{eq:quat_theta_e}
\end{equation}
where $\Im(\cdot)$ denotes the vector part, and $\vartheta$ and $\vect{u}$ are the angle and the axis of $q_e$ in~\eqref{eq:quat_axis_angle}, with the sign convention~\eqref{eq:quat_sign}.
This vector coincides in value with the angular velocity that, held constant for a unit of time, takes $q$ to $q_d$ along the SLERP.
It is the three-dimensional analogue of $\theta_e = \Im(\log(z_e))$, and the factor $2$ compensates for the half angle in~\eqref{eq:quat_axis_angle}.
It is worth underlining that the error is now a vector, whose direction is the axis of the residual rotation and whose norm is its angle $\vartheta \in [0, \pi]$.

Algorithm~\ref{alg:3d_error} summarises the computation of the spatial pose error.
Given the current and desired orientations as unit quaternions, it returns the orientation error in $\R^3$, together with the position error.

\begin{algorithm}[t]
\caption{Spatial pose error with quaternions}
\label{alg:3d_error}
\begin{algorithmic}[1]
\REQUIRE Current position $\vect{p}$, current quaternion $q$,
         desired position $\vect{p}_d$, desired quaternion $q_d$
\ENSURE  Position error $\vect{e}_p$, orientation error $\vect{\theta}_e$
\STATE $\vect{e}_p \gets \vect{p}_d - \vect{p}$
\STATE $q_e = (\eta_e, \vect{\epsilon}_e) \gets q_d \otimes q^*$
\IF{$\eta_e < 0$}
  \STATE $q_e \gets -q_e$
\ENDIF
\STATE $\vect{\theta}_e \gets 2\,\Im\bigl(\log(q_e)\bigr)$
  \hfill (robust form~\eqref{eq:quat_log_robust})
\STATE \textbf{return} $\vect{e}_p,\; \vect{\theta}_e$
\end{algorithmic}
\end{algorithm}

\subsection{Behaviour of the Resulting Proportional Law}
\label{subsec:quat_stability}

The error~\eqref{eq:quat_theta_e} was derived from the geometry of $\Sph^3$, i.e. from the open-loop motion along the SLERP.
In closed loop, instead, the error is recomputed at every instant, and it is worth verifying that the proportional law it induces drives the orientation to the target, and characterising the resulting motion.

Consider a rigid body whose angular velocity $\vect{\omega}$ is the control input, i.e. whose orientation evolves as in~\eqref{eq:quat_kinematics}, and a constant desired orientation $q_d$.
With the error~\eqref{eq:quat_theta_e}, the proportional law is
\begin{equation}
  \vect{\omega} = K_p\,\vect{\theta}_e,
  \qquad K_p > 0.
  \label{eq:quat_p_law}
\end{equation}

\begin{proposition}[Exponential convergence along the SLERP]
\label{thm:quat_stability}
Let the initial orientation $q(0)$ differ from $q_d$ by an angle $\vartheta(0) \in (0, \pi)$.
Under the law~\eqref{eq:quat_p_law}, the body rotates about the fixed axis $\vect{u}$ of the initial relative rotation, and the angle from the target decays as $\vartheta(t) = e^{-K_p t}\,\vartheta(0)$.
Therefore, $q(t)$ follows the same arc as the SLERP~\eqref{eq:quat_slerp} from $q(0)$ to $q_d$, but with a speed that decreases exponentially, instead of the constant speed of the open-loop motion.
\end{proposition}

\begin{proof}
Differentiating $q_e = q_d \otimes q^*$ with $q_d$ constant and substituting~\eqref{eq:quat_kinematics} gives
\begin{equation}
  \dot{q}_e
  = q_d \otimes \dot{q}^*
  = -\tfrac{1}{2}\, q_e \otimes (0, \vect{\omega}).
  \label{eq:quat_error_kinematics}
\end{equation}
By~\eqref{eq:quat_mult}, the scalar and the vector parts of~\eqref{eq:quat_error_kinematics} are
\begin{equation}
  \dot{\eta}_e = \tfrac{1}{2}\,\vect{\epsilon}_e^\top\vect{\omega},
  \qquad
  \dot{\vect{\epsilon}}_e = -\tfrac{1}{2}\bigl(\eta_e\,\vect{\omega} + \vect{\epsilon}_e \times \vect{\omega}\bigr).
  \label{eq:quat_error_parts}
\end{equation}
With the law~\eqref{eq:quat_p_law}, $\vect{\omega} = K_p\vartheta\vect{u}$ is parallel to $\vect{\epsilon}_e = \sin(\vartheta/2)\,\vect{u}$.
Therefore, $\vect{\epsilon}_e \times \vect{\omega} = \vect{0}$, $\dot{\vect{\epsilon}}_e$ is parallel to $\vect{u}$, and the axis $\vect{u}$ remains constant.
Moreover, substituting $\eta_e = \cos(\vartheta/2)$ in the scalar part gives $-\tfrac{1}{2}\sin(\vartheta/2)\,\dot\vartheta = \tfrac{1}{2}K_p\vartheta\sin(\vartheta/2)$, i.e. $\dot\vartheta = -K_p\vartheta$ for $\vartheta \in (0, \pi)$, and therefore $\vartheta(t) = e^{-K_p t}\vartheta(0)$.
Since $\vartheta$ decreases, $\eta_e$ remains positive, and the sign convention~\eqref{eq:quat_sign} never switches.
Lastly, $q(t) = q_e(t)^* \otimes q_d$ is the rotation of $q_d$ by $-\vartheta(t)$ about the fixed axis $\vect{u}$, i.e. the point of the SLERP~\eqref{eq:quat_slerp} at $\tau = 1 - \vartheta(t)/\vartheta(0)$, where the fraction $1 - \vartheta(t)/\vartheta(0)$ of the arc has been covered.
\end{proof}

It is worth underlining that the proposition covers every initial orientation except the target itself, where the result is trivial, and the orientations at $\pi$ from the target, which are discussed in the following remark.

\begin{remark}[Orientations at $\pi$ from the target]
\label{rem:topology}
The rotation by $\pi$ about $\vect{u}$ coincides with the rotation by $\pi$ about $-\vect{u}$, i.e. two equally short rotations lead to the target.
The sign convention~\eqref{eq:quat_sign} selects one of them according to the sign of $\eta_e$, and therefore the error jumps from about $\pi\vect{u}$ to $-\pi\vect{u}$ when $\eta_e$ crosses zero.
From $\vartheta(0) = \pi$, the law rotates about the selected axis, $\eta_e$ becomes positive, and Proposition~\ref{thm:quat_stability} applies.
This discontinuity cannot be removed, since no continuous feedback that does not depend on time can drive every initial orientation to the target~\citep{Bhat2000}.
However, near $\eta_e = 0$ measurement noise may flip the commanded axis back and forth~\citep{Mayhew2011}, which is avoided by the hysteresis of Sec.~\ref{subsec:quat_implementation}~\citep{Mayhew2011,Kussaba2017}.
\end{remark}

\begin{figure}[t]
  \centering
  \begin{tikzpicture}
    \begin{axis}[paper, width=0.6\linewidth, height=0.38\linewidth,
        xlabel={Rotation angle $\vartheta$ [rad]}, ylabel={$f(\vartheta)$},
        xmin=0, xmax=pi, ymin=0, ymax=3.3, samples=100, domain=0:pi,
        xtick={0, 0.7854, 1.5708, 2.3562, 3.1416},
        xticklabels={$0$, $\pi/4$, $\pi/2$, $3\pi/4$, $\pi$},
        legend pos=north west]
      \addplot[cLog]  {x};               \addlegendentry{log map, $\vartheta$}
      \addplot[cVec]  {2*sin(deg(x)/2)}; \addlegendentry{vector part, $2\sin(\vartheta/2)$}
      \addplot[cCols] {sin(deg(x))};     \addlegendentry{rot.\ matrix columns, $\sin\vartheta$}
    \end{axis}
  \end{tikzpicture}
  \caption{Magnitude $f(\vartheta)$ of the three orientation errors of the form $f(\vartheta)\,\vect{u}$, i.e. the speed along the SLERP arc for $K_p = 1$.}
  \label{fig:error_magnitudes}
\end{figure}
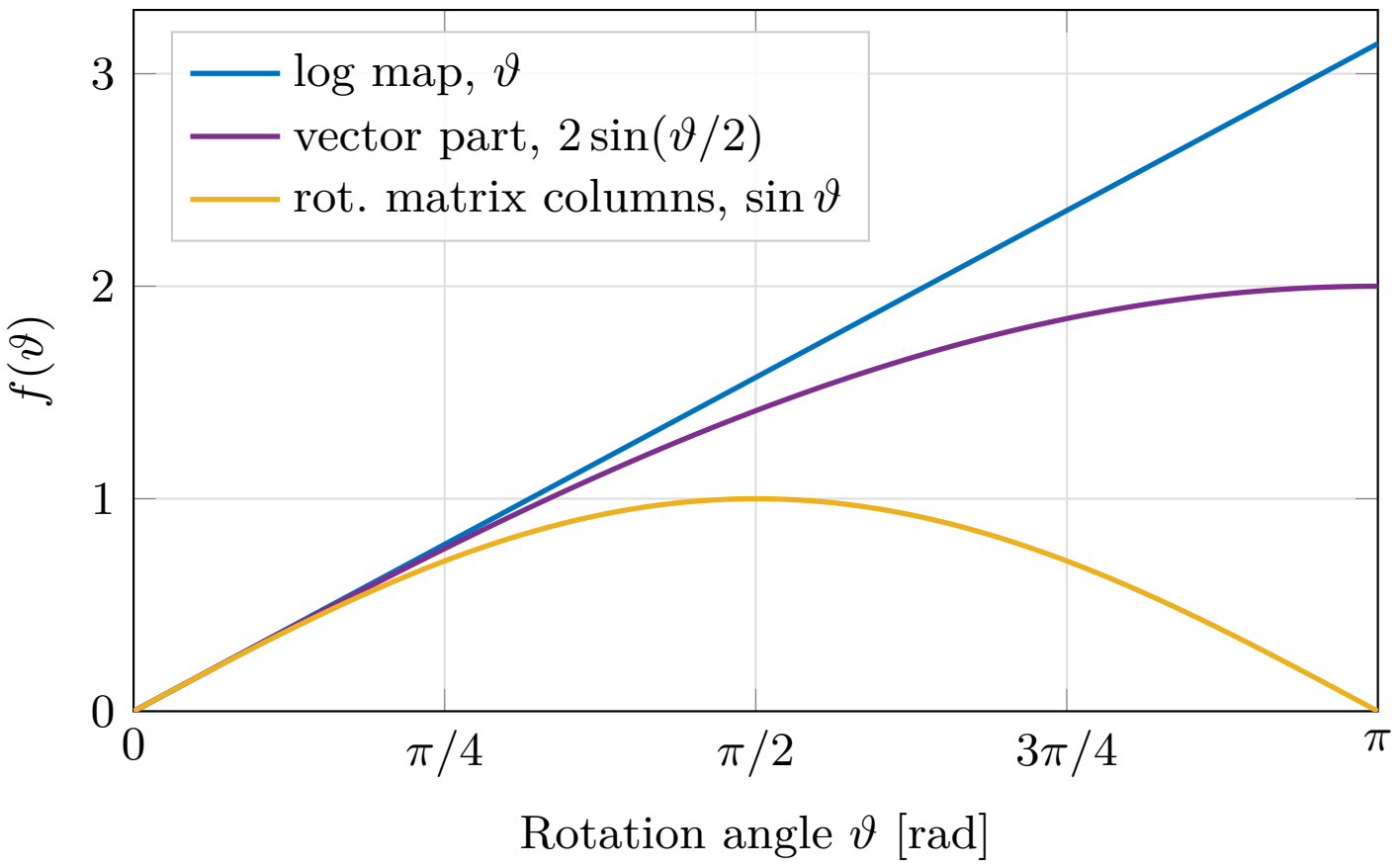

\paragraph{Relation to the classical orientation errors.}
Two orientation errors that are common in practice~\citep{Caccavale1998} share the axis of~\eqref{eq:quat_theta_e}, and they differ from it only in the magnitude.
Indeed, all three errors are of the form $f(\vartheta)\,\vect{u}$, with
\begin{equation}
  f(\vartheta) =
  \begin{cases}
    \vartheta & \text{log map,} \\
    2\sin(\vartheta/2) & \text{quaternion vector part,} \\
    \sin\vartheta & \text{rotation-matrix columns.}
  \end{cases}
  \label{eq:error_magnitudes}
\end{equation}
The vector-part error $2\vect{\epsilon}_e$ of quaternion feedback~\citep{Yuan1988} equals $2\sin(\vartheta/2)\,\vect{u}$ by~\eqref{eq:quat_axis_angle}.
The rotation-matrix error is $\tfrac{1}{2}\sum_{i=1}^{3} \vect{r}_i \times \vect{r}_{d,i}$, where $\vect{r}_i$ and $\vect{r}_{d,i}$ are the columns of the current and desired rotation matrices.
It equals $\sin\vartheta\,\vect{u}$, and it is also the angle--axis error of~\citep[Ch.~3]{Siciliano2009}.
With each of these errors, the law~\eqref{eq:quat_p_law} commands $\vect{\omega} = K_p f(\vartheta)\,\vect{u}$, which is parallel to $\vect{\epsilon}_e$.
Therefore, as in the proof of Proposition~\ref{thm:quat_stability}, the axis remains constant, and the scalar part of~\eqref{eq:quat_error_parts} gives $\dot\vartheta = -K_p f(\vartheta)$.
Consequently, the three laws move the orientation along the same arc of the SLERP, and they differ only in the speed along it, i.e. $K_p f(\vartheta)$, shown in Fig.~\ref{fig:error_magnitudes}.
Near the target the three errors practically coincide, since $f(\vartheta) \approx \vartheta$ for small $\vartheta$.
For large angles, the three errors separate.
The vector-part error is bounded by $2$, and at $\vartheta = \pi$ it is about \SI{64}{\percent} of the logarithmic error, so that the convergence is slower.
The rotation-matrix error is maximum at $\vartheta = \pi/2$ and vanishes at $\vartheta = \pi$, so that the orientation barely moves when the initial angle is close to $\pi$.
With the logarithmic error, instead, the norm of the error is the rotation angle, and the angle decays exponentially for every initial angle.

\subsection{Implementation Notes}
\label{subsec:quat_implementation}

\paragraph{Normalisation.}
Floating-point arithmetic gradually erodes the constraint $\|q\| = 1$.
However, the rotation~\eqref{eq:quat_rot_vec} and the logarithm~\eqref{eq:quat_log} hold only for unit quaternions.
Therefore, a quaternion propagated by integrating~\eqref{eq:quat_kinematics} should be renormalised at every step as $q \gets q / \|q\|$.

\paragraph{The near-identity branch.}
The logarithm~\eqref{eq:quat_log} and the error~\eqref{eq:quat_theta_e} divide by the norm of the vector part $\|\vect{\epsilon}_e\|$, which vanishes at the target.
The limit is finite, since $\vect{\theta}_e \to 2\vect{\epsilon}_e$, but the direct evaluation of~\eqref{eq:quat_theta_e} in floating point gives $0/0$ at the target.
Moreover, $\arccos(\eta_e)$ has an infinite derivative at $\eta_e = 1$, and near the target it loses about half of the significant digits.
A robust implementation is
\begin{equation}
  \vect{\theta}_e =
  \begin{cases}
    2\,\vect{\epsilon}_e,
      & \|\vect{\epsilon}_e\| < \delta_{\epsilon}, \\[4pt]
    \dfrac{2\,\vect{\epsilon}_e}{\|\vect{\epsilon}_e\|}\,
    \atantwo\bigl(\|\vect{\epsilon}_e\|,\, \eta_e\bigr),
      & \text{otherwise},
  \end{cases}
  \label{eq:quat_log_robust}
\end{equation}
where the threshold $\delta_{\epsilon}$ is of the order of $10^{-8}$, so that $2\vect{\epsilon}_e$ coincides with $\vect{\theta}_e$ to machine precision.
The $\atantwo$ form is equal to $\arccos(\eta_e)$ for a unit quaternion, since $\|\vect{\epsilon}_e\| = \sqrt{1 - \eta_e^2}$, and it is well conditioned for all $\eta_e \in [-1, 1]$.

\paragraph{The antipodal configuration.}
When the current and desired orientations differ by a rotation close to $\pi$, $\eta_e$ is close to zero, and the two rotations of Remark~\ref{rem:topology} have almost the same length.
Consequently, a small perturbation may flip the commanded rotation axis, and noise on the measured orientation may cause chattering.
In practice, it is possible to keep the sign selected at the previous step until $\eta_e$ crosses a small threshold of the opposite sign, which is a simple form of the hysteresis of~\citep{Mayhew2011}.
In this case, the hysteresis test replaces the test $\eta_e < 0$ of Algorithm~\ref{alg:3d_error}.
Moreover, \eqref{eq:quat_log_robust} can be used also when the hysteresis keeps a negative $\eta_e$, and in this case it returns a rotation angle larger than $\pi$, i.e. the longer rotation, until the sign is switched.

\paragraph{Continuity of the measured quaternion.}
A quaternion obtained from forward kinematics or from an attitude estimator may flip sign between consecutive samples.
This flip does not affect the error~\eqref{eq:quat_theta_e}, thanks to the sign convention~\eqref{eq:quat_sign}.
However, it matters when the quaternion is differentiated or filtered.
In this case, enforcing $q_k \cdot q_{k-1} \geq 0$ at every sample $k$ keeps the signal continuous, where $\cdot$ denotes the inner product of the two quaternions viewed as vectors of $\R^4$, and not the quaternion product~\eqref{eq:quat_mult}.

\section{Full Pose with Dual Quaternions}
\label{sec:dual_quaternions}

The progression from planar rotations on $\Sph^1$ to spatial rotations on $\Sph^3$ ends with full rigid-body poses in $\SEgrp(3)$.
As unit quaternions extend unit complex numbers to three-dimensional rotations, unit dual quaternions extend unit quaternions to rotations and translations together.
The underlying algebra was introduced by~\citet{Clifford1873}, and its use for robot kinematics and control is discussed in~\citep{Adorno2021}.
The three steps remain the same, i.e. represent the pose, parametrise the motion with constant twist and differentiate it.

\subsection{Unit Dual Quaternion Algebra}
\label{subsec:dq_basics}

A dual quaternion $\dq{q} \in \DQuat$ combines two quaternions through the dual unit $\du$ as
\begin{equation}
  \dq{q} = q_r + \du\, q_t, \qquad q_r,\, q_t \in \Quat,
  \label{eq:dq_def}
\end{equation}
where the dual unit satisfies $\du \neq 0$ and $\du^2 = 0$.
Throughout this work the dual unit $\du$ is typeset unbolded, while the vector part of a quaternion is always bold, $\vect{\epsilon}$, and the two are unrelated.
Since $\du^2 = 0$, the product of two dual quaternions and the conjugate of a dual quaternion are
\begin{equation}
  \dq{q}_1 \otimes \dq{q}_2
    = q_{1,r}\otimes q_{2,r}
      + \du\,\bigl(q_{1,r}\otimes q_{2,t} + q_{1,t}\otimes q_{2,r}\bigr),
  \qquad
  \dq{q}^{\,*} = q_r^* + \du\, q_t^*.
  \label{eq:dq_mult}
\end{equation}

A \emph{unit dual quaternion} satisfies $\dq{q} \otimes \dq{q}^{\,*} = 1$, which is equivalent to the two conditions
\begin{equation}
  \|q_r\| = 1, \qquad q_r \cdot q_t = 0,
  \label{eq:dq_unit_constraints}
\end{equation}
where $\cdot$ denotes the inner product of the two quaternions viewed as vectors of $\R^4$.
It represents a rigid-body pose.
The real part $q_r$ is the unit quaternion of the rotation, while the dual part $q_t$ encodes the translation $\vect{p} \in \R^3$ as
\begin{equation}
  q_t = \tfrac{1}{2}\,(0, \vect{p}) \otimes q_r .
  \label{eq:dq_translation}
\end{equation}
Conversely, the translation is recovered as $(0, \vect{p}) = 2\, q_t \otimes q_r^*$.
It is worth underlining that $q_t$ is in general not a pure quaternion.
Expanding~\eqref{eq:dq_translation} with~\eqref{eq:quat_mult} and $q_r = (\eta_r, \vect{\epsilon}_r)$, its scalar part is $-\tfrac{1}{2}\vect{p}^\top\vect{\epsilon}_r$, which vanishes only when the translation is orthogonal to the rotation axis or one of the two is zero.
The dual part therefore mixes the translation with the orientation, which is the algebraic counterpart of the coupling discussed in Sec.~\ref{subsec:groups}.

For unit dual quaternions, substituting~\eqref{eq:dq_translation} in~\eqref{eq:dq_mult} shows that $\dq{q}_1 \otimes \dq{q}_2$ has rotation $q_{1,r} \otimes q_{2,r}$ and translation $R_1\vect{p}_2 + \vect{p}_1$, where $R_1$ is the rotation encoded by $q_{1,r}$.
Therefore, the product composes poses as the product $T_1 T_2$ of homogeneous transformations in Sec.~\ref{subsec:groups}, and, as for quaternions, it is not commutative.
Moreover, the inverse of a unit dual quaternion is its conjugate, i.e. $\dq{q}^{\,-1} = \dq{q}^{\,*}$, as for unit quaternions in~\eqref{eq:quat_inverse}.

Lastly, the exponential and the logarithm extend to dual quaternions.
The nilpotency of $\du$ makes the Taylor expansion of a smooth function $f$ of a dual variable terminate after the first-order term, i.e.
\begin{equation}
  f(a + \du\, b) = f(a) + \du\, b\, f'(a),
  \label{eq:dual_taylor}
\end{equation}
which extends the trigonometric functions to dual angles.
As recalled in Sec.~\ref{subsec:geodesics}, every rigid displacement can be realised by a screw motion, i.e. a rotation by an angle $\vartheta$ about a fixed spatial axis combined with a translation $h$ along the same axis.
The axis is described by its direction $\vect{\ell} \in \R^3$, with $\|\vect{\ell}\| = 1$, and by its moment $\vect{m} = \vect{c} \times \vect{\ell} \in \R^3$, where $\vect{c}$ is any point of the axis.
Accordingly, a unit dual quaternion can be written in the screw form
\begin{equation}
  \dq{q} = \cos\frac{\dq{\vartheta}}{2} + \dq{\vect{\ell}}\,\sin\frac{\dq{\vartheta}}{2},
  \qquad
  \dq{\vartheta} = \vartheta + \du\, h,
  \quad
  \dq{\vect{\ell}} = \vect{\ell} + \du\,\vect{m},
  \label{eq:dq_screw_form}
\end{equation}
where the trigonometric functions of the dual angle $\dq{\vartheta}$ are obtained from~\eqref{eq:dual_taylor}, and the dual axis $\dq{\vect{\ell}}$ is embedded as the pure dual quaternion $(0, \vect{\ell}) + \du\,(0, \vect{m})$.
Comparing~\eqref{eq:dq_screw_form} with~\eqref{eq:quat_axis_angle}, the screw form is the axis--angle form with dual quantities.
Consequently, as the logarithm of a unit quaternion is $(0, \vect{u}\,\vartheta/2)$, the logarithm of a unit dual quaternion is the pure dual quaternion
\begin{equation}
  \log(\dq{q}) = \tfrac{1}{2}\,\dq{\vartheta}\,\dq{\vect{\ell}},
  \label{eq:dq_log}
\end{equation}
and the exponential of $\tfrac{1}{2}\dq{\vartheta}\dq{\vect{\ell}}$ is~\eqref{eq:dq_screw_form}.

\subsection{The Connecting Motion on \texorpdfstring{$\SEgrp(3)$}{SE(3)}: ScLERP}
\label{subsec:dq_sclerp}

As discussed in Sec.~\ref{subsec:geodesics}, the error follows from the motion with constant twist that connects the current pose $\dq{q}$ to the desired one $\dq{q}_d$, i.e. a screw motion, where the body rotates about a fixed axis and translates along it at constant speed.
To describe this motion, consider the relative pose
\begin{equation}
  \dq{q}_e = \dq{q}_d \otimes \dq{q}^{\,*}
           = q_{e,r} + \du\, q_{e,t},
  \label{eq:dq_error_quat}
\end{equation}
with $q_{e,r} = (\eta_{e,r}, \vect{\epsilon}_{e,r})$, which plays the role of $q_e$ in Sec.~\ref{subsec:quat_slerp}.
Since $\dq{q}^{\,-1} = \dq{q}^{\,*}$, it holds $\dq{q}_e \otimes \dq{q} = \dq{q}_d$, i.e. $\dq{q}_e$ is the motion that takes $\dq{q}$ to $\dq{q}_d$, and it is expressed in the world frame.
As for quaternions, the motion is obtained by raising $\dq{q}_e$ to the power $\tau \in [0,1]$, defined as $\dq{q}_e^{\,\tau} = \exp(\tau\log(\dq{q}_e))$.
In particular, if $\dq{\vartheta}$ and $\dq{\vect{\ell}}$ are the dual angle and the dual axis of $\dq{q}_e$, as in~\eqref{eq:dq_screw_form}, then $\log(\dq{q}_e) = \tfrac{1}{2}\dq{\vartheta}\,\dq{\vect{\ell}}$ by~\eqref{eq:dq_log}, and
\begin{equation*}
  \dq{q}_e^{\,\tau} = \exp\bigl(\tfrac{1}{2}\tau\dq{\vartheta}\,\dq{\vect{\ell}}\bigr)
                   = \cos\frac{\tau\dq{\vartheta}}{2} + \dq{\vect{\ell}}\,\sin\frac{\tau\dq{\vartheta}}{2},
\end{equation*}
i.e. the screw motion about the same axis, with rotation $\tau\vartheta$ and translation $\tau h$.
Composing this partial motion with the current pose gives the Screw Linear Interpolation (ScLERP)~\citep{Kavan2008}
\begin{equation}
  \dq{\gamma}(\tau) = \dq{q}_e^{\,\tau} \otimes \dq{q},
  \qquad \tau \in [0, 1].
  \label{eq:dq_sclerp}
\end{equation}
Along $\dq{\gamma}$, the body rotates about the fixed screw axis and translates along it, by an angle and a distance that grow linearly with $\tau$, from $\dq{\gamma}(0) = \dq{q}$ to $\dq{\gamma}(1) = \dq{q}_d$, i.e. $\dq{\gamma}$ is the motion with constant twist sought above.

\paragraph{The sign ambiguity.}
As on $\Sph^3$, the ScLERP is not unique, since $\dq{q}$ and $-\dq{q}$ represent the same pose.
The screw with $\vartheta \in [0, \pi]$ is selected by flipping the sign of $\dq{q}_e$ whenever $\eta_{e,r} < 0$, as in~\eqref{eq:quat_sign}.

\paragraph{The decoupled motion.}
As discussed in Sec.~\ref{subsec:geodesics}, the screw is not the only natural motion between two poses.
The \emph{decoupled} motion, instead, moves a chosen body point, e.g. the tool centre point (TCP), along the straight segment to its target, and rotates the body along the SLERP arc.
In the following, the origin of the body frame is placed at the TCP, so that $\vect{p}$ denotes the position of the TCP.
The two motions coincide when $\vartheta = 0$ or when the TCP lies on the screw axis, and they differ otherwise.
In particular, during the screw motion the TCP moves along a helix around the screw axis, or along a circular arc if $h = 0$, while during the decoupled motion it moves along a straight line.
It is worth underlining that the screw motion does not depend on which body point is chosen as TCP.
Indeed, let $\dq{q}_c$ be the constant unit dual quaternion of a new body frame w.r.t. the old one.
Changing $\dq{q}$ to $\dq{q}\otimes\dq{q}_c$ and $\dq{q}_d$ to $\dq{q}_d\otimes\dq{q}_c$ leaves $\dq{q}_e$ unchanged.
The decoupled motion, instead, depends on this choice, since only the chosen point moves along a straight line.

\subsection{The Pose Error Emerges from the Derivative}
\label{subsec:dq_error}

\paragraph{The coupled error.}
Following the recipe of Sec.~\ref{subsec:geodesics}, the pose error follows from the derivative of~\eqref{eq:dq_sclerp} w.r.t. $\tau$ at $\tau = 0$, i.e.
\begin{equation}
  \dq{\gamma}'(0) = \log(\dq{q}_e) \otimes \dq{q},
  \label{eq:dq_sclerp_dot}
\end{equation}
since, by~\eqref{eq:dq_screw_form}, the derivative of $\exp(\tau\log(\dq{q}_e))$ w.r.t. $\tau$ at $\tau = 0$ is $\log(\dq{q}_e)$.
As in Sec.~\ref{subsec:quat_error}, $\dq{\gamma}'(0)$ is the velocity of $\dq{q}$ at the beginning of the screw motion, and the twist can be extracted from the kinematics of $\dq{q}$.
The velocity of a moving body is described by the spatial twist $(\vect{v}, \vect{\omega})$, where $\vect{\omega}$ is the angular velocity, and $\vect{v} = \dot{\vect{p}} - \vect{\omega} \times \vect{p}$ is the velocity of the body point that instantaneously coincides with the origin of the world frame~\citep[Ch.~2]{Murray1994}.
With the pure dual quaternion $\dq{\xi} = (0, \vect{\omega}) + \du\,(0, \vect{v})$, the kinematics reads
\begin{equation}
  \dot{\dq{q}} = \tfrac{1}{2}\,\dq{\xi} \otimes \dq{q},
  \label{eq:dq_kinematics}
\end{equation}
which is~\eqref{eq:quat_kinematics} with dual quantities in place of real ones.
Indeed, the real part of~\eqref{eq:dq_kinematics} is~\eqref{eq:quat_kinematics}, and its dual part follows by differentiating~\eqref{eq:dq_translation} and using the definition of $\vect{v}$.
Therefore, every velocity at $\dq{q}$ is a pure dual quaternion multiplied by $\dq{q}$ on the right.
Since $\log(\dq{q}_e)$ is a pure dual quaternion, \eqref{eq:dq_sclerp_dot} has this structure, with $\tfrac{1}{2}\dq{\xi} = \log(\dq{q}_e)$, and the pose error is
\begin{equation}
  \boxed{\;\dq{\vect{\theta}}_e
    \;=\; 2\,\Im\bigl(\log(\dq{q}_e)\bigr)
    \;=\; \vect{\theta}_e + \du\, \vect{d}_e,\;}
  \label{eq:dq_theta_e}
\end{equation}
where $\Im(\cdot)$ denotes the vector part of both the real and the dual part.
The vectors $\vect{\theta}_e \in \R^3$ and $\vect{d}_e \in \R^3$ coincide in value with the angular velocity and the spatial linear velocity that, held constant for a unit of time, take $\dq{q}$ to $\dq{q}_d$ along the screw motion, i.e. $(\vect{d}_e, \vect{\theta}_e) \in \R^6 \cong \selie(3)$.
Both components follow in closed form from the screw parameters $(\vartheta, \vect{\ell}, h, \vect{m})$ of $\dq{q}_e$, i.e. from its dual angle and dual axis in~\eqref{eq:dq_screw_form}, which are
\begin{align}
  \vartheta &= 2\,\atantwo\bigl(\|\vect{\epsilon}_{e,r}\|,\;\eta_{e,r}\bigr),
    &&\text{(rotation angle)} \label{eq:dq_screw_theta}\\
  \vect{\ell} &= \vect{\epsilon}_{e,r} / \|\vect{\epsilon}_{e,r}\|,
    &&\text{(direction of the screw axis)} \label{eq:dq_screw_axis}\\
  (0, \vect{p}_e) &= 2\, q_{e,t} \otimes q_{e,r}^*,
    &&\text{(translation of the relative motion)} \label{eq:dq_screw_p}\\
  h &= \vect{p}_e^\top \vect{\ell},
    &&\text{(translation along the screw axis)} \label{eq:dq_screw_h}\\
  \vect{m} &= \tfrac{1}{2}\Bigl(
       \vect{p}_e \times \vect{\ell}
       + (\vect{p}_e - h\,\vect{\ell})\cot(\vartheta/2)\Bigr),
    &&\text{(moment of the screw axis)} \label{eq:dq_screw_m}
\end{align}
and the two components of~\eqref{eq:dq_theta_e} are
\begin{equation}
  \vect{\theta}_e = \vartheta\,\vect{\ell},
  \qquad
  \vect{d}_e = \vartheta\,\vect{m} + h\,\vect{\ell}.
  \label{eq:dq_components}
\end{equation}
The scalar part of $q_{e,t} \otimes q_{e,r}^*$ in~\eqref{eq:dq_screw_p} is zero, since $\dq{q}_e$ satisfies~\eqref{eq:dq_unit_constraints}, and therefore $\vect{p}_e$ is recovered from the vector part.

Two observations clarify the structure of~\eqref{eq:dq_components}.
Firstly, the rotational component $\vect{\theta}_e = \vartheta\vect{\ell}$ is identical to the orientation error~\eqref{eq:quat_theta_e}, with $\vect{\ell} = \vect{u}$, i.e. adding the translation does not change the orientation error.
Secondly, the translational component $\vect{d}_e$ differs in general from the displacement $\vect{p}_e$.
The two coincide when $\vect{p}_e$ is parallel to the screw axis, and in the limit of pure translation, since $\cot(\vartheta/2) \approx 2/\vartheta$ for $\vartheta \to 0$, so that $\vartheta\vect{m} \to \vect{p}_e - h\vect{\ell}$ and $\vect{d}_e \to \vect{p}_e$.

\paragraph{The decoupled error.}
The common practice in operational-space control is to compute the Cartesian error $\vect{e}_p = \vect{p}_d - \vect{p}$ of the TCP and an orientation error $\vect{e}_o$, and to stack them into $\vect{e} = [\vect{e}_p^\top, \vect{e}_o^\top]^\top \in \R^6$~\citep[Ch.~3]{Siciliano2009}.
If $\vect{e}_o$ is the logarithmic error $\vect{\theta}_e$, the stacked error coincides in value with the velocity of the TCP and the angular velocity that, held constant for a unit of time, realise the decoupled motion of Sec.~\ref{subsec:dq_sclerp}.
Therefore, the stacked error is a consistent choice as well, and it corresponds to a different connecting motion.
However, the norm $\|\vect{e}\|$ adds metres to radians, and its value depends on the length unit, so that it should not be used as a distance without an explicit weighting.
The same holds for the coupled error $(\vect{d}_e, \vect{\theta}_e)$.

\paragraph{The proportional law.}
Consider a rigid body whose spatial twist $(\vect{v}, \vect{\omega})$ is the control input, i.e. whose pose evolves as in~\eqref{eq:dq_kinematics}, and a constant desired pose $\dq{q}_d$.
With the coupled error~\eqref{eq:dq_theta_e}, the proportional law is
\begin{equation}
  \begin{bmatrix} \vect{v} \\ \vect{\omega} \end{bmatrix}
  = K_p \begin{bmatrix} \vect{d}_e \\ \vect{\theta}_e \end{bmatrix},
  \qquad K_p > 0.
  \label{eq:dq_p_law}
\end{equation}
The following result is the counterpart of Proposition~\ref{thm:quat_stability}.

\begin{proposition}[Exponential convergence along the ScLERP]
\label{thm:dq_stability}
Let the initial pose $\dq{q}(0)$ differ from $\dq{q}_d$ by a screw motion with rotation angle $\vartheta(0) \in (0, \pi)$ and translation $h(0)$ along the axis.
Under the law~\eqref{eq:dq_p_law}, the body moves about the fixed screw axis of the initial relative pose, and both the rotation angle and the translation along the axis decay as $\vartheta(t) = e^{-K_p t}\,\vartheta(0)$ and $h(t) = e^{-K_p t}\,h(0)$.
Therefore, $\dq{q}(t)$ follows the same path as the ScLERP~\eqref{eq:dq_sclerp} from $\dq{q}(0)$ to $\dq{q}_d$, but with a speed that decreases exponentially, instead of the constant speed of the open-loop motion.
\end{proposition}

\begin{proof}
Differentiating~\eqref{eq:dq_error_quat} with $\dq{q}_d$ constant and substituting~\eqref{eq:dq_kinematics} gives $\dot{\dq{q}}_e = -\tfrac{1}{2}\,\dq{q}_e \otimes \dq{\xi}$, which is~\eqref{eq:quat_error_kinematics} with dual quantities in place of real ones.
Moreover, by~\eqref{eq:dq_log}, the law~\eqref{eq:dq_p_law} gives $\dq{\xi} = K_p\,\dq{\vartheta}\,\dq{\vect{\ell}}$, which is the law~\eqref{eq:quat_p_law} with the dual angle and the dual axis in place of $\vartheta$ and $\vect{u}$.
Therefore, the proof of Proposition~\ref{thm:quat_stability} holds with dual quantities.
In particular, the dual vector part of $\dq{q}_e$ is $\sin(\dq{\vartheta}/2)\,\dq{\vect{\ell}}$ and it is parallel to $\dq{\xi}$, so that the dual axis $\dq{\vect{\ell}}$, i.e. both the direction and the moment of the screw axis, remains constant.
Similarly, the dual scalar part $\cos(\dq{\vartheta}/2)$ gives $\dot{\dq{\vartheta}} = -K_p\dq{\vartheta}$, whose real and dual parts are $\dot\vartheta = -K_p\vartheta$ and $\dot h = -K_p h$.
Lastly, $\dq{q}(t) = \dq{q}_e(t)^{*} \otimes \dq{q}_d$ is the point of the ScLERP~\eqref{eq:dq_sclerp} at $\tau = 1 - \vartheta(t)/\vartheta(0)$, where the fraction $1 - \vartheta(t)/\vartheta(0)$ of the path has been covered.
\end{proof}

The proposition excludes $\vartheta(0) = \pi$, which is discussed in Remark~\ref{rem:topology}, and $\vartheta(0) = 0$, i.e. a pure translation, where $\vect{d}_e = \vect{p}_e$ and the law reduces to $\dot{\vect{p}} = K_p(\vect{p}_d - \vect{p})$.

With the decoupled error and $\vect{e}_o = \vect{\theta}_e$, the law $\dot{\vect{p}} = K_p\vect{e}_p$, $\vect{\omega} = K_p\vect{e}_o$ gives $\dot{\vect{p}} = K_p(\vect{p}_d - \vect{p})$, and the orientation obeys Proposition~\ref{thm:quat_stability}.
Consequently, with the decoupled law both the TCP distance and the rotation angle decay as $e^{-K_p t}$.
With the coupled law, instead, the rotation angle decays in the same way, while the TCP distance decreases along the screw motion but not as a pure exponential.

Algorithm~\ref{alg:se3_error} collects the computation of the coupled error.

\begin{algorithm}[t]
\caption{Pose error with dual quaternions}
\label{alg:se3_error}
\begin{algorithmic}[1]
\REQUIRE Current pose $\dq{q}$, desired pose $\dq{q}_d$,
         tolerance $\delta_{\vartheta}$
\ENSURE  Spatial twist error $(\vect{d}_e, \vect{\theta}_e)$
\STATE $\dq{q}_e \gets \dq{q}_d \otimes \dq{q}^{\,*}$
  \hfill (real part $q_{e,r}$, dual part $q_{e,t}$)
\IF{$\eta_{e,r} < 0$}
  \STATE $\dq{q}_e \gets -\dq{q}_e$
    \hfill (shorter screw, cf.~\eqref{eq:quat_sign})
\ENDIF
\STATE $(0, \vect{p}_e) \gets 2\, q_{e,t} \otimes q_{e,r}^*$
\STATE $\vartheta \gets 2\,\atantwo(\|\vect{\epsilon}_{e,r}\|, \eta_{e,r})$
\IF{$\vartheta < \delta_{\vartheta}$}
  \STATE $\vect{\theta}_e \gets 2\,\vect{\epsilon}_{e,r}$;\quad
         $\vect{d}_e \gets \vect{p}_e$
    \hfill (pure-translation branch)
\ELSE
  \STATE $\vect{\ell} \gets \vect{\epsilon}_{e,r} /
                            \|\vect{\epsilon}_{e,r}\|$
  \STATE $h \gets \vect{p}_e^\top \vect{\ell}$
  \STATE $\vect{m} \gets \tfrac{1}{2}\bigl(
           \vect{p}_e \times \vect{\ell}
           + (\vect{p}_e - h\,\vect{\ell})\cot(\vartheta/2)\bigr)$
  \STATE $\vect{\theta}_e \gets \vartheta\,\vect{\ell}$;\quad
         $\vect{d}_e \gets \vartheta\,\vect{m} + h\,\vect{\ell}$
\ENDIF
\STATE \textbf{return} $\vect{d}_e,\; \vect{\theta}_e$
\end{algorithmic}
\end{algorithm}

\subsection{Implementation Notes}
\label{subsec:dq_implementation}

\paragraph{Frame of the twist.}
The pair $(\vect{d}_e, \vect{\theta}_e)$ returned by Algorithm~\ref{alg:se3_error} coincides in value with a spatial twist.
In particular, $\vect{d}_e$ corresponds to the velocity of the body point that instantaneously coincides with the origin of the world frame, and not to the velocity of the TCP.
If the robot accepts the velocity of the TCP, e.g. through the geometric Jacobian of a manipulator, the command must be converted as $\dot{\vect{p}} = K_p(\vect{d}_e + \vect{\theta}_e \times \vect{p})$, where $\vect{p}$ is the position of the TCP.
Using $\vect{d}_e$ directly as the TCP velocity produces a wrong motion whenever $\vect{\theta}_e \times \vect{p} \neq \vect{0}$.
If a body twist is required instead, the error should be computed from $\dq{q}^{\,*} \otimes \dq{q}_d$, i.e. with the relative pose expressed in the body frame.

\paragraph{The pure-translation branch.}
The direction $\vect{\ell}$ in~\eqref{eq:dq_screw_axis} and the cotangent in~\eqref{eq:dq_screw_m} are not defined for $\vartheta = 0$.
The limit is finite, since $\vect{d}_e \to \vect{p}_e$, but the direct evaluation of~\eqref{eq:dq_screw_m} in floating point fails near $\vartheta = 0$.
Therefore, the pure-translation branch of Algorithm~\ref{alg:se3_error} is required.
With a threshold $\delta_{\vartheta}$ of the order of $10^{-6}$, it introduces an error on $\vect{d}_e$ of the order of $\vartheta\|\vect{p}_e\|/2$, which is negligible in practice.

\paragraph{Normalisation.}
Numerical drift violates both conditions in~\eqref{eq:dq_unit_constraints}.
However, the translation is recovered from~\eqref{eq:dq_translation} only when both conditions hold.
Consequently, renormalising only $q_r$ is not enough, and the orthogonality $q_r \cdot q_t = 0$ must be restored as well.
A simple projection that restores both, without changing the translation $\vect{p} = \Im(2\, q_t \otimes q_r^{-1})$, is
\begin{equation}
  q_t \gets \frac{1}{\|q_r\|}\Bigl(q_t - \frac{q_r \cdot q_t}{\|q_r\|^2}\, q_r\Bigr),
  \qquad
  q_r \gets \frac{q_r}{\|q_r\|},
  \label{eq:dq_renormalise}
\end{equation}
where the update of $q_t$ uses the value of $q_r$ before its normalisation.

\paragraph{The antipodal configuration.}
The discontinuity discussed in Remark~\ref{rem:topology} applies to the sign convention $\eta_{e,r} \geq 0$ as well, and the hysteresis of Sec.~\ref{subsec:quat_implementation} is advisable near $\eta_{e,r} = 0$.

\subsection{Synthesis: One Recipe, Three Algebras}
\label{subsec:synthesis}

Table~\ref{tab:recipe_synthesis} collects the three instantiations of the recipe side by side.
The rows are the ingredients and the columns are the three algebras.
The table shows that the method does not change from one column to the next.
The representation is a unit-norm element of an algebra, and the relative configuration is the target times the conjugate of the current configuration.
The connecting motion is this relative element raised to the power $\tau$ and composed with the current configuration.
Lastly, the error is its logarithm, doubled whenever a half-angle convention is used.
The additional complexity of $\SEgrp(3)$ is confined to the algebra, while the control design is unchanged.

\begin{table}[t]
\centering
\caption{The same three-step recipe, instantiated on three spaces. $\log$ denotes the logarithmic map of the corresponding algebra.}
\label{tab:recipe_synthesis}
\small
\begin{tabular}{llll}
\toprule
 & \textbf{Planar} ($\Sph^1$)
 & \textbf{Spatial} ($\Sph^3$)
 & \textbf{Full pose} ($\SEgrp(3)$) \\
\midrule
Algebra
  & $\C$
  & $\Quat$
  & $\DQuat$ \\
Unit element
  & $z = e^{i\theta}$
  & $q = (\eta, \vect{\epsilon})$
  & $\dq{q} = q_r + \du\, q_t$ \\
Constraint
  & $|z| = 1$
  & $\|q\| = 1$
  & $\|q_r\|=1,\; q_r\cdot q_t = 0$ \\
Relative config.
  & $z_e = z_d \bar{z}$
  & $q_e = q_d \otimes q^*$
  & $\dq{q}_e = \dq{q}_d \otimes \dq{q}^{\,*}$ \\
Connecting motion
  & SLERP, $z_e^{\,\tau}\, z$
  & SLERP, $q_e^{\,\tau} \otimes q$
  & ScLERP, $\dq{q}_e^{\,\tau} \otimes \dq{q}$ \\
Path shape
  & circular arc
  & great-circle arc
  & screw \\
Error
  & $\Im\log z_e$
  & $2\,\Im\log q_e$
  & $2\,\Im\log \dq{q}_e$ \\
Error lives in
  & $\R$
  & $\R^3 \cong \solie(3)$
  & $\R^6 \cong \selie(3)$ \\
Algorithm
  & Alg.~\ref{alg:2d_error}
  & Alg.~\ref{alg:3d_error}
  & Alg.~\ref{alg:se3_error} \\
\bottomrule
\end{tabular}
\end{table}

\section{Case Studies}
\label{sec:case_studies}

This section illustrates the errors derived in Sec.~\ref{sec:2d_rotations}--\ref{sec:dual_quaternions} through three simulations of increasing complexity, on $\Sph^1$, $\Sph^3$ and $\SEgrp(3)$, respectively.

\subsection{Setup}
\label{subsec:ex_setup}

All the simulations are carried out in MuJoCo~\citep{Todorov2012}, with a time step of \SI{1}{\milli\second}, and the controllers run at \SI{500}{\hertz}, i.e. the control rate of the UR5e.
In all cases the proportional gain is $K_p = \SI{1}{\per\second}$.
The robots are velocity controlled.
In particular, the controller computes the commanded velocities with the kinematic laws of Sec.~\ref{sec:2d_rotations}--\ref{sec:dual_quaternions}, and a proportional velocity servo on each joint converts them into torques, within the torque limits of the actuators.
Consequently, unlike the analysis of the previous sections, the simulations include the dynamics of the robot, the finite bandwidth of the servos and the torque limits.

For the manipulator, the UR5e model of MuJoCo Menagerie~\citep{Zakka2022} is adopted, with a cylindrical tool of length $L$ mounted on the flange and the TCP at its tip.
Gravity is compensated, and the servo gains are \SI{300}{\newton\metre\second\per\radian} for the shoulder and elbow joints and \SI{30}{\newton\metre\second\per\radian} for the three wrist joints, with the torque limits of the model, i.e. \SI{150}{\newton\metre} and \SI{28}{\newton\metre}.
With these gains, the bandwidth of the velocity loops is above \SI{70}{\radian\per\second} in all the configurations considered, i.e. much larger than $K_p$.
The commanded twist is mapped to the joint velocities through the damped least-squares inverse of the geometric Jacobian of the TCP, i.e. $J^\top(JJ^\top + \lambda^2 I)^{-1}$, where $J$ is the Jacobian and $\lambda = 10^{-3}$, and the joint velocities are not limited.
Self-collisions are not simulated, since none of the errors compared in this work accounts for them.
In all the MuJoCo frames, the $x$, $y$ and $z$ axes of a frame are drawn in red, green and blue, the solid frame is the current one and the transparent frame is the desired one, the green dot is the initial position, and the path is drawn up to the instant of the panel, in the colour of the controller in the plots.

For orientation regulation, four errors $\vect{e}_o$ are compared, each used in the law $\vect{\omega} = K_p\vect{e}_o$:
\begin{itemize}
  \item \textbf{Log map}, i.e. $\vect{\theta}_e$ in~\eqref{eq:quat_log_robust};
  \item \textbf{Quaternion vector part}, i.e. $2\vect{\epsilon}_e$~\citep{Yuan1988};
  \item \textbf{Rotation-matrix columns}, i.e. $\tfrac{1}{2}\sum_{i} \vect{r}_i \times \vect{r}_{d,i}$~\citep{Caccavale1998};
  \item \textbf{Euler ZYZ}, i.e. $E(\vect{\phi})\,\mathrm{wrap}(\vect{\phi}_d - \vect{\phi})$~\citep{Caccavale1998,Campa2009}.
\end{itemize}
In the last item, $\vect{\phi}, \vect{\phi}_d \in \R^3$ are the current and desired ZYZ angles, $E(\vect{\phi}) \in \R^{3\times3}$ maps the angle rates to the angular velocity, and $\mathrm{wrap}(\cdot)$ maps each component to $[-\pi, \pi)$.
The angle--axis error $\sin\vartheta\,\vect{u}$ of~\citep[Ch.~3]{Siciliano2009} coincides with the rotation-matrix error (Sec.~\ref{subsec:quat_stability}), and therefore it is not reported separately.
For a fair comparison, all the methods share the gain, the initial and desired orientations, and the comparison metric, i.e. the rotation angle between the current and the desired orientation, computed with~\eqref{eq:quat_log_robust}.

\subsection{Differential-Drive Robot (\texorpdfstring{$\Sph^1$}{S1})}
\label{subsec:ex_mobile}

The goal of this simulation is to show the effect of angle wrapping on the planar orientation error.
The robot is the PAL Robotics PMB-2, i.e. the mobile base of the TIAGo model of MuJoCo Menagerie~\citep{Zakka2022}, without torso, arm and head.
It has two actuated wheels of radius \SI{9.85}{\centi\metre}, at a distance of \SI{40.4}{\centi\metre}, and four passive casters, and it moves on a flat floor with friction.
A velocity servo on each wheel converts the commanded wheel speed into a torque, with a gain of \SI{20}{\newton\metre\second\per\radian} and a torque limit of \SI{40}{\newton\metre}.
The commanded forward speed is constant, $v_f = \SI{0.2}{\metre\per\second}$, and the heading $\theta$ is regulated by $\omega = K_p\theta_e$.
The pair $(v_f, \omega)$ is converted into the two wheel speeds through the kinematics of the differential drive.
The heading is measured in $(-\pi, \pi]$, as returned by typical odometry modules, and the simulation lasts \SI{8}{\second}.
Two errors are compared, i.e. the naive difference $\theta_d - \theta$ and the logarithmic error~\eqref{eq:cn_theta_e}.
The initial heading is $\theta(0) = -0.9\pi$ and the desired one is $\theta_d = 0.9\pi$, so that the two headings differ by $0.2\pi$, i.e. \SI{36}{\degree}, across the discontinuity at $\pm\pi$.

\begin{figure}[t]
  \centering
  \makebox[0.163\linewidth]{\small $t = \SI{0}{\second}$}\makebox[0.163\linewidth]{\small $t = \SI{0.4}{\second}$}\makebox[0.163\linewidth]{\small $t = \SI{0.8}{\second}$}\makebox[0.163\linewidth]{\small $t = \SI{1.2}{\second}$}\makebox[0.163\linewidth]{\small $t = \SI{1.6}{\second}$}\makebox[0.163\linewidth]{\small $t = \SI{2.4}{\second}$}\\
  \includegraphics[width=0.163\linewidth]{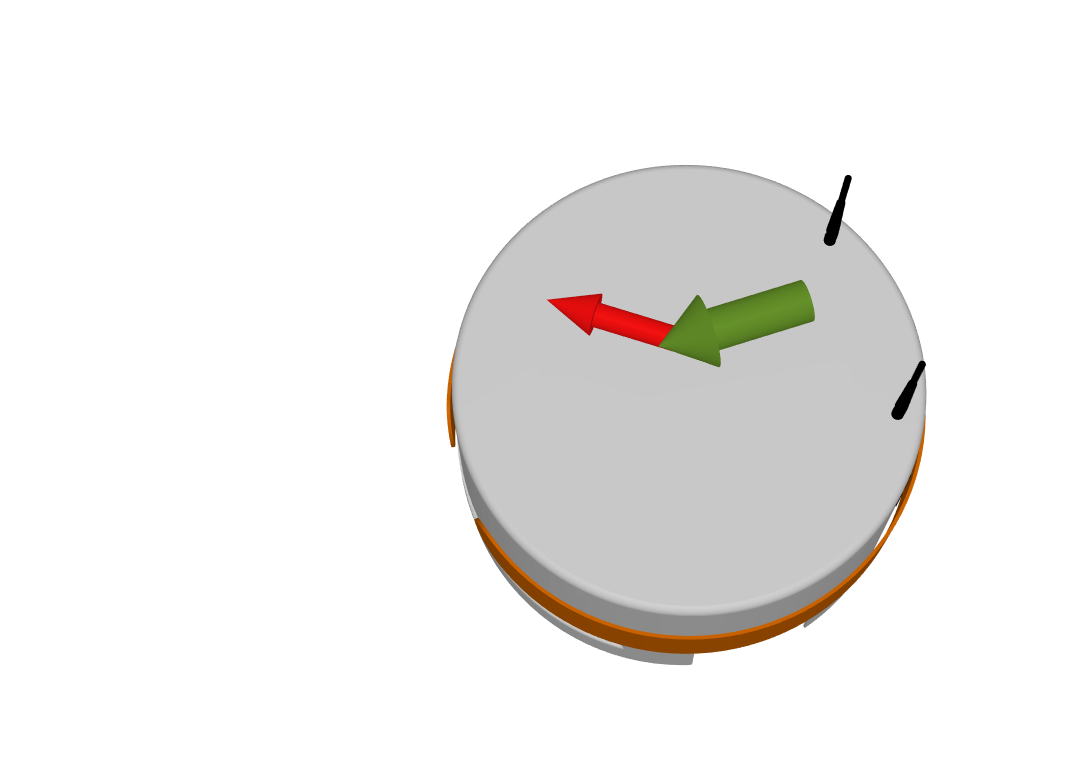}%
  \includegraphics[width=0.163\linewidth]{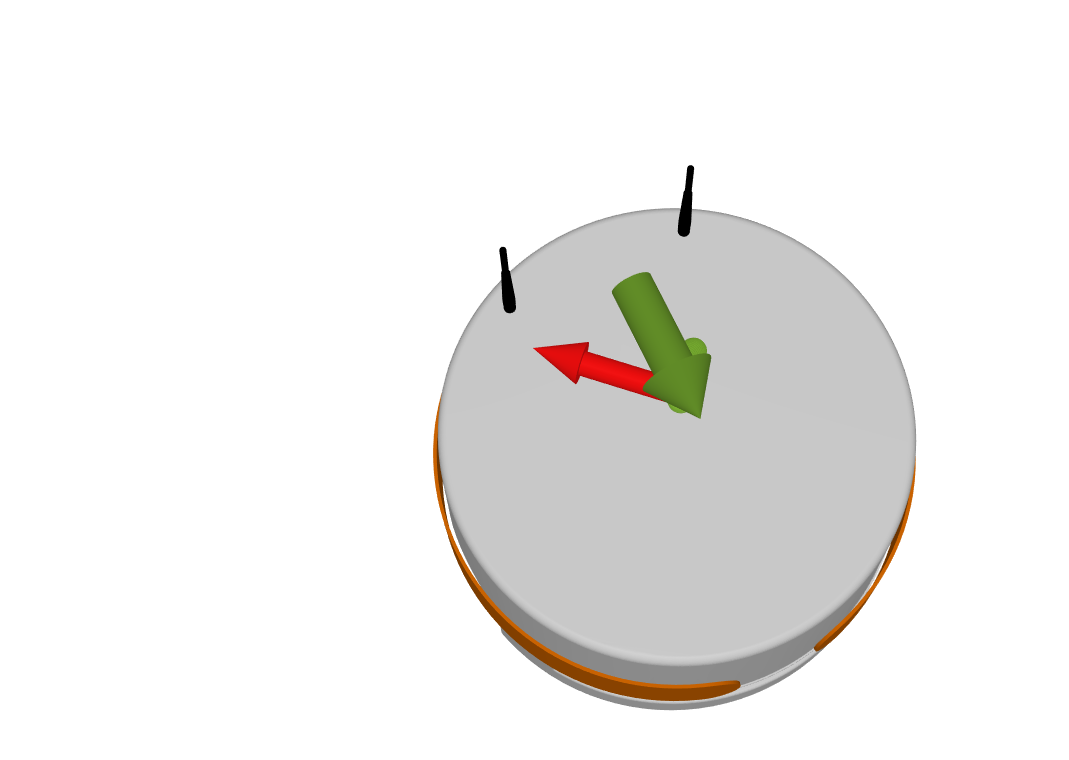}%
  \includegraphics[width=0.163\linewidth]{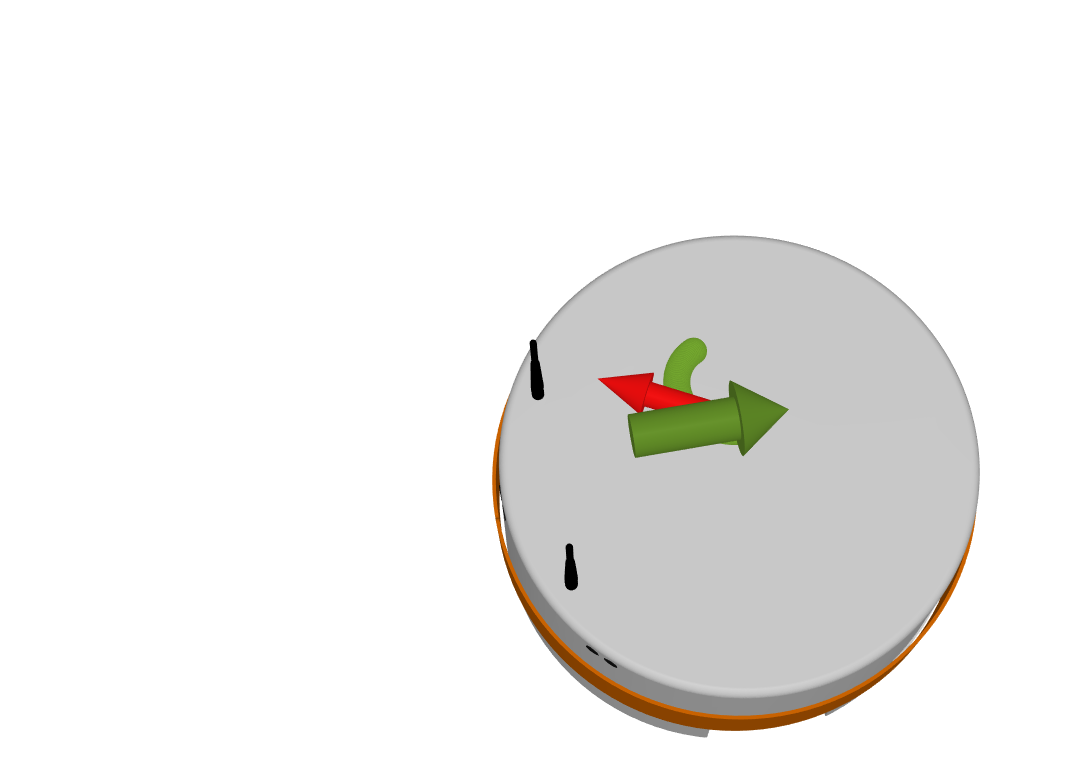}%
  \includegraphics[width=0.163\linewidth]{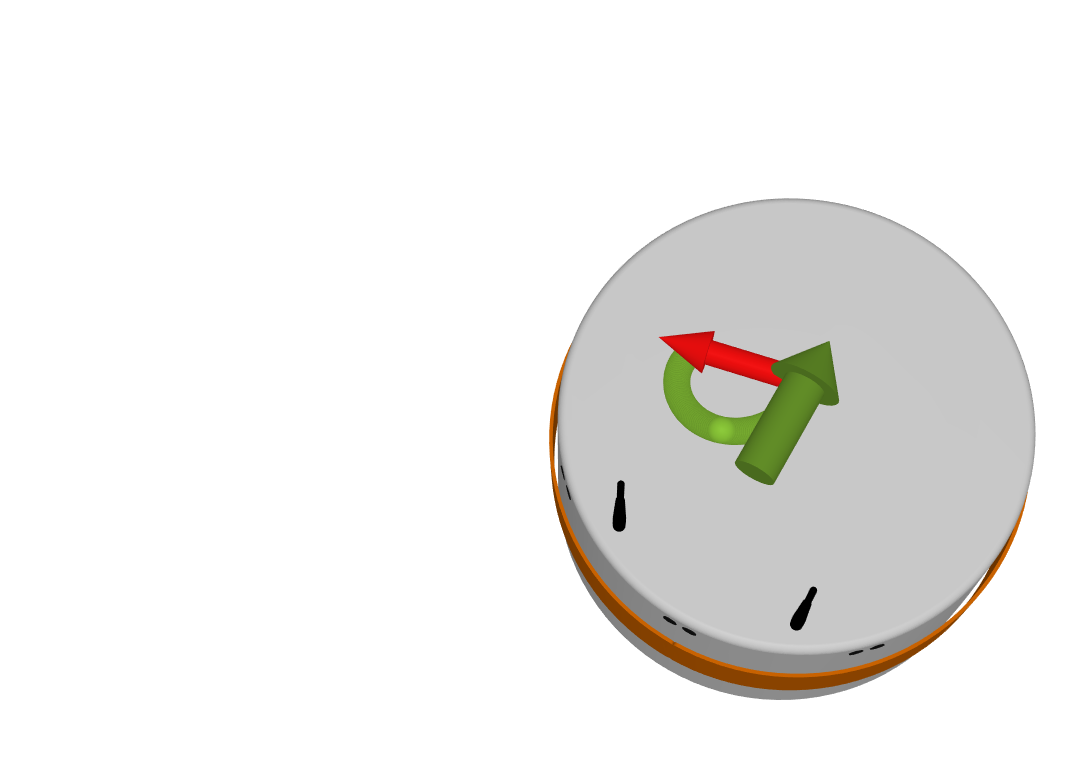}%
  \includegraphics[width=0.163\linewidth]{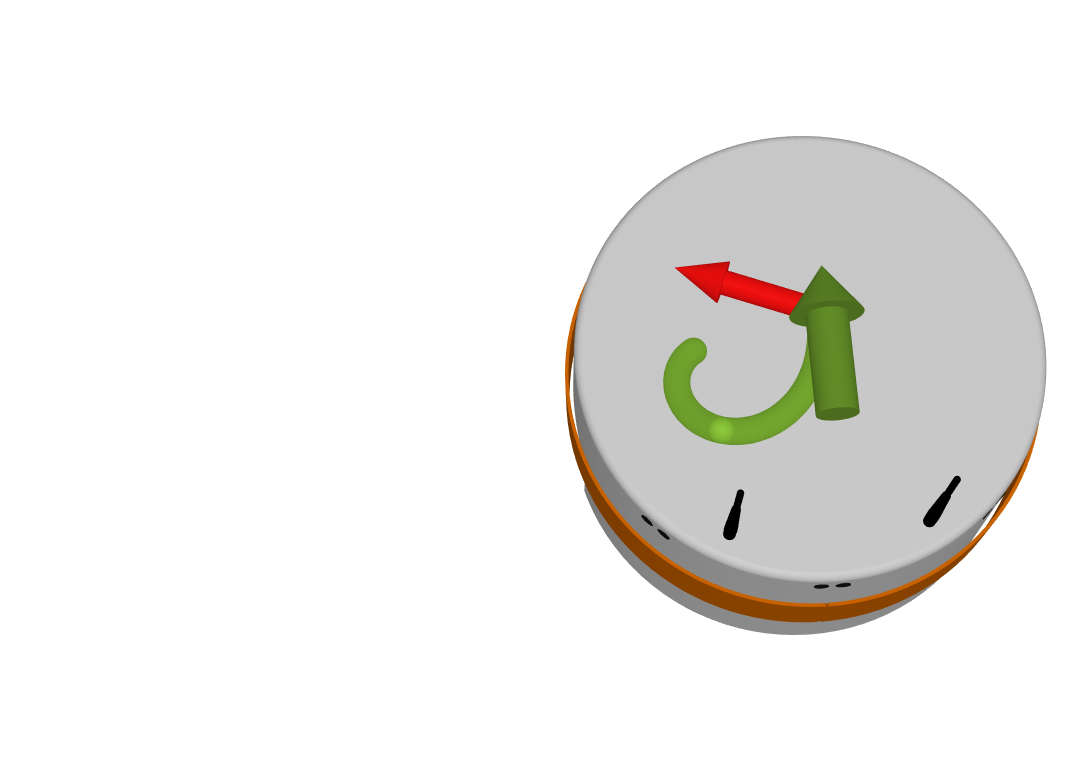}%
  \includegraphics[width=0.163\linewidth]{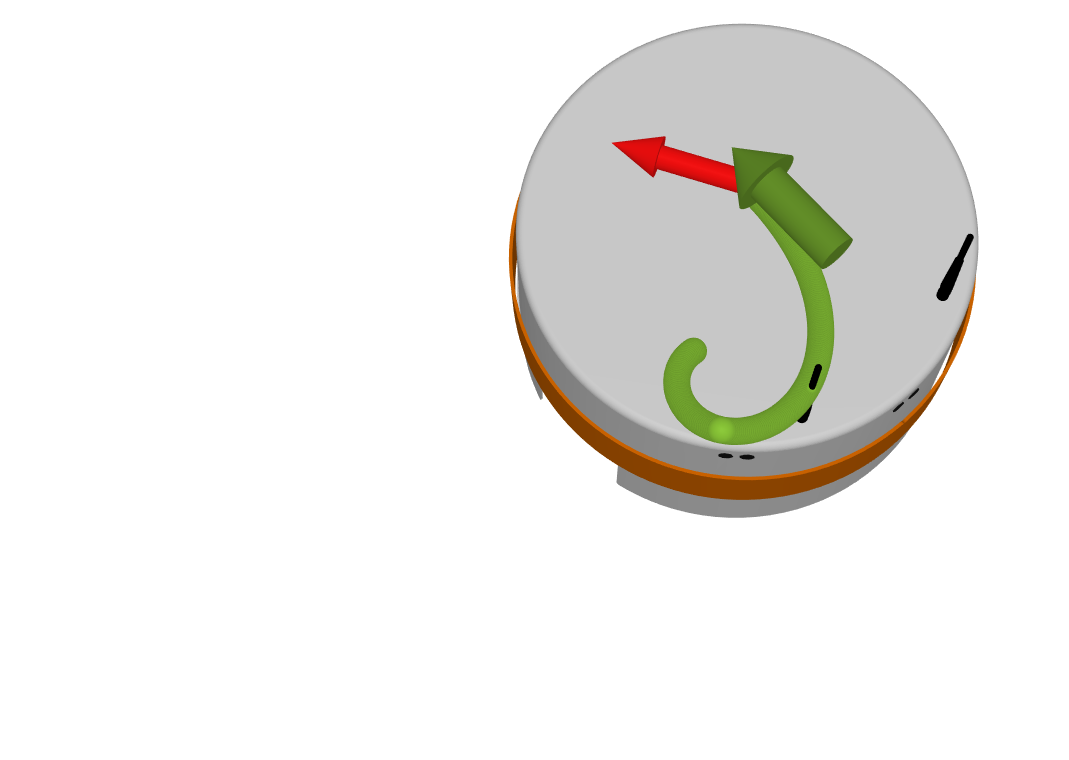}\\
  {\small (a) naive $\theta_d-\theta$}\\[4pt]
  \includegraphics[width=0.163\linewidth]{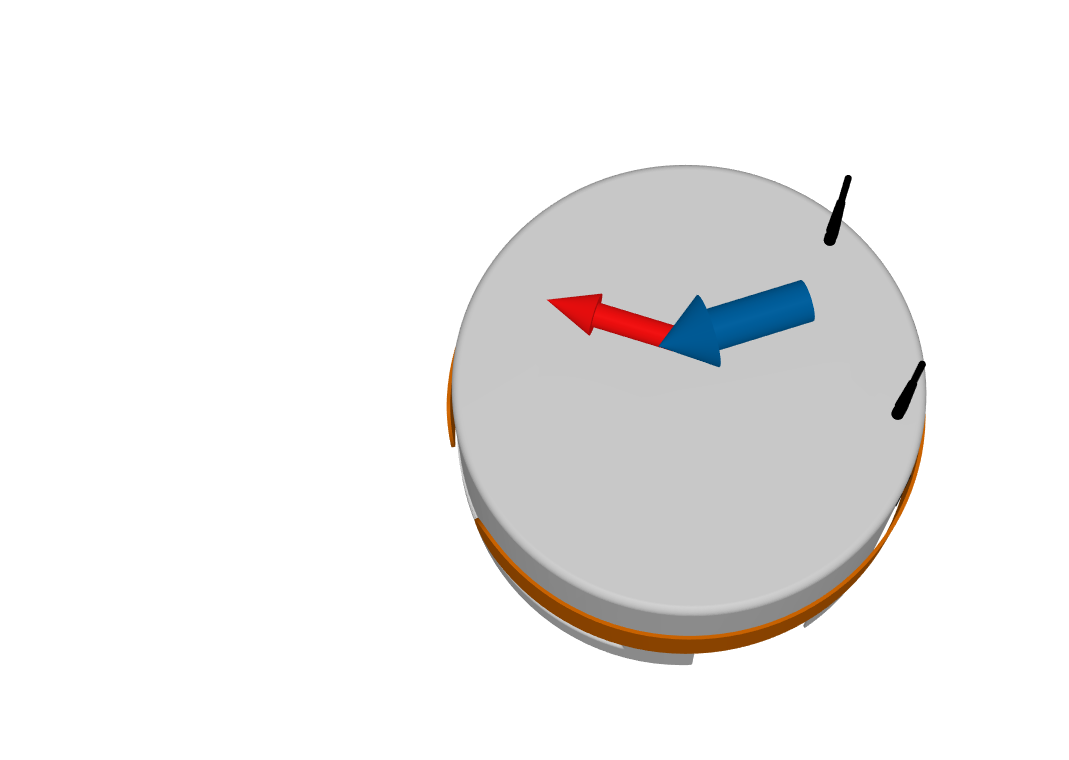}%
  \includegraphics[width=0.163\linewidth]{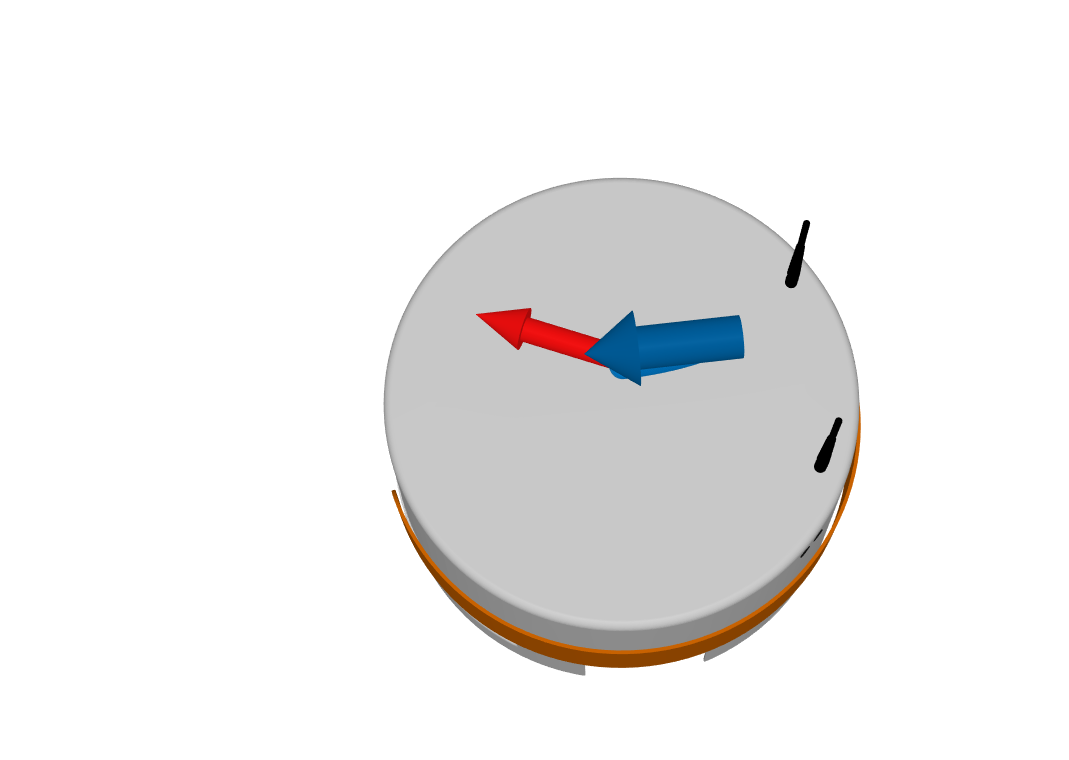}%
  \includegraphics[width=0.163\linewidth]{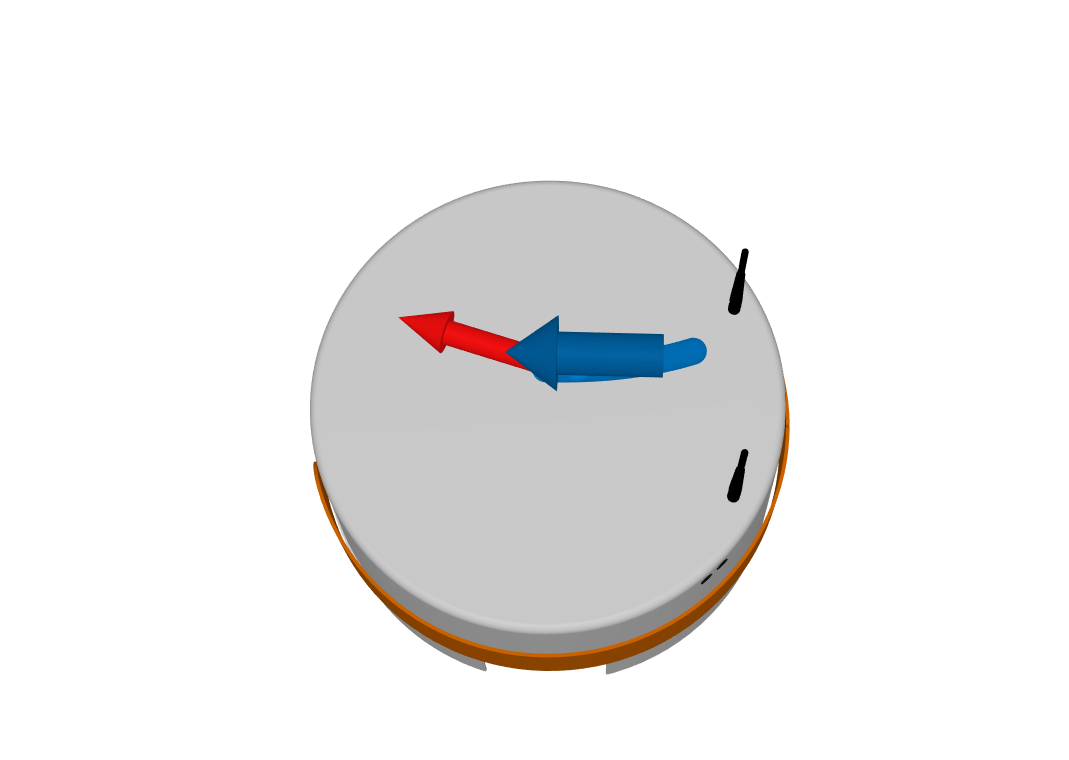}%
  \includegraphics[width=0.163\linewidth]{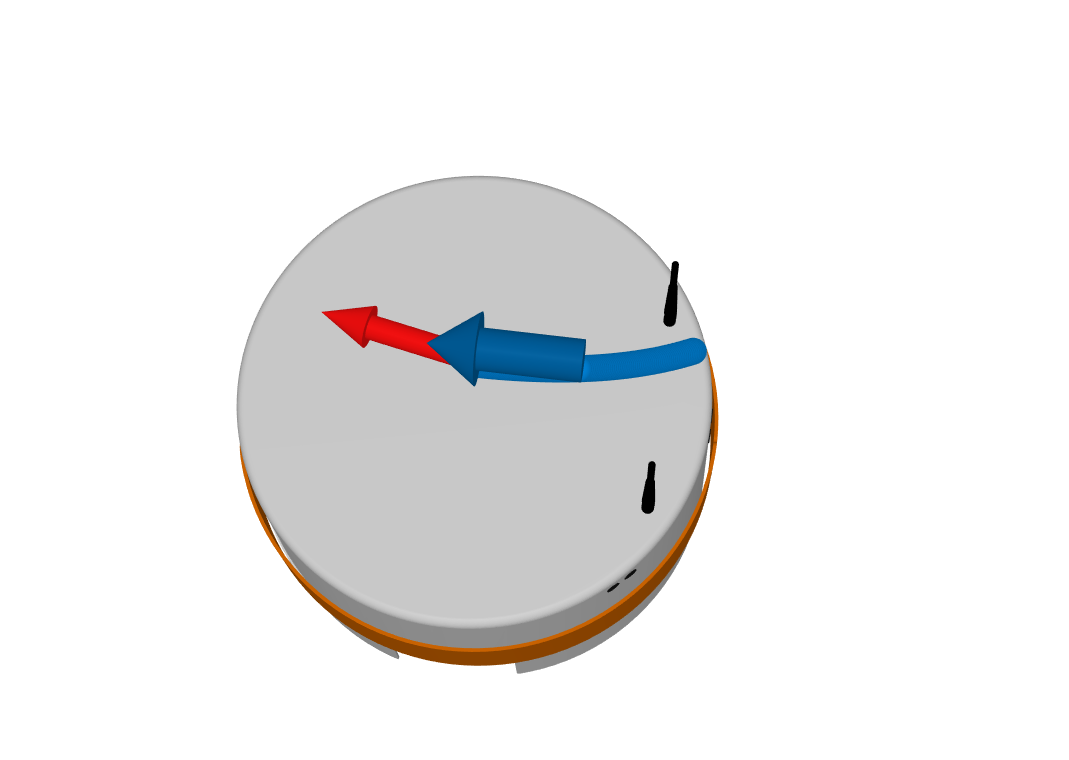}%
  \includegraphics[width=0.163\linewidth]{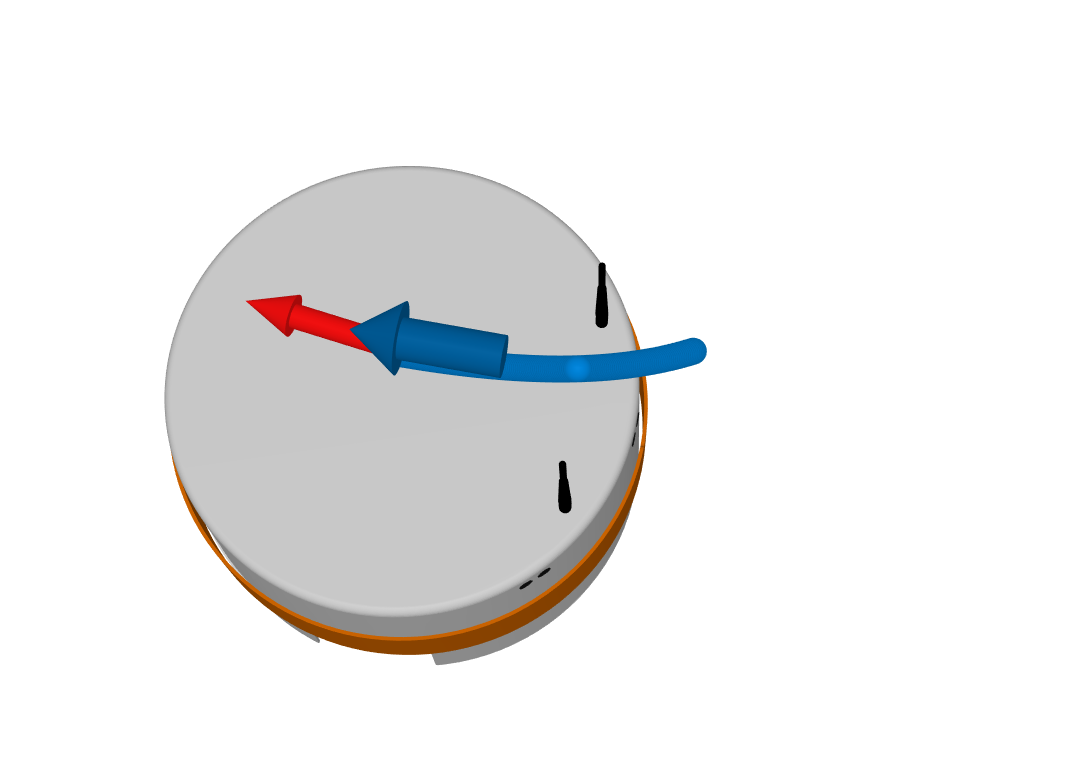}%
  \includegraphics[width=0.163\linewidth]{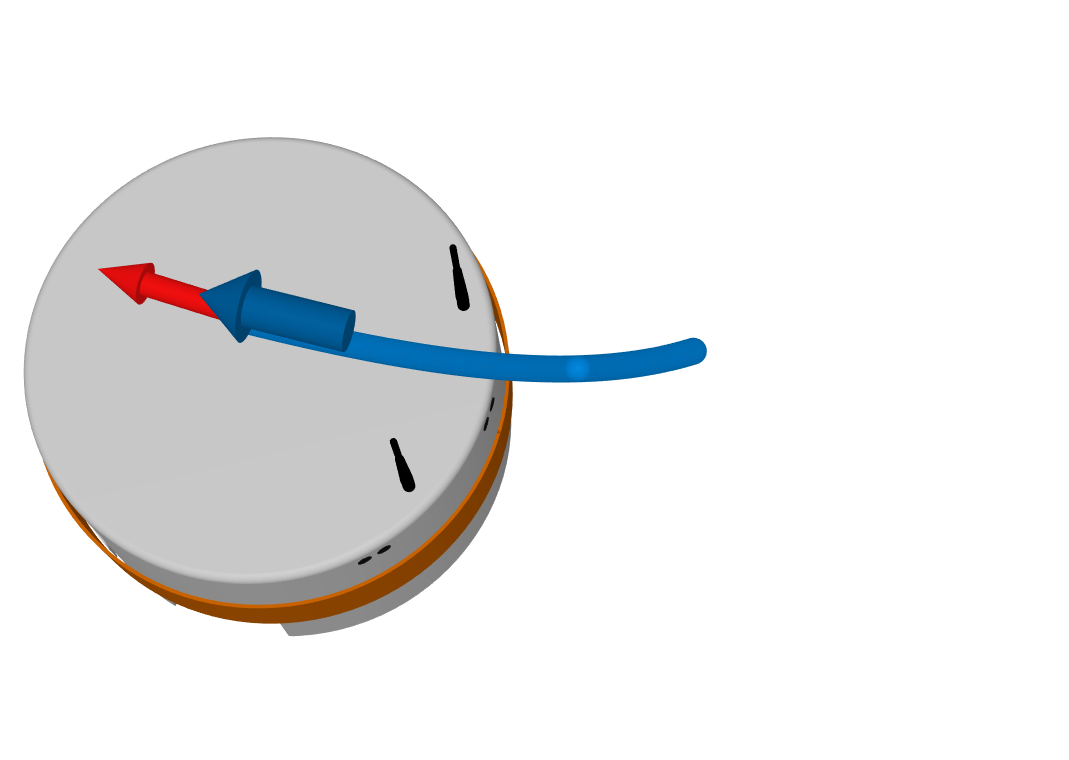}\\
  {\small (b) log map}\\[6pt]
  \begin{tikzpicture}
  \begin{axis}[paper, scale only axis, width=0.43\linewidth, height=0.22\linewidth,
      xlabel={$x$ [m]}, ylabel={$y$ [m]},
      xmin=-1.7, xmax=0.25, ymin=-0.18, ymax=0.82]
    \addplot[cNaive] table[x=xNaive, y=yNaive] {data/mobile_path.csv};
    \addplot[cLog] table[x=xLog, y=yLog] {data/mobile_path.csv};
    \addplot[cNaive, -{Stealth[length=5pt]}, line width=0.8pt,
        quiver={u=\thisrow{uNaive}, v=\thisrow{vNaive}, scale arrows=0.13}, forget plot]
      table[x=xNaive, y=yNaive] {data/mobile_arrows.csv};
    \addplot[cLog, -{Stealth[length=5pt]}, line width=0.8pt,
        quiver={u=\thisrow{uLog}, v=\thisrow{vLog}, scale arrows=0.13}, forget plot]
      table[x=xLog, y=yLog] {data/mobile_arrows.csv};
    \addplot[only marks, mark=*, mark size=2pt, green!50!black, forget plot] coordinates {(0,0)};
  \end{axis}
\end{tikzpicture}\hfill
\begin{tikzpicture}
  \begin{axis}[paper, scale only axis, width=0.40\linewidth, height=0.22\linewidth,
      xlabel={Time [s]}, ylabel={Heading error [deg]},
      xmin=0, xmax=8, ymin=0, ymax=190, ytick={0,45,90,135,180}, legend pos=north east]
    \addplot[cNaive] table[x=t, y=errNaive] {data/mobile_heading.csv}; \addlegendentry{naive $\theta_d-\theta$}
    \addplot[cLog] table[x=t, y=errLog] {data/mobile_heading.csv}; \addlegendentry{log map}
  \end{axis}
\end{tikzpicture}\\
  \makebox[0.49\linewidth]{\small (c) path}\makebox[0.49\linewidth]{\small (d) heading error}
  \caption{Heading regulation of the PMB-2 base, from $\theta(0) = -0.9\pi$ to $\theta_d = 0.9\pi$. (a), (b) MuJoCo frames, with the current (dark) and the desired (red) heading. (c) Path of the base from the green dot, with the heading as arrows. (d) Heading error.}
  \label{fig:2d_experiment}
\end{figure}
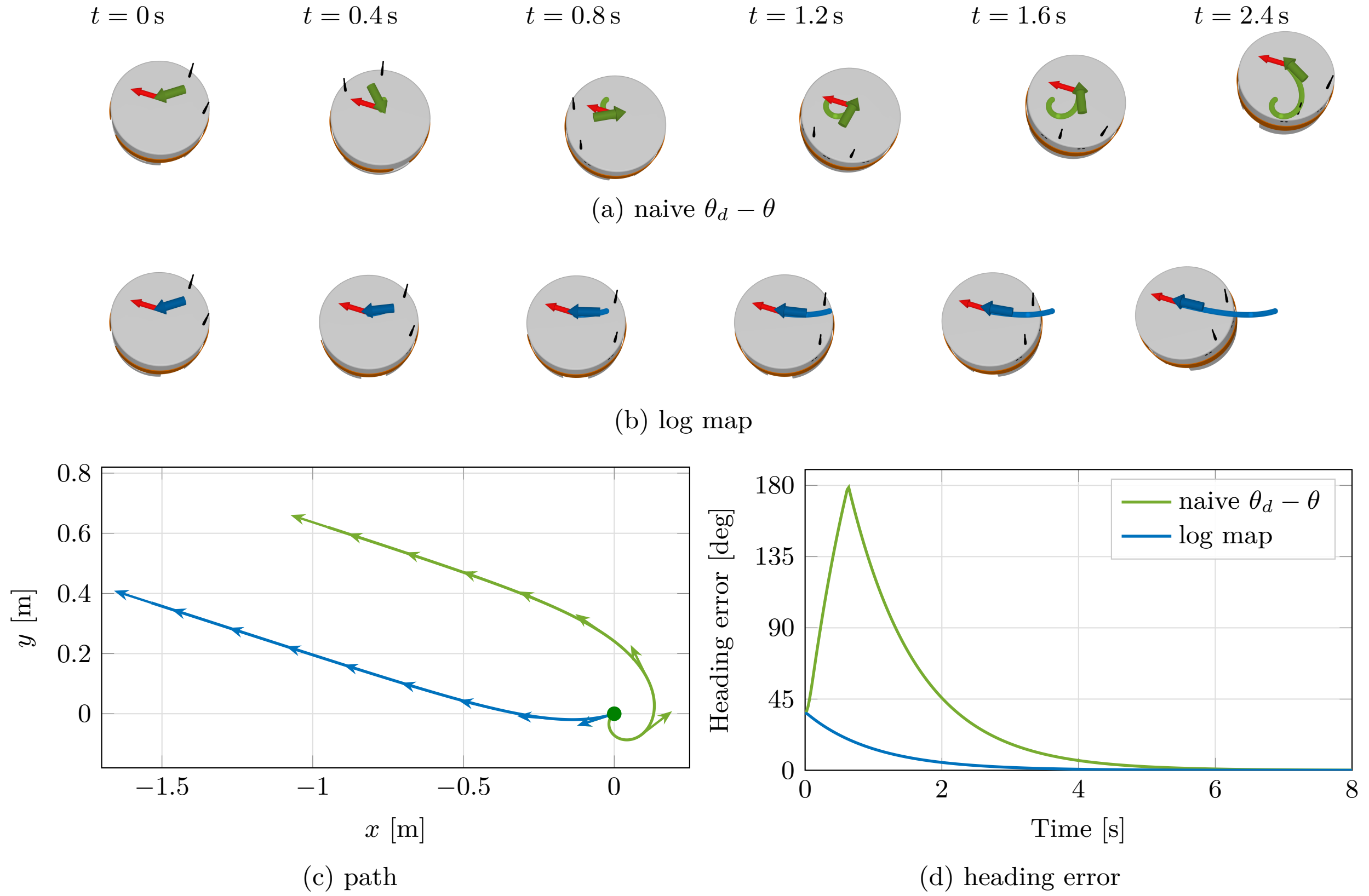

Fig.~\ref{fig:2d_experiment} shows the motion of the robot, its path and the heading error.
The naive difference is initially $1.8\pi$, and the robot turns the long way, i.e. by \SI{324}{\degree} instead of \SI{36}{\degree}.
The heading error therefore grows up to \SI{180}{\degree} before decreasing, and the robot draws a loop.
Moreover, the initial command is \SI{5.65}{\radian\per\second}, i.e. nine times the command of the logarithmic error.
The logarithmic error, instead, turns the robot by \SI{36}{\degree} across the discontinuity, and the heading error decays exponentially.
It is worth underlining that both errors eventually reach the target, with a heading error of \SI{0.11}{\degree} and \SI{0.01}{\degree} after \SI{8}{\second}, respectively.
Therefore, the naive difference does not destabilise the loop, but it does not select the shorter rotation.
Lastly, the logarithmic error and the wrapped difference~\eqref{eq:cn_wrapped} coincide to machine precision, as expected from Sec.~\ref{subsec:cn_error}.

\subsection{Manipulator, Orientation Regulation (\texorpdfstring{$\Sph^3$}{S3})}
\label{subsec:ex_manipulator}

The goal of this simulation is twofold.
On the one hand, it compares the four orientation errors on a large reorientation of a manipulator.
On the other hand, a Monte Carlo campaign quantifies the differences predicted in Sec.~\ref{subsec:quat_stability}.

The UR5e carries a tool of length $L = \SI{0.1}{\metre}$ and starts from the joint configuration $[0.2, -1.9, 1.9,\allowbreak -2.1, 1.4, 0.3]^\top$\,\si{\radian}.
The desired orientation is obtained by rotating the initial one by \SI{135}{\degree} about the axis $[0, -0.3, 1]^\top/\|[0, -0.3, 1]\|$, expressed in the world frame.
The TCP is kept at its initial position by commanding the linear velocity $K_p(\vect{p}(0) - \vect{p})$.
The angular velocity is assigned by each of the four errors, and the simulation lasts \SI{10}{\second}.
The second ZYZ angle is \SI{31.7}{\degree} in the initial orientation and \SI{29.7}{\degree} in the desired one, i.e. both orientations are far from the singularities of the ZYZ representation.
Moreover, with none of the four errors does the arm approach a kinematic singularity, so that the differences between the runs are due to the errors alone.

\begin{figure}[tbp]
  \centering
  \makebox[0.245\linewidth]{\small $t = \SI{0}{\second}$}\makebox[0.245\linewidth]{\small $t = \SI{0.25}{\second}$}\makebox[0.245\linewidth]{\small $t = \SI{0.6}{\second}$}\makebox[0.245\linewidth]{\small $t = \SI{1.5}{\second}$}\\
  \includegraphics[width=0.245\linewidth]{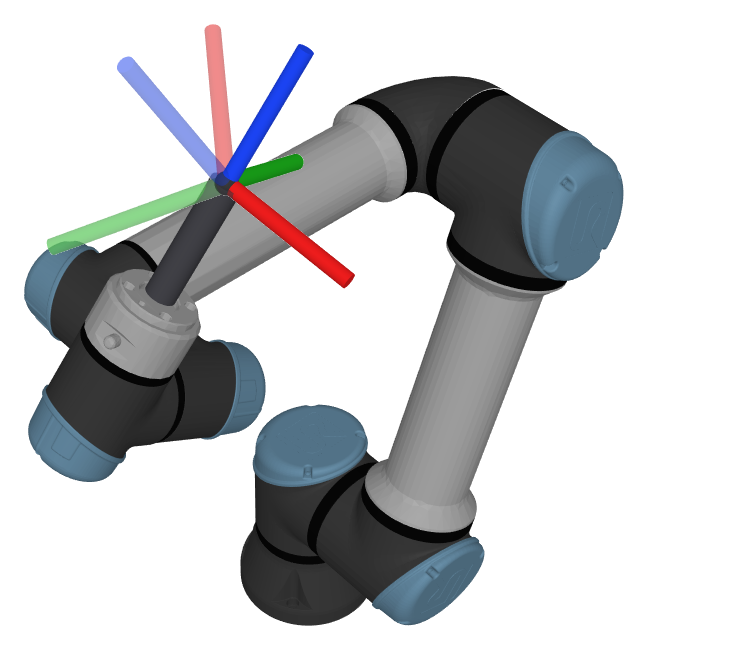}%
  \includegraphics[width=0.245\linewidth]{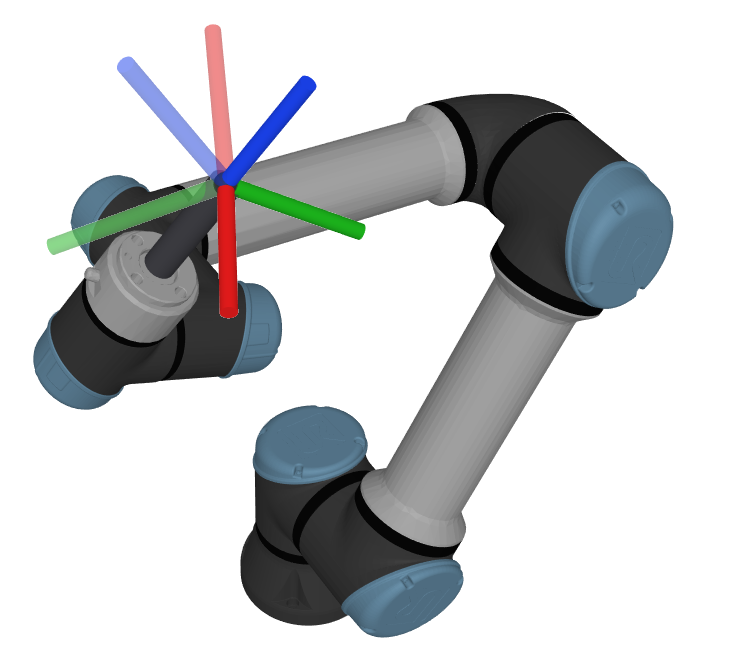}%
  \includegraphics[width=0.245\linewidth]{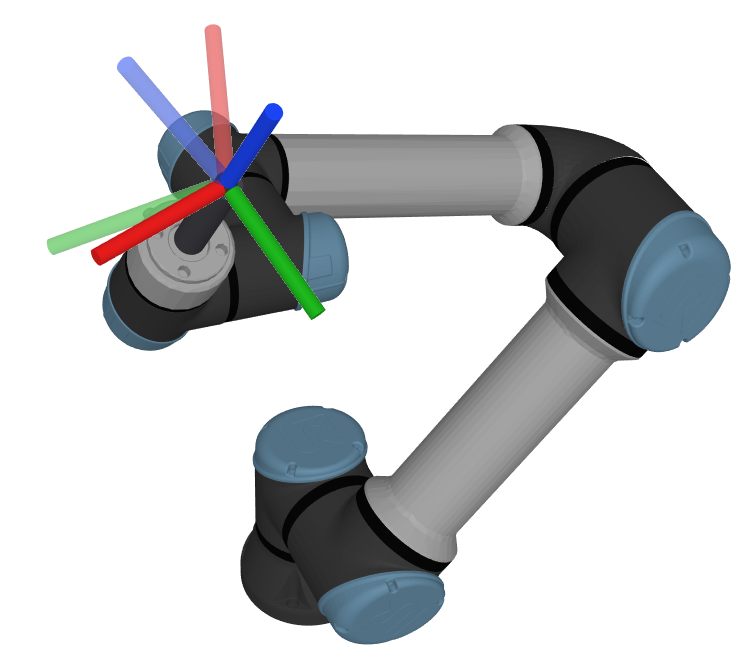}%
  \includegraphics[width=0.245\linewidth]{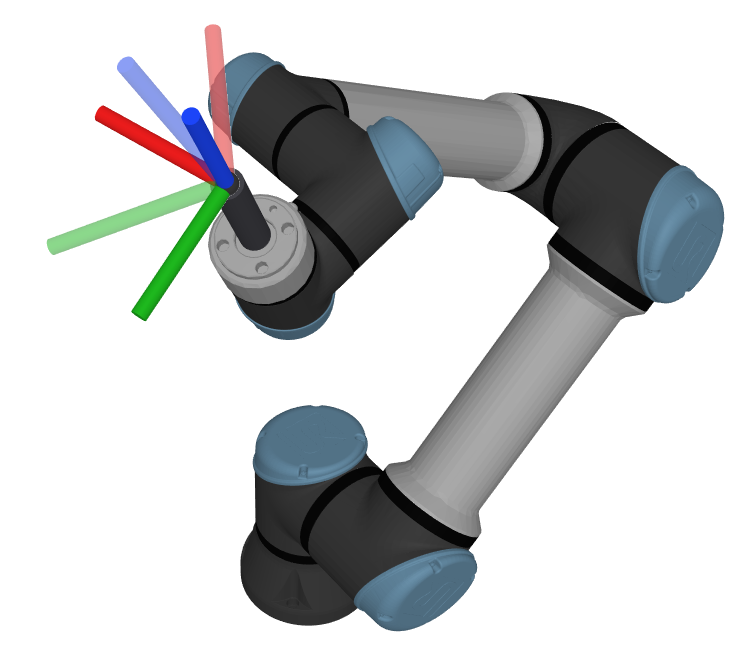}\\
  {\small (a) Euler ZYZ}\\[4pt]
  \includegraphics[width=0.245\linewidth]{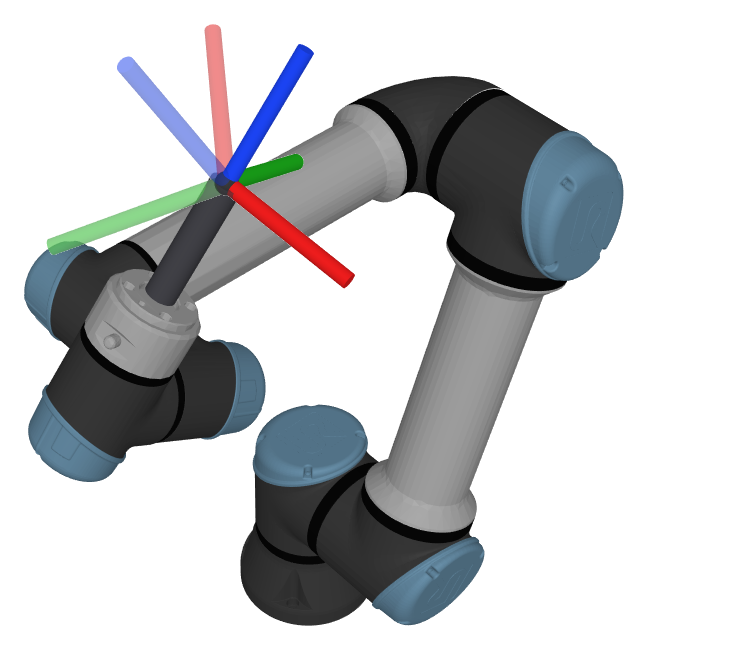}%
  \includegraphics[width=0.245\linewidth]{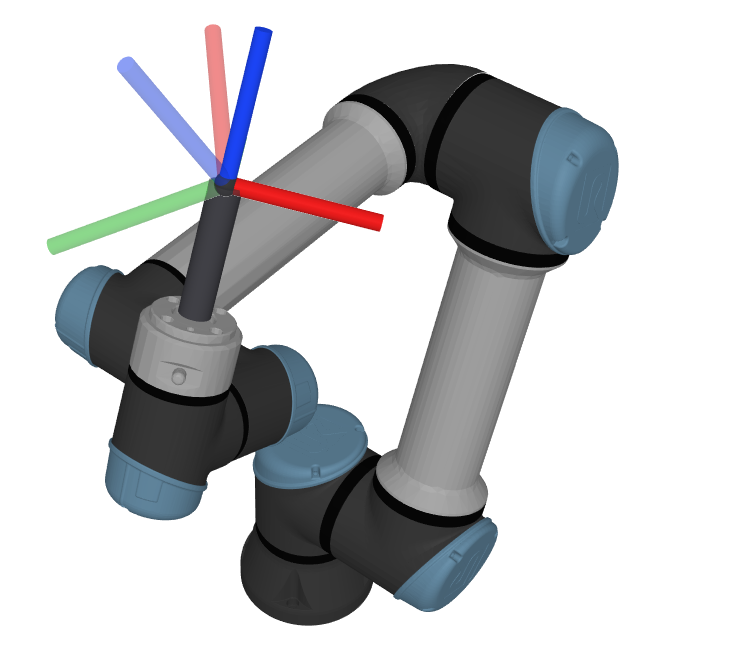}%
  \includegraphics[width=0.245\linewidth]{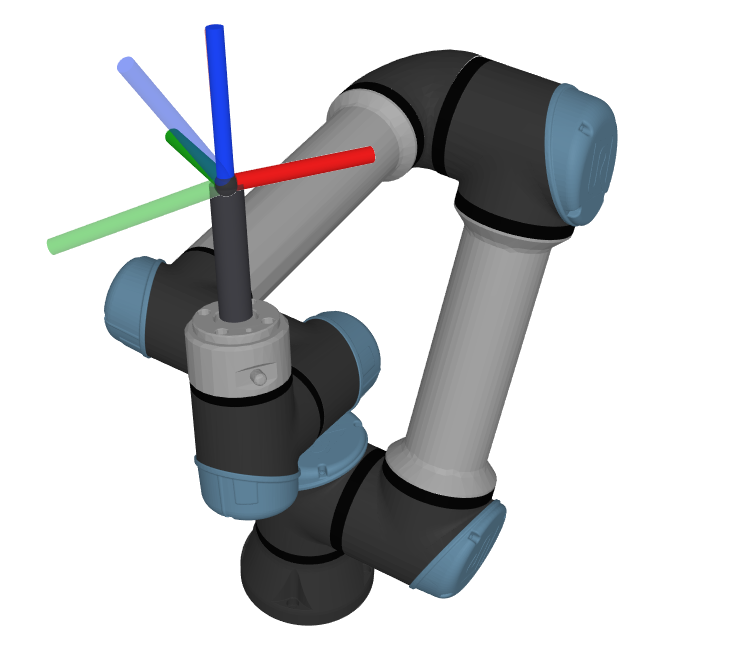}%
  \includegraphics[width=0.245\linewidth]{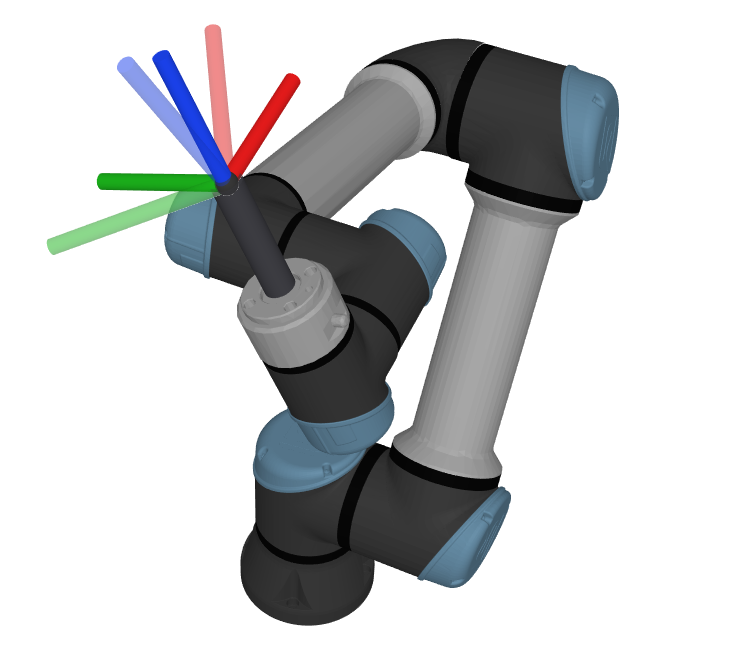}\\
  {\small (b) log map}\\[6pt]
  \begin{tikzpicture}
  \begin{axis}[paper, width=0.5\linewidth, height=0.31\linewidth,
      xlabel={Time [s]}, ylabel={Rotation angle [deg]},
      xmin=0, xmax=8, ymin=0, ymax=190, ytick={0,45,90,135,180},
      legend pos=north east]
    \addplot[cLog]  table[x=t, y=angLog]  {data/orient_angle.csv}; \addlegendentry{log map}
    \addplot[cVec]  table[x=t, y=angVec]  {data/orient_angle.csv}; \addlegendentry{quat.\ vector part}
    \addplot[cCols] table[x=t, y=angCols] {data/orient_angle.csv}; \addlegendentry{rot.\ matrix columns}
    \addplot[cZyz]  table[x=t, y=angZyz]  {data/orient_angle.csv}; \addlegendentry{Euler ZYZ}
  \end{axis}
\end{tikzpicture}\hfill
\begin{tikzpicture}
  \begin{axis}[paper, width=0.5\linewidth, height=0.31\linewidth,
      xlabel={Time [s]}, ylabel={$\|\vect{\omega}\|$ [rad/s]},
      xmin=0, xmax=8, ymin=0, ymax=4.5]
    \addplot[cLog]  table[x=t, y=wLog]  {data/orient_omega.csv};
    \addplot[cVec]  table[x=t, y=wVec]  {data/orient_omega.csv};
    \addplot[cCols] table[x=t, y=wCols] {data/orient_omega.csv};
    \addplot[cZyz]  table[x=t, y=wZyz]  {data/orient_omega.csv};
  \end{axis}
\end{tikzpicture}\\
  \makebox[0.5\linewidth]{\small (c) rotation angle}\makebox[0.5\linewidth]{\small (d) commanded angular velocity}
  \caption{UR5e reorientation by \SI{135}{\degree} with the TCP held in place. (a), (b) MuJoCo frames, seen from above. (c) Rotation angle to the desired orientation. (d) Norm of the commanded angular velocity, with the colours of (c).}
  \label{fig:manip_errors}
\end{figure}

Fig.~\ref{fig:manip_errors}(c)--(d) shows the rotation angle and the norm of the commanded angular velocity.
The log map reaches \SI{1}{\degree} after \SI{4.89}{\second}, with an exponential decay and a maximum command of \SI{2.36}{\radian\per\second}, i.e. $K_p$ times the initial angle.
The vector part follows a similar profile (\SI{5.01}{\second}), with a lower maximum command of \SI{1.85}{\radian\per\second}, since $2\sin(\vartheta/2) < \vartheta$.
The rotation-matrix error is the slowest of the three, since its command is bounded by $K_p\sin\vartheta \leq K_p$, and it reaches \SI{1}{\degree} after \SI{5.61}{\second}.
With these three errors, the tool rotates by \SIrange{135}{137}{\degree} in total, i.e. along the SLERP arc.
The Euler ZYZ error, instead, initially rotates the tool away from the target, and the rotation angle grows from \SI{135}{\degree} to \SI{179.9}{\degree} in \SI{0.23}{\second}, before reaching \SI{1}{\degree} after \SI{5.41}{\second}.
Indeed, the first ZYZ angle has to change from \SI{-7.4}{\degree} to \SI{-179.0}{\degree}, and the straight line in the Euler angles rotates the tool by \SI{231}{\degree} in total.
In other words, as the naive error of Sec.~\ref{subsec:ex_mobile}, the Euler ZYZ error takes the long way around.
It also produces the largest command, i.e. \SI{3.97}{\radian\per\second}.
With all four errors, the TCP stays within \SI{1}{\milli\metre} of its initial position, and the torque limits are reached only during the first \SI{8}{\milli\second}.
Fig.~\ref{fig:manip_errors}(a)--(b) shows the first \SI{1.5}{\second}.
With the log map, the tool turns directly towards the desired orientation.
With the Euler ZYZ error, instead, it turns the opposite way, and reaches the desired orientation from the other side.

To further validate these observations, the same comparison is repeated on 200 pairs of initial and desired orientations, drawn uniformly on $\Sph^3$.
The orientation does not depend on the arm when the commanded angular velocity is realised.
Therefore, to isolate the effect of the error from that of the arm, the campaign is run on a free-floating rigid body, whose angular velocity is set to the commanded one at every control step, for \SI{10}{\second}.
The initial rotation angles range from \SI{51}{\degree} to \SI{180}{\degree}, with a median of \SI{132}{\degree}.
Table~\ref{tab:campaign_orientation} reports the results.
The log map reduces the rotation angle exponentially in all the runs, and it reaches \SI{1}{\degree} within \SI{5.19}{\second} in all of them, i.e. the lowest worst case among the four errors.
Indeed, its norm equals the rotation angle, so that the command is proportional to the remaining rotation and the angle decays as $e^{-K_p t}$, regardless of the initial orientation.
The Euler ZYZ error, instead, moves the orientation away from the target in 39 of the 200 runs, where the rotation angle increases by more than \SI{0.1}{\degree} during the transient, by up to \SI{115}{\degree}.
Moreover, it produces the largest command, i.e. \SI{5.36}{\radian\per\second}.
The vector part and the rotation-matrix error never increase the rotation angle, as predicted in Sec.~\ref{subsec:quat_stability}, since they rotate about the same axis as the log map.
However, their convergence becomes slower as the initial angle grows.
The vector part reaches \SI{1}{\degree} in all runs, with a worst case of \SI{5.43}{\second}.
The rotation-matrix error does not reach \SI{1}{\degree} within \SI{10}{\second} in 5 runs, and integrating $\dot\vartheta = -K_p\sin\vartheta$ shows that this happens for every initial angle above about \SI{179.4}{\degree}.
It is worth emphasizing that, among these three errors, a lower peak command comes with a slower convergence for large errors.
Summarizing, the log map is the only error that always converges along the shortest rotation with an exponential decay, while its command remains bounded by $K_p\pi$.

\begin{table}[t]
\centering
\caption{Orientation regulation, 200 random pairs of orientations. Settling time to \SI{1}{\degree} over the settled runs, runs not settled within \SI{10}{\second}, runs in which the rotation angle increases by more than \SI{0.1}{\degree}, and peak commanded angular velocity.}
\label{tab:campaign_orientation}
\begin{tabular}{lccccc}
\toprule
\textbf{Error}
  & \textbf{Median [s]}
  & \textbf{Max [s]}
  & \textbf{Not settled}
  & \textbf{Angle increases}
  & \textbf{Max $\|\vect{\omega}\|$ [rad/s]} \\
\midrule
Log map             & 4.88 & 5.19 & 0 & 0  & 3.14 \\
Quat.\ vector part  & 5.00 & 5.43 & 0 & 0  & 2.00 \\
Rot.\ matrix columns & 5.50 & 8.82 & 5 & 0  & 1.00 \\
Euler ZYZ           & 4.95 & 5.90 & 0 & 39 & 5.36 \\
\bottomrule
\end{tabular}
\end{table}

\subsection{Manipulator, Full-Pose Regulation (\texorpdfstring{$\SEgrp(3)$}{SE(3)})}
\label{subsec:ex_se3}

The goal of this simulation is to compare the coupled error~\eqref{eq:dq_theta_e} with the decoupled one.

The UR5e carries a tool of length $L = \SI{0.2}{\metre}$ and starts from the joint configuration $[0.3, -1.7, 1.8,\allowbreak -1.7, -1.57, 0.2]^\top$\,\si{\radian}.
Two controllers are compared:
\begin{itemize}
  \item \textbf{Coupled.} The twist $(\vect{d}_e, \vect{\theta}_e)$ is computed by Algorithm~\ref{alg:se3_error}, the law~\eqref{eq:dq_p_law} is applied, and the spatial twist is converted to the TCP velocity as in Sec.~\ref{subsec:dq_implementation}.
  \item \textbf{Decoupled.} The TCP velocity is $K_p(\vect{p}_d - \vect{p})$ and the angular velocity is $K_p\vect{\theta}_e$, both mapped through the Jacobian of the TCP.
\end{itemize}
In the representative case, the desired pose is obtained by rotating the TCP by \SI{-150}{\degree} about the world $x$ axis and translating it by \SI{0.3}{\metre} along the world $y$ axis.
The corresponding screw has zero pitch, and its axis lies at \SI{0.155}{\metre} from the initial TCP.

\begin{figure}[tbp]
  \centering
  \makebox[0.196\linewidth]{\small $t = \SI{0}{\second}$}\makebox[0.196\linewidth]{\small $t = \SI{0.4}{\second}$}\makebox[0.196\linewidth]{\small $t = \SI{0.8}{\second}$}\makebox[0.196\linewidth]{\small $t = \SI{1.5}{\second}$}\makebox[0.196\linewidth]{\small $t = \SI{8}{\second}$}\\
  \includegraphics[width=0.196\linewidth]{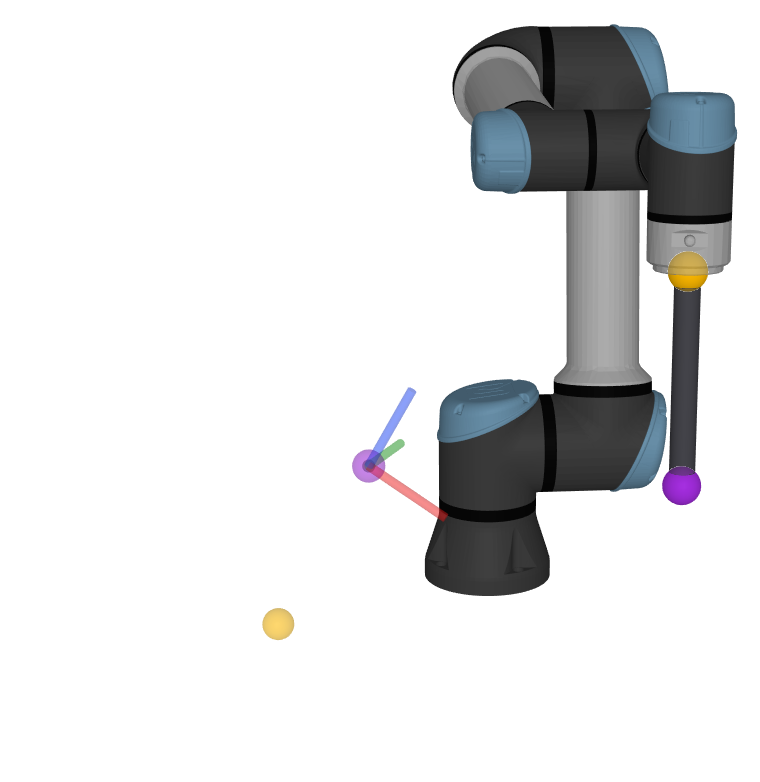}%
  \includegraphics[width=0.196\linewidth]{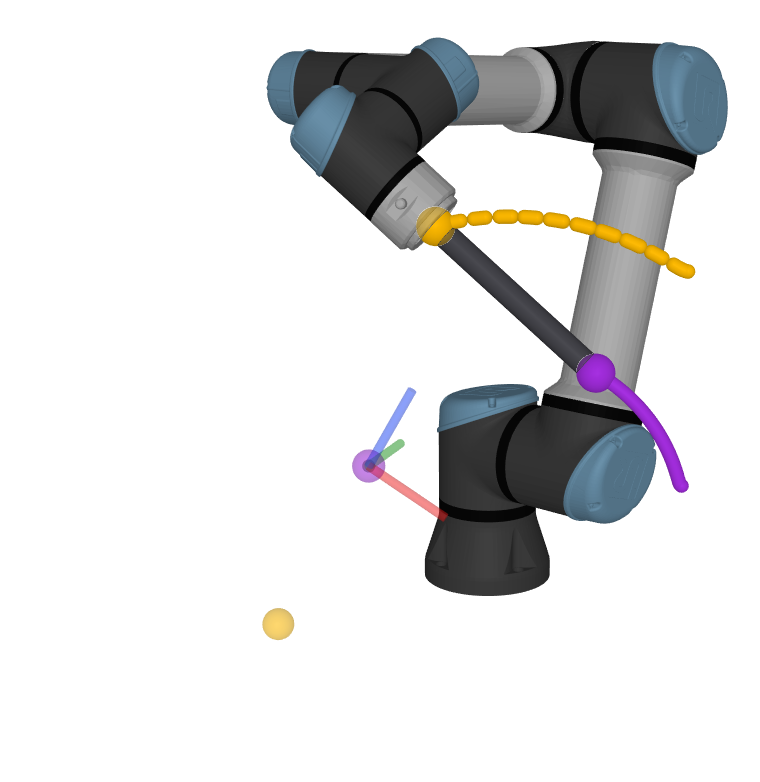}%
  \includegraphics[width=0.196\linewidth]{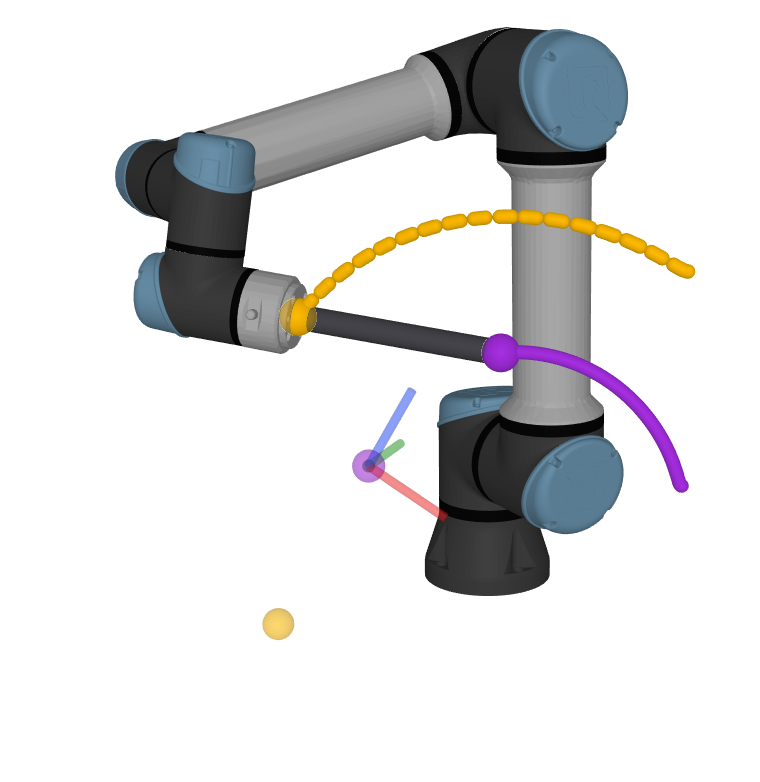}%
  \includegraphics[width=0.196\linewidth]{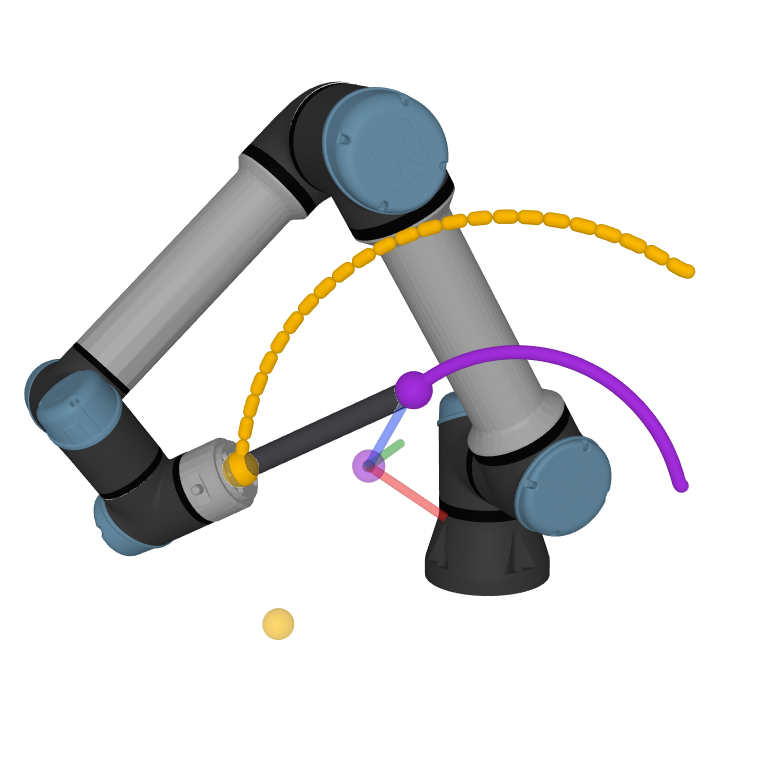}%
  \includegraphics[width=0.196\linewidth]{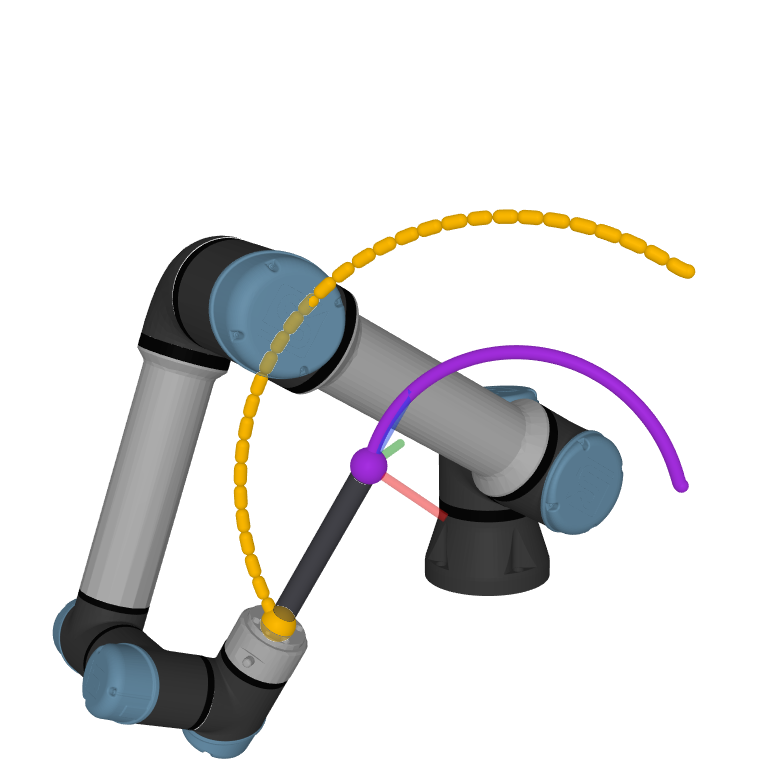}\\
  {\small (a) coupled}\\[4pt]
  \includegraphics[width=0.196\linewidth]{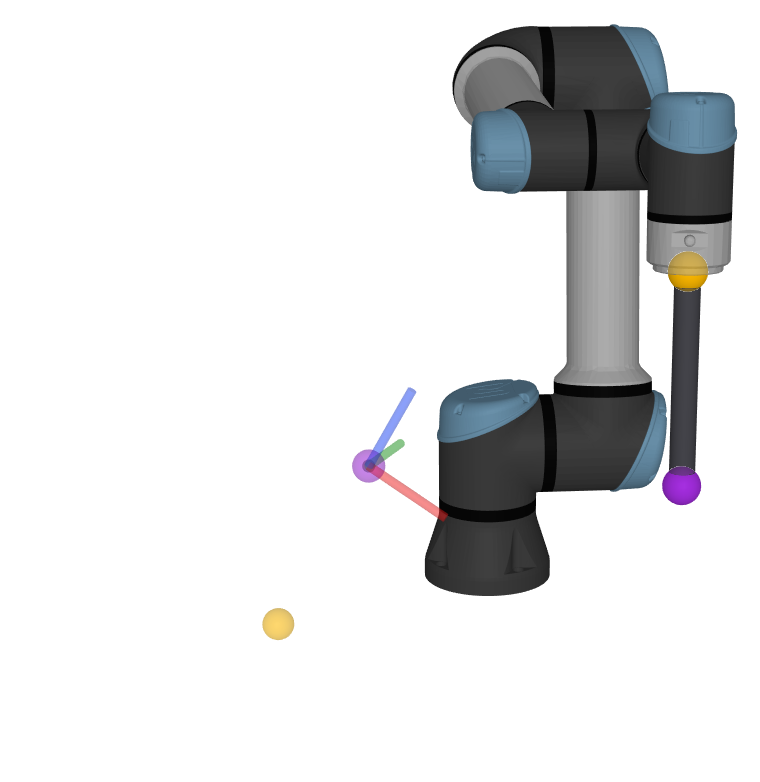}%
  \includegraphics[width=0.196\linewidth]{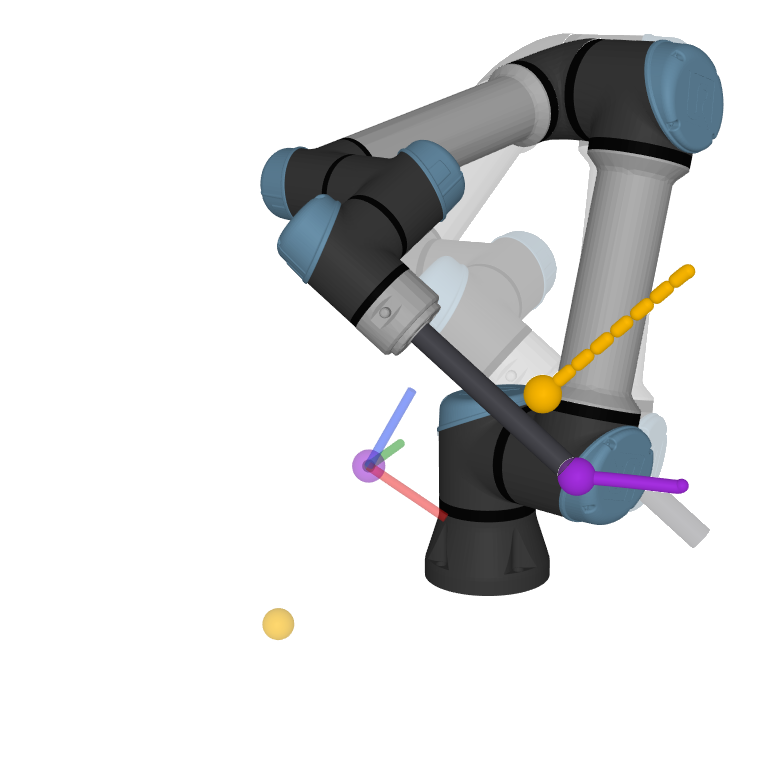}%
  \includegraphics[width=0.196\linewidth]{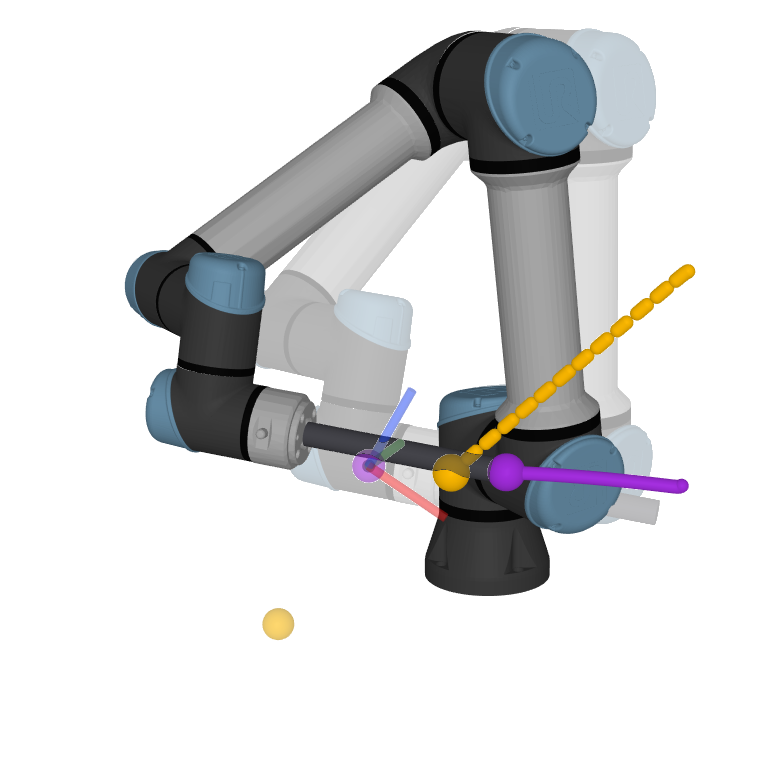}%
  \includegraphics[width=0.196\linewidth]{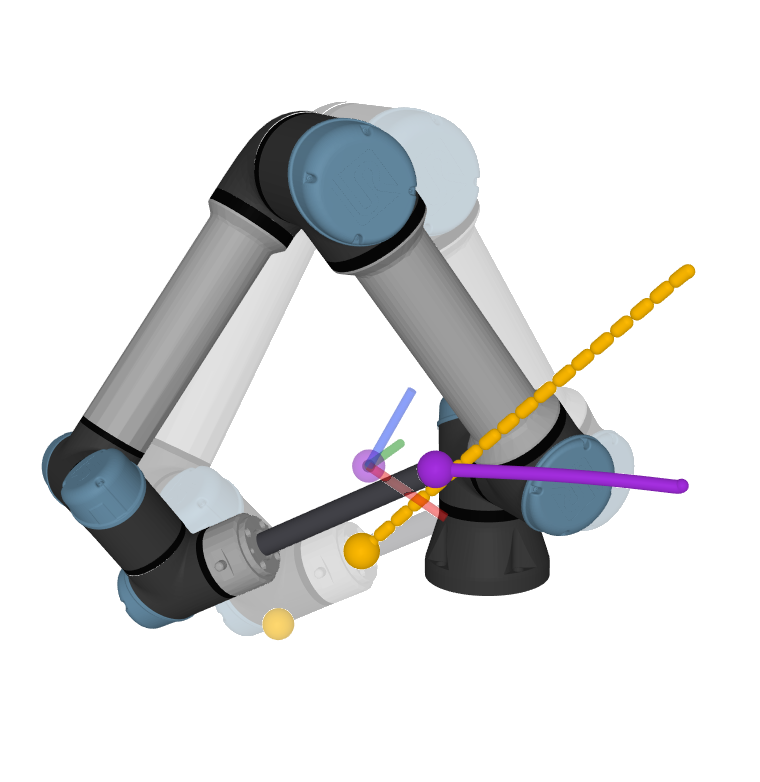}%
  \includegraphics[width=0.196\linewidth]{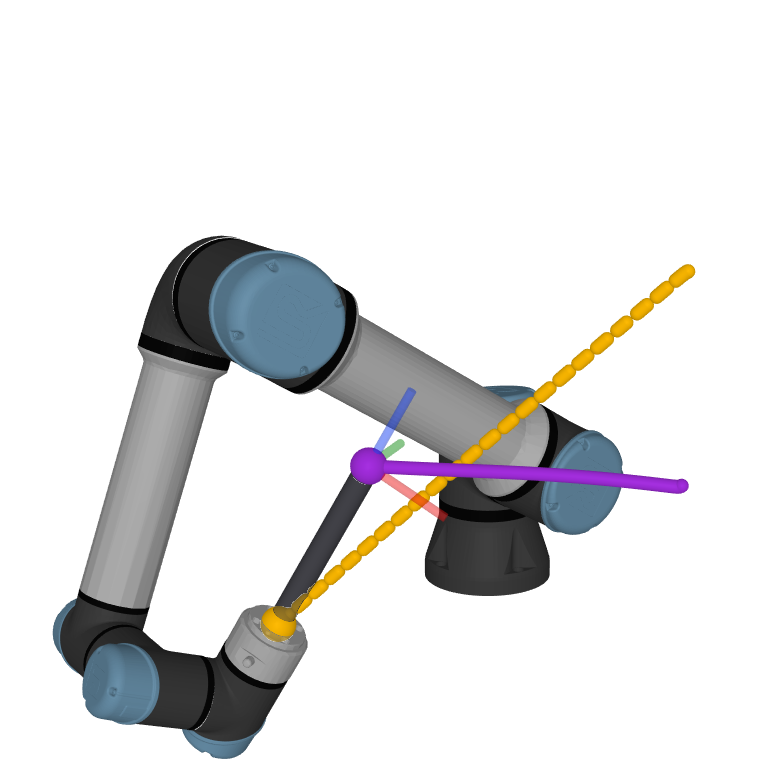}\\
  {\small (b) decoupled}\\[6pt]
  \pgfplotstableread[col sep=comma]{data/pose_axis.csv}\poseaxis
\pgfplotstablegetelem{0}{yAxis}\of\poseaxis \let\yAx\pgfplotsretval
\pgfplotstablegetelem{0}{zAxis}\of\poseaxis \let\zAx\pgfplotsretval
\pgfplotstablegetelem{0}{yStart}\of\poseaxis \let\yS\pgfplotsretval
\pgfplotstablegetelem{0}{zStart}\of\poseaxis \let\zS\pgfplotsretval
\pgfplotstablegetelem{0}{yGoal}\of\poseaxis \let\yG\pgfplotsretval
\pgfplotstablegetelem{0}{zGoal}\of\poseaxis \let\zG\pgfplotsretval
\begin{tikzpicture}
  \begin{axis}[paper, scale only axis, width=0.38\linewidth, height=0.24\linewidth,
      x dir=reverse, xlabel={$y$ [m]}, ylabel={$z$ [m]},
      xmin=-0.32, xmax=0.10, ymin=0.18, ymax=0.4452]
    \addplot[cLog] table[x=yCou, y=zCou] {data/pose_path.csv};
    \addplot[cZyz, dashed] table[x=yDec, y=zDec] {data/pose_path.csv};
    \addplot[only marks, mark=x, mark size=3pt, black, thick, forget plot] coordinates {(\yAx,\zAx)};
    \addplot[only marks, mark=*, mark size=2pt, green!50!black, forget plot] coordinates {(\yS,\zS)};
    \addplot[only marks, mark=star, mark size=3pt, red, thick, forget plot] coordinates {(\yG,\zG)};
  \end{axis}
\end{tikzpicture}\hfill
\begin{tikzpicture}
  \begin{axis}[paper, scale only axis, width=0.40\linewidth, height=0.24\linewidth,
      xlabel={Time [s]}, ylabel={TCP distance [m]},
      xmin=0, xmax=8, ymin=0, ymax=0.32, legend pos=north east]
    \addplot[cLog] table[x=t, y=distCou] {data/pose_dist.csv}; \addlegendentry{coupled}
    \addplot[cZyz, dashed] table[x=t, y=distDec] {data/pose_dist.csv}; \addlegendentry{decoupled}
  \end{axis}
\end{tikzpicture}\\
  \makebox[0.5\linewidth]{\small (c) TCP path}\makebox[0.5\linewidth]{\small (d) TCP distance}
  \caption{UR5e full-pose regulation. (a), (b) MuJoCo frames, seen from the side of the negative $x$ axis, with the TCP (purple, solid robot) or the flange (gold, transparent robot) as control point. Lines: paths of the two points. Faded dots: their desired positions. (c) Path of the TCP in the $y$--$z$ plane, with $y$ increasing to the left as in (a) and (b), and screw axis ($\times$). (d) Distance of the TCP from its target.}
  \label{fig:se3_coupled}
\end{figure}

Fig.~\ref{fig:se3_coupled}(c)--(d) shows the results of the coupled and decoupled controllers.
Both reduce the TCP distance, and their rotation angles, not shown, differ by less than \SI{0.1}{\degree} at all times, as expected from~\eqref{eq:dq_components}.
The difference lies in the path of the TCP.
With the decoupled controller the TCP moves along the straight segment, from which it deviates by \SI{4.2}{\milli\metre} because of the finite bandwidth of the servos.
With the coupled controller, instead, it moves along an arc around the screw axis, with a maximum deviation of \SI{12.0}{\centi\metre} from the segment and a path \SI{38}{\percent} longer.
In both cases the TCP distance decreases monotonically.
Fig.~\ref{fig:se3_coupled}(a)--(b) shows the two motions of the arm.
With the coupled controller the whole body rotates about the screw axis, and the TCP draws an arc around it.
With the decoupled controller, instead, the TCP moves along the straight segment, while the tool rotates about it.
Fig.~\ref{fig:se3_coupled}(a)--(b) also shows the runs in which the flange is used as control point, with the desired flange pose that corresponds to the same desired pose of the body.
With the coupled controller, the two runs coincide, i.e. their TCPs are less than \SI{1}{\micro\metre} apart, and both points move along arcs around the same screw axis.
With the decoupled controller, instead, each run moves its own control point along a straight segment, and the TCPs of the two runs are up to \SI{14.8}{\centi\metre} apart.
It is worth underlining that, therefore, the straight path of the decoupled error holds only for the chosen point, while the screw motion of the coupled error does not depend on this choice.

To further validate these observations, the comparison is repeated on 40 random desired poses, from the same initial configuration.
Each desired pose is obtained by rotating the TCP about an axis drawn uniformly on the unit sphere, by an angle drawn uniformly in $[60, 170]$\,\si{\degree}, and by translating it by \SI{0.3}{\metre} along a direction drawn uniformly on the unit sphere.
Table~\ref{tab:campaign_pose} reports the results, where a TCP distance is considered non-monotonic when it increases by more than \SI{1}{\milli\metre}.
The decoupled controller keeps the TCP within \SI{5.2}{\milli\metre} of the straight segment.
The coupled controller deviates from the segment by \SI{5.0}{\centi\metre} in median and up to \SI{13.2}{\centi\metre}, and its path is up to \SI{47}{\percent} longer.
The TCP distance is monotonic in all runs with the decoupled controller, and in all runs but one with the coupled controller, where it increases by \SI{1.7}{\milli\metre}.
It is worth underlining that the coupled and the decoupled errors are both correct, and they differ only in the path of the TCP, i.e. a helix around the screw axis or a straight segment.

\begin{table}[t]
\centering
\caption{Full-pose regulation, 40 random desired poses. Deviation of the TCP from the straight segment, ratio between the length of the TCP path and the segment, and runs in which the TCP distance increases by more than \SI{1}{\milli\metre}.}
\label{tab:campaign_pose}
\small
\begin{tabular}{lccccc}
\toprule
\textbf{Controller}
  & \multicolumn{2}{c}{\textbf{Deviation [cm]}}
  & \multicolumn{2}{c}{\textbf{Length ratio}}
  & \textbf{Non-mon.} \\
  & median & max & median & max & \\
\midrule
Coupled   & 5.0  & 13.2 & 1.07 & 1.47 & 1 \\
Decoupled & 0.13 & 0.52 & 1.00 & 1.01 & 0 \\
\bottomrule
\end{tabular}
\end{table}

\FloatBarrier

\section{Discussion}
\label{sec:discussion}

\subsection{Which Representation, and When}
\label{subsec:when_what}

The three algebras developed in this work address different classes of problems.

\paragraph{Planar problems.}
For mobile robots, turntables and any system whose orientation is a single angle, the logarithmic error coincides with the wrapped difference~\eqref{eq:cn_wrapped}.
Therefore, there is no reason to adopt quaternions for planar control.
The derivation shows that the $\atantwo$ wrapping is the shortest-arc correction (Sec.~\ref{subsec:cn_error}), while the naive difference may turn the robot the long way (Sec.~\ref{subsec:ex_mobile}).

\paragraph{Orientation-only spatial problems.}
For attitude control, e.g. of spacecraft, quadrotors, camera gimbals or the wrist of a manipulator, unit quaternions are the standard choice, and the logarithmic error~\eqref{eq:quat_theta_e} moves the orientation along the SLERP arc with an exponential decay.
The vector-part error~\citep{Yuan1988} and the rotation-matrix error move the orientation along the same arc, but with a different speed profile (Sec.~\ref{subsec:quat_stability}).
For regulation about a nearby setpoint the three are practically interchangeable.
For large reorientations, or whenever the error norm is used as a scheduling or termination signal, the log map is preferable, since its norm is the rotation angle.
If the peak angular velocity must be limited, it is possible to saturate the norm of the logarithmic error, which limits the angular velocity without changing its axis, instead of relying on the bounded magnitude of $2\sin(\vartheta/2)$ or $\sin\vartheta$, which slows down the convergence for large errors.
Errors based on Euler angles should be avoided for large reorientations, since they may move the orientation away from the target (Sec.~\ref{subsec:ex_manipulator}).

\paragraph{Full-pose problems.}
When position and orientation are regulated together, the coupled and decoupled errors are both consistent choices, and they produce different motions (Sec.~\ref{subsec:ex_se3}).
The decoupled error moves the TCP along a straight line, which is preferable when the path of the tool matters, e.g. for insertion tasks or near obstacles.
The coupled error moves the whole body along a screw, which does not depend on the choice of the TCP.
It is natural when the body is regulated as a whole, e.g. for a free-flying robot, or when the pose is already represented as a dual quaternion.

\subsection{Extensions to Tracking}
\label{subsec:tracking}

All three derivations regulate the robot towards a constant target.
For a time-varying desired orientation $q_d(t)$ with angular velocity $\vect{\omega}_d$, expressed in the world frame, it is possible to add a feedforward term, i.e.
\begin{equation}
  \vect{\omega} = \vect{\omega}_d + K_p\,\vect{\theta}_e .
  \label{eq:tracking_law}
\end{equation}
In this case $\dot{q}_e = \tfrac{1}{2}\,(0, \vect{\omega}_d - R_e\vect{\omega}) \otimes q_e$, where $R_e \in \SOgrp(3)$ is the rotation encoded by $q_e$.
Since $R_e^\top\vect{\epsilon}_e = \vect{\epsilon}_e$, the term $\vect{\epsilon}_e^\top(I - R_e)\vect{\omega}_d$ vanishes, and the scalar part gives $\dot{\eta}_e = \tfrac{1}{2}K_p\,\vect{\epsilon}_e^\top\vect{\theta}_e$, as in the regulation case.
Consequently, for $\vartheta(0) < \pi$, the rotation angle still decays as $\vartheta(t) = e^{-K_p t}\vartheta(0)$, while the axis may vary over time.
The same construction applies to~\eqref{eq:dq_p_law} with the desired spatial twist in place of $\vect{\omega}_d$.
In this case both the rotation angle and the translation $h$ along the screw axis still decay as $e^{-K_p t}$, while the screw axis may move, so that, for a bounded desired twist, $\vect{d}_e$ and the TCP distance converge exponentially but not, in general, as a pure exponential.
If constant disturbances produce a steady-state offset, an integral term on $\vect{\theta}_e$ can be added.
The integrated quantity sums vectors expressed in the world frame, and it is meaningful only while the error stays small.
Consequently, an anti-windup scheme is advisable, and the integrator should be reset whenever the sign convention~\eqref{eq:quat_sign} flips.

\subsection{Limitations}
\label{subsec:limitations}

This work has three limitations.

Firstly, the analysis is kinematic, i.e. it assumes a velocity-controlled robot that realises the commanded twist.
The simulations of Sec.~\ref{sec:case_studies} include the dynamics of the robot, the velocity servos and the torque limits, and they confirm the analysis as long as the servos are much faster than the pose loop and the torques do not saturate.
Torque-controlled robots, instead, require a dynamic extension of the proportional law, e.g. as in~\citep{Bullo1995}.

Secondly, on $\SEgrp(3)$ the connecting motion is a choice.
The screw motion is the motion with constant twist, which is the one obtained by the recipe, while the decoupled motion is the shortest path of the TCP when rotation and translation are weighted independently~\citep{Zefran1998}.
Other weightings yield other paths, and this work does not argue that one of them is optimal in general.

Lastly, the Jacobian-based mapping used in Sec.~\ref{subsec:ex_manipulator} and Sec.~\ref{subsec:ex_se3} introduces its own singularities, unrelated to those of the orientation representation.
The logarithmic error is well conditioned everywhere except at rotations of $\pi$, whereas the Jacobian becomes singular at configurations unrelated to the error, and a damped least-squares inverse is required in practice.
Confusing the two families of singularities, i.e. representation and kinematic ones, is a common source of errors, and it is a practical reason for keeping the error computation separate from the inverse kinematics.

\section{Conclusion and Future Work}
\label{sec:conclusion}

This work presented a tutorial on the pose error for robot control, based on unit complex numbers, unit quaternions and unit dual quaternions.
The error has been derived with the same three steps on $\Sph^1$, $\Sph^3$ and $\SEgrp(3)$, as the logarithm of the relative displacement, which coincides in value with the constant velocity that brings the current configuration to the desired one in a unit of time.
On $\Sph^1$ this error is the wrapped angle difference, on $\Sph^3$ it is a vector whose direction is the rotation axis and whose norm is the rotation angle, and on $\SEgrp(3)$ it coincides in value with the twist of the screw motion of the Mozzi--Chasles theorem.
In all cases, the resulting kinematic proportional law makes the error decay exponentially along the connecting motion.
Moreover, the classical errors based on the quaternion vector part and on the rotation-matrix columns have been shown to share the axis of the logarithmic error and to differ only in the dependence on the rotation angle.
Lastly, the numerical safeguards have been made explicit, e.g. the sign disambiguation, the branches of the logarithm, the normalisation of dual quaternions and the frame of the twist.

The simulations in MuJoCo illustrate the practical consequences.
On a differential-drive robot, the naive angle difference turns the robot by \SI{324}{\degree} instead of \SI{36}{\degree}.
On a UR5e, far from kinematic and representation singularities, the Euler ZYZ error rotates the tool away from the target and by \SI{231}{\degree} instead of \SI{135}{\degree}, while the logarithmic error reduces the rotation angle exponentially.
On 200 random reorientations, the logarithmic error reaches \SI{1}{\degree} within \SI{5.2}{\second}, while the rotation-matrix error does not settle within \SI{10}{\second} in 5 runs and the Euler ZYZ error increases the rotation angle in 39 runs.
On 40 random full-pose regulations, the coupled and decoupled errors both reach the target, and they differ in the path of the tool, which deviates by up to \SI{13.2}{\centi\metre} from the straight segment with the coupled error.

Future work will focus on extending the tutorial to dynamic control, where the proportional law is combined with a damping term and with the dynamics of the robot.
Moreover, interaction control will be considered.
Indeed, the twist error lives in $\selie(3)$ and a wrench in its dual space, so that impedance and admittance control can be written with the same algebra.
The treatment of kinematic singularities will also be addressed.
Lastly, the hybrid schemes of~\citep{Mayhew2011,Kussaba2017} will be combined with the logarithmic error, in order to handle the discontinuity at $\pi$ discussed in Remark~\ref{rem:topology}.

\bibliographystyle{plainnat}
\bibliography{references}

\begin{thebibliography}{29}
\providecommand{\natexlab}[1]{#1}
\providecommand{\url}[1]{\texttt{#1}}
\expandafter\ifx\csname urlstyle\endcsname\relax
  \providecommand{\doi}[1]{doi: #1}\else
  \providecommand{\doi}{doi: \begingroup \urlstyle{rm}\Url}\fi

\bibitem[Adorno and Marinho(2021)]{Adorno2021}
Bruno~Vilhena Adorno and Murilo~Marques Marinho.
\newblock {DQ} {R}obotics: A library for robot modeling and control.
\newblock \emph{IEEE Robotics \& Automation Magazine}, 28\penalty0
  (3):\penalty0 102--116, 2021.
\newblock \doi{10.1109/MRA.2020.2997920}.

\bibitem[Arrizabalaga and Ryll(2023)]{Arrizabalaga2023}
Jon Arrizabalaga and Markus Ryll.
\newblock Pose-following with dual quaternions.
\newblock In \emph{Proc. IEEE Conference on Decision and Control (CDC)}, 2023.

\bibitem[Bartelt et~al.(2026)Bartelt, Pimenta, Yao, and
  Gon{\c{c}}alves]{Bartelt2026}
Felipe Bartelt, Luciano C.~A. Pimenta, Weijia Yao, and Vinicius~M.
  Gon{\c{c}}alves.
\newblock Vector fields for path following on {L}ie groups with application in
  robot control, 2026.

\bibitem[Bhat and Bernstein(2000)]{Bhat2000}
Sanjay~P. Bhat and Dennis~S. Bernstein.
\newblock A topological obstruction to continuous global stabilization of
  rotational motion and the unwinding phenomenon.
\newblock \emph{Systems \& Control Letters}, 39\penalty0 (1):\penalty0 63--70,
  2000.
\newblock \doi{10.1016/S0167-6911(99)00090-0}.

\bibitem[Bullo and Murray(1995)]{Bullo1995}
Francesco Bullo and Richard~M. Murray.
\newblock Proportional derivative ({PD}) control on the euclidean group.
\newblock In \emph{European Control Conference (ECC)}, pages 1091--1097, Rome,
  Italy, 1995.

\bibitem[Caccavale et~al.(1998)Caccavale, Natale, Siciliano, and
  Villani]{Caccavale1998}
Fabrizio Caccavale, Ciro Natale, Bruno Siciliano, and Luigi Villani.
\newblock Resolved-acceleration control of robot manipulators: A critical
  review with experiments.
\newblock \emph{Robotica}, 16\penalty0 (5):\penalty0 565--573, 1998.
\newblock \doi{10.1017/S0263574798000290}.

\bibitem[Campa and Camarillo(2008)]{Campa2009}
Ricardo Campa and Karla Camarillo.
\newblock Unit quaternions: A mathematical tool for modeling, path planning and
  control of robot manipulators.
\newblock In Marco Ceccarelli, editor, \emph{Robot Manipulators}. InTech,
  Rijeka, Croatia, 2008.
\newblock \doi{10.5772/6197}.

\bibitem[Chaturvedi et~al.(2011)Chaturvedi, Sanyal, and
  McClamroch]{Chaturvedi2011}
Nalin~A. Chaturvedi, Amit~K. Sanyal, and N.~Harris McClamroch.
\newblock Rigid-body attitude control.
\newblock \emph{IEEE Control Systems Magazine}, 31\penalty0 (3):\penalty0
  30--51, 2011.

\bibitem[Chou(1992)]{Chou1992}
Jack C.~K. Chou.
\newblock Quaternion kinematic and dynamic differential equations.
\newblock \emph{IEEE Transactions on Robotics and Automation}, 8\penalty0
  (1):\penalty0 53--64, 1992.
\newblock \doi{10.1109/70.127239}.

\bibitem[Clifford(1873)]{Clifford1873}
William~Kingdon Clifford.
\newblock Preliminary sketch of biquaternions.
\newblock \emph{Proceedings of the London Mathematical Society}, s1-4\penalty0
  (1):\penalty0 381--395, 1873.
\newblock \doi{10.1112/plms/s1-4.1.381}.

\bibitem[Figueredo et~al.(2013)Figueredo, Adorno, Ishihara, and
  Borges]{Figueredo2013}
Luis F.~C. Figueredo, Bruno~V. Adorno, Jo{\~a}o~Y. Ishihara, and Geovany~A.
  Borges.
\newblock Robust kinematic control of manipulator robots using dual quaternion
  representation.
\newblock In \emph{IEEE International Conference on Robotics and Automation
  (ICRA)}, pages 1949--1955, 2013.
\newblock \doi{10.1109/ICRA.2013.6630836}.

\bibitem[Foote(2013)]{Foote2013}
Tully Foote.
\newblock tf: The transform library.
\newblock In \emph{Proc. IEEE International Conference on Technologies for
  Practical Robot Applications (TePRA)}, pages 1--6, 2013.
\newblock \doi{10.1109/TePRA.2013.6556373}.

\bibitem[Kavan et~al.(2008)Kavan, Collins, {\v{Z}}{\'a}ra, and
  O'Sullivan]{Kavan2008}
Ladislav Kavan, Steven Collins, Ji{\v{r}}{\'\i} {\v{Z}}{\'a}ra, and Carol
  O'Sullivan.
\newblock Geometric skinning with approximate dual quaternion blending.
\newblock \emph{ACM Transactions on Graphics}, 27\penalty0 (4):\penalty0 1--23,
  2008.
\newblock \doi{10.1145/1409625.1409627}.

\bibitem[Kussaba et~al.(2017)Kussaba, Figueredo, Ishihara, and
  Adorno]{Kussaba2017}
Hugo T.~M. Kussaba, Luis F.~C. Figueredo, Jo{\~a}o~Y. Ishihara, and Bruno~V.
  Adorno.
\newblock Hybrid kinematic control for rigid body pose stabilization using dual
  quaternions.
\newblock \emph{Journal of the Franklin Institute}, 354\penalty0 (7):\penalty0
  2769--2787, 2017.
\newblock \doi{10.1016/j.jfranklin.2017.01.028}.

\bibitem[Lopez and Slotine(2024)]{Lopez2024}
Brett~T. Lopez and Jean-Jacques Slotine.
\newblock Quaternion sliding variables in manipulator control, 2024.

\bibitem[Lynch and Park(2017)]{Lynch2017}
Kevin~M. Lynch and Frank~C. Park.
\newblock \emph{Modern Robotics: Mechanics, Planning, and Control}.
\newblock Cambridge University Press, Cambridge, UK, 2017.

\bibitem[Macenski et~al.(2022)Macenski, Foote, Gerkey, Lalancette, and
  Woodall]{Macenski2022}
Steven Macenski, Tully Foote, Brian Gerkey, Chris Lalancette, and William
  Woodall.
\newblock Robot operating system 2: Design, architecture, and uses in the wild.
\newblock \emph{Science Robotics}, 7\penalty0 (66):\penalty0 eabm6074, 2022.
\newblock \doi{10.1126/scirobotics.abm6074}.

\bibitem[Mayhew et~al.(2011)Mayhew, Sanfelice, and Teel]{Mayhew2011}
Christopher~G. Mayhew, Ricardo~G. Sanfelice, and Andrew~R. Teel.
\newblock Quaternion-based hybrid control for robust global attitude tracking.
\newblock \emph{IEEE Transactions on Automatic Control}, 56\penalty0
  (11):\penalty0 2555--2566, 2011.
\newblock \doi{10.1109/TAC.2011.2108490}.

\bibitem[Murray et~al.(1994)Murray, Li, and Sastry]{Murray1994}
Richard~M. Murray, Zexiang Li, and S.~Shankar Sastry.
\newblock \emph{A Mathematical Introduction to Robotic Manipulation}.
\newblock CRC Press, Boca Raton, FL, 1994.

\bibitem[{\"O}zg{\"u}r and Mezouar(2016)]{Ozgur2016}
Erol {\"O}zg{\"u}r and Youcef Mezouar.
\newblock Kinematic modeling and control of a robot arm using unit dual
  quaternions.
\newblock \emph{Robotics and Autonomous Systems}, 77:\penalty0 66--73, 2016.
\newblock \doi{10.1016/j.robot.2015.12.005}.

\bibitem[Seo et~al.(2023)Seo, Prakash, Rose, Choi, and Horowitz]{Seo2023}
Joohwan Seo, Nikhil Potu~Surya Prakash, Alexander Rose, Jongeun Choi, and
  Roberto Horowitz.
\newblock Geometric impedance control on {SE(3)} for robotic manipulators.
\newblock \emph{IFAC-PapersOnLine}, 56\penalty0 (2), 2023.
\newblock \doi{10.1016/j.ifacol.2023.10.1581}.

\bibitem[Shoemake(1985)]{Shoemake1985}
Ken Shoemake.
\newblock Animating rotation with quaternion curves.
\newblock In \emph{Proceedings of the 12th Annual Conference on Computer
  Graphics and Interactive Techniques (SIGGRAPH '85)}, pages 245--254, 1985.
\newblock \doi{10.1145/325334.325242}.

\bibitem[Siciliano et~al.(2009)Siciliano, Sciavicco, Villani, and
  Oriolo]{Siciliano2009}
Bruno Siciliano, Lorenzo Sciavicco, Luigi Villani, and Giuseppe Oriolo.
\newblock \emph{Robotics: Modelling, Planning and Control}.
\newblock Advanced Textbooks in Control and Signal Processing. Springer,
  London, UK, 2009.
\newblock \doi{10.1007/978-1-84628-642-1}.

\bibitem[Sol{\`a} et~al.(2018)Sol{\`a}, Deray, and Atchuthan]{Sola2018}
Joan Sol{\`a}, Jeremie Deray, and Dinesh Atchuthan.
\newblock A micro {L}ie theory for state estimation in robotics, 2018.

\bibitem[Teng et~al.(2022)Teng, Clark, Bloch, Vasudevan, and
  Ghaffari]{Teng2022}
Sangli Teng, William Clark, Anthony Bloch, Ram Vasudevan, and Maani Ghaffari.
\newblock Lie algebraic cost function design for control on {L}ie groups.
\newblock In \emph{Proc. IEEE Conference on Decision and Control (CDC)}, pages
  1867--1874, 2022.

\bibitem[Todorov et~al.(2012)Todorov, Erez, and Tassa]{Todorov2012}
Emanuel Todorov, Tom Erez, and Yuval Tassa.
\newblock {MuJoCo}: A physics engine for model-based control.
\newblock In \emph{2012 IEEE/RSJ International Conference on Intelligent Robots
  and Systems}, pages 5026--5033, 2012.
\newblock \doi{10.1109/IROS.2012.6386109}.

\bibitem[Yuan(1988)]{Yuan1988}
Jing S.~C. Yuan.
\newblock Closed-loop manipulator control using quaternion feedback.
\newblock \emph{IEEE Journal of Robotics and Automation}, 4\penalty0
  (4):\penalty0 434--440, 1988.
\newblock \doi{10.1109/56.809}.

\bibitem[Zakka et~al.(2022)Zakka, Tassa, and {MuJoCo Menagerie
  Contributors}]{Zakka2022}
Kevin Zakka, Yuval Tassa, and {MuJoCo Menagerie Contributors}.
\newblock {MuJoCo Menagerie}: A collection of high-quality simulation models
  for {MuJoCo}.
\newblock \url{https://github.com/google-deepmind/mujoco_menagerie}, 2022.

\bibitem[{\v{Z}}efran and Kumar(1998)]{Zefran1998}
Milo{\v{s}} {\v{Z}}efran and Vijay Kumar.
\newblock Interpolation schemes for rigid body motions.
\newblock \emph{Computer-Aided Design}, 30\penalty0 (3):\penalty0 179--189,
  1998.
\newblock \doi{10.1016/S0010-4485(97)00060-2}.

\end{thebibliography}

\appendix
\section{Reference Implementations}
\label{app:code}

The listings below implement Algorithms~\ref{alg:3d_error} and~\ref{alg:se3_error}, including the guarded branches discussed in Sec.~\ref{subsec:quat_implementation} and Sec.~\ref{subsec:dq_implementation}.
The listings, together with tests that check them against the definitions of the errors, are available at \url{https://github.com/apupa/quaternions_robotics}.
They are written for readability rather than speed, and they reproduce the computations used in the simulations of Sec.~\ref{sec:case_studies}.

Two conventions are fixed throughout and must be respected by any caller.
Quaternions are stored scalar-first, $q = [\eta, \vect{\epsilon}^\top]^\top$.
The error is defined as $q_e = q_d \otimes q^*$, so that the resulting angular velocity and twist are expressed in the world frame, i.e. the twist is spatial.

\subsection{Quaternion Orientation Error (Python)}
\label{app:code_quat_py}

\begin{lstlisting}[language=Python]
import numpy as np

EPS_TOL = 1e-8


def quat_mul(a, b):
    """Hamilton product, scalar-first convention."""
    w1, x1, y1, z1 = a
    w2, x2, y2, z2 = b
    return np.array([
        w1*w2 - x1*x2 - y1*y2 - z1*z2,
        w1*x2 + x1*w2 + y1*z2 - z1*y2,
        w1*y2 - x1*z2 + y1*w2 + z1*x2,
        w1*z2 + x1*y2 - y1*x2 + z1*w2,
    ])


def quat_conj(q):
    return np.array([q[0], -q[1], -q[2], -q[3]])


def orientation_error(q, q_d):
    """Log-map orientation error, Algorithm 2.

    Returns theta_e in R^3, i.e. the axis of the shortest rotation
    from q to q_d scaled by its angle. It coincides in value with the angular
    velocity that, held for unit time, takes q to q_d along the SLERP.
    """
    q_e = quat_mul(q_d, quat_conj(q))

    # Shortest arc: enforce eta_e >= 0 (double cover of SO(3)).
    if q_e[0] < 0.0:
        q_e = -q_e

    eta_e, eps_e = q_e[0], q_e[1:]
    norm_eps = np.linalg.norm(eps_e)

    # Near-identity branch: the 1/norm_eps singularity is removable,
    # its floating-point evaluation is not.
    if norm_eps < EPS_TOL:
        return 2.0 * eps_e

    # atan2 is better conditioned than arccos as eta_e -> 1.
    return 2.0 * eps_e / norm_eps * np.arctan2(norm_eps, eta_e)


def control(q, q_d, kp=1.0):
    """Proportional law (Proposition 1), world-frame angular velocity."""
    return kp * orientation_error(q, q_d)
\end{lstlisting}

\subsection{Quaternion Orientation Error (\texorpdfstring{C\raisebox{0.4ex}{++}}{C++})}
\label{app:code_quat_cpp}

\begin{lstlisting}[language=C++]
#include <Eigen/Dense>
#include <cmath>

// Eigen stores quaternions xyzw internally but constructs them
// scalar-first: Quaterniond(w, x, y, z).
inline Eigen::Vector3d orientationError(const Eigen::Quaterniond& q,
                                        const Eigen::Quaterniond& q_d)
{
  constexpr double kEpsTol = 1e-8;

  Eigen::Quaterniond q_e = q_d * q.conjugate();

  // Shortest arc: enforce eta_e >= 0.
  if (q_e.w() < 0.0) {
    q_e.coeffs() = -q_e.coeffs();
  }

  const Eigen::Vector3d eps_e = q_e.vec();
  const double norm_eps = eps_e.norm();

  // Near-identity branch.
  if (norm_eps < kEpsTol) {
    return 2.0 * eps_e;
  }

  return 2.0 * eps_e / norm_eps * std::atan2(norm_eps, q_e.w());
}

inline Eigen::Vector3d control(const Eigen::Quaterniond& q,
                               const Eigen::Quaterniond& q_d,
                               double kp = 1.0)
{
  return kp * orientationError(q, q_d);
}
\end{lstlisting}

\subsection{Dual Quaternion Pose Error (Python)}
\label{app:code_dq_py}

The pose is stored as the pair $(q_r, q_t)$ of~\eqref{eq:dq_def}, and \texttt{pose\_to\_dq} builds it from a translation and a rotation as in~\eqref{eq:dq_translation}.
Following Algorithm~\ref{alg:se3_error} and~\eqref{eq:dq_p_law}, \texttt{pose\_error} returns $(\vect{d}_e, \vect{\theta}_e)$, i.e. the linear component first.

\begin{lstlisting}[language=Python]
THETA_TOL = 1e-6


def pose_to_dq(p, q_r):
    """Build a unit dual quaternion from translation p and rotation q_r."""
    q_t = 0.5 * quat_mul(np.array([0.0, *p]), q_r)
    return q_r, q_t


def dq_mul(a, b):
    ar, at = a
    br, bt = b
    return (quat_mul(ar, br),
            quat_mul(ar, bt) + quat_mul(at, br))


def dq_conj(a):
    ar, at = a
    return quat_conj(ar), quat_conj(at)


def pose_error(dq, dq_d):
    """Dual log-map pose error, Algorithm 3.

    Returns (d_e, theta_e), which coincide in value with the linear
    and angular components of the constant twist that, held for unit
    time, takes dq to dq_d along the screw motion.
    In general d_e differs from the displacement p_e; the two
    coincide only when p_e is parallel to the screw axis, e.g. in
    the pure-translation limit.
    """
    q_er, q_et = dq_mul(dq_d, dq_conj(dq))

    # Shortest screw: enforce eta_er >= 0.
    if q_er[0] < 0.0:
        q_er, q_et = -q_er, -q_et

    eta_er, eps_er = q_er[0], q_er[1:]
    norm_eps = np.linalg.norm(eps_er)

    # Translation of the error transform. The scalar part is
    # identically zero because q_er . q_et = 0 for a valid pose.
    p_e = 2.0 * quat_mul(q_et, quat_conj(q_er))[1:]

    theta = 2.0 * np.arctan2(norm_eps, eta_er)

    # Pure-translation branch: cot(theta/2) diverges, ell undefined.
    if theta < THETA_TOL:
        return p_e, 2.0 * eps_er

    ell = eps_er / norm_eps
    h = float(p_e @ ell)
    # cot(theta/2) = eta_er / norm_eps avoids 1/tan(pi/2) at theta = pi.
    m = 0.5 * (np.cross(p_e, ell)
               + (p_e - h * ell) * (eta_er / norm_eps))

    d_e = theta * m + h * ell
    theta_e = theta * ell
    return d_e, theta_e


def tcp_velocity(dq, dq_d, kp=1.0):
    """Proportional law (Proposition 2), converted to the TCP velocity.

    Returns (v_tcp, omega) for a Jacobian that expects the linear
    velocity of the TCP, cf. the implementation notes on the frame of the twist.
    """
    d_e, theta_e = pose_error(dq, dq_d)
    p = 2.0 * quat_mul(dq[1], quat_conj(dq[0]))[1:]
    omega = kp * theta_e
    return kp * d_e + np.cross(omega, p), omega


def renormalise(dq):
    """Restore both unit constraints of the dual quaternion."""
    q_r, q_t = dq
    n = np.linalg.norm(q_r)
    q_t = (q_t - (q_r @ q_t) / n**2 * q_r) / n
    return q_r / n, q_t
\end{lstlisting}

\subsection{Dual Quaternion Pose Error (\texorpdfstring{C\raisebox{0.4ex}{++}}{C++})}
\label{app:code_dq_cpp}

The listing mirrors the Python version and reuses the conventions of the quaternion listing, i.e. Eigen quaternions constructed scalar-first.

\begin{lstlisting}[language=C++]
#include <Eigen/Dense>
#include <cmath>
#include <utility>

// Unit dual quaternion q_r + eps q_t, both parts scalar-first.
struct DualQuat {
  Eigen::Quaterniond r, t;
};

// Build a unit dual quaternion from translation p and rotation q_r.
inline DualQuat poseToDq(const Eigen::Vector3d& p,
                         const Eigen::Quaterniond& q_r)
{
  Eigen::Quaterniond q_t = Eigen::Quaterniond(0.0, p.x(), p.y(), p.z()) * q_r;
  q_t.coeffs() *= 0.5;
  return {q_r, q_t};
}

inline DualQuat dqMul(const DualQuat& a, const DualQuat& b)
{
  Eigen::Quaterniond t;
  t.coeffs() = (a.r * b.t).coeffs() + (a.t * b.r).coeffs();
  return {a.r * b.r, t};
}

inline DualQuat dqConj(const DualQuat& a)
{
  return {a.r.conjugate(), a.t.conjugate()};
}

// Dual log-map pose error, Algorithm 3. Returns (d_e, theta_e), which
// coincide in value with the linear and angular components of the
// constant spatial twist that, held for unit time, takes dq to dq_d.
inline std::pair<Eigen::Vector3d, Eigen::Vector3d>
poseError(const DualQuat& dq, const DualQuat& dq_d)
{
  constexpr double kThetaTol = 1e-6;

  DualQuat e = dqMul(dq_d, dqConj(dq));

  // Shortest screw: enforce eta_er >= 0.
  if (e.r.w() < 0.0) {
    e.r.coeffs() = -e.r.coeffs();
    e.t.coeffs() = -e.t.coeffs();
  }

  const Eigen::Vector3d eps_er = e.r.vec();
  const double norm_eps = eps_er.norm();

  // Translation of the error transform (the scalar part is zero).
  const Eigen::Vector3d p_e = 2.0 * (e.t * e.r.conjugate()).vec();

  const double theta = 2.0 * std::atan2(norm_eps, e.r.w());

  // Pure-translation branch: cot(theta/2) diverges, ell undefined.
  if (theta < kThetaTol) {
    return {p_e, 2.0 * eps_er};
  }

  const Eigen::Vector3d ell = eps_er / norm_eps;
  const double h = p_e.dot(ell);
  // cot(theta/2) = eta_er / norm_eps avoids 1/tan(pi/2) at theta = pi.
  const Eigen::Vector3d m =
      0.5 * (p_e.cross(ell) + (p_e - h * ell) * (e.r.w() / norm_eps));

  return {theta * m + h * ell, theta * ell};
}

// Proportional law (Proposition 2), converted to the TCP velocity.
// Returns (v_tcp, omega) for a Jacobian that expects the linear
// velocity of the TCP.
inline std::pair<Eigen::Vector3d, Eigen::Vector3d>
tcpVelocity(const DualQuat& dq, const DualQuat& dq_d, double kp = 1.0)
{
  const auto [d_e, theta_e] = poseError(dq, dq_d);
  const Eigen::Vector3d p = 2.0 * (dq.t * dq.r.conjugate()).vec();
  const Eigen::Vector3d omega = kp * theta_e;
  return {kp * d_e + omega.cross(p), omega};
}

// Restore both unit constraints of the dual quaternion.
inline DualQuat renormalise(const DualQuat& dq)
{
  const double n = dq.r.norm();
  const double rt = dq.r.coeffs().dot(dq.t.coeffs());
  DualQuat out;
  out.t.coeffs() = (dq.t.coeffs() - rt / (n * n) * dq.r.coeffs()) / n;
  out.r.coeffs() = dq.r.coeffs() / n;
  return out;
}
\end{lstlisting}

\end{document}